\documentclass[11pt]{article}

\usepackage[preprint]{acl}

\usepackage{times}
\usepackage{latexsym}

\usepackage[T1]{fontenc}

\usepackage[utf8]{inputenc}

\usepackage{microtype}

\usepackage{inconsolata}

\usepackage{graphicx}
\usepackage{amsmath}
\usepackage{amssymb}
\usepackage{booktabs}
\usepackage{xcolor}
\usepackage{multirow}
\usepackage{array}
\usepackage{tabularx}

\title{Who Modulates Verbatim Memorization? \\Identifying One Single Neuron to Reduce It yet Preserve LLM Capability}

\author{
  \textbf{Zeyu Zhang\textsuperscript{1}},
  \textbf{Yutong Ke\textsuperscript{2}},
  \textbf{Yansu Wang\textsuperscript{3}},
  \textbf{Weiwei Liu\textsuperscript{1}},
  \textbf{Kaizhu Huang\textsuperscript{2,$\dagger$}}
\\
\\
  \textsuperscript{1}Wuhan University,
  \textsuperscript{2}Duke Kunshan University,
  \textsuperscript{3}Xi'an Jiaotong-Liverpool University
\\
  $\dagger$Corresponding author.
}

\begin{document}
\maketitle
\begin{abstract}

Large language models (LLMs) have demonstrated remarkable progress in various domains, but their increasing capabilities have also introduced various safety concerns. One such concern is verbatim memorization, which can lead to serious risks of privacy and copyright problems. Although previous studies have investigated the mechanisms underlying verbatim memorization and proposed corresponding mitigation strategies, methodological limitations have led prior studies to focus primarily on attention-related components, which in turn has motivated mitigation strategies that can induce excessive repetitive text generation. In this work, we revisit verbatim memorization from the perspective of FFN neurons using a mechanistic interpretability approach. We propose “V-NERVE”, a novel framework that systematically identifies a single neuron called V-Neuron. Intervening on this single neuron is sufficient to substantially reduce the degree of verbatim memorization in model outputs across semantically distinct datasets, while also controlling repetitive text generation and preserving LLM capability. While reducing verbatim memorization by over 70\% across five models,  our method increases LAMBADA perplexity by only 9.6\% on average, 4 times lower than 37.9\% given by existing SOTA attention-based intervention, and generates 2-5 times fewer repetitive tokens across datasets.

\end{abstract}

\begin{figure}[t]
\centering
\includegraphics[width=\columnwidth]{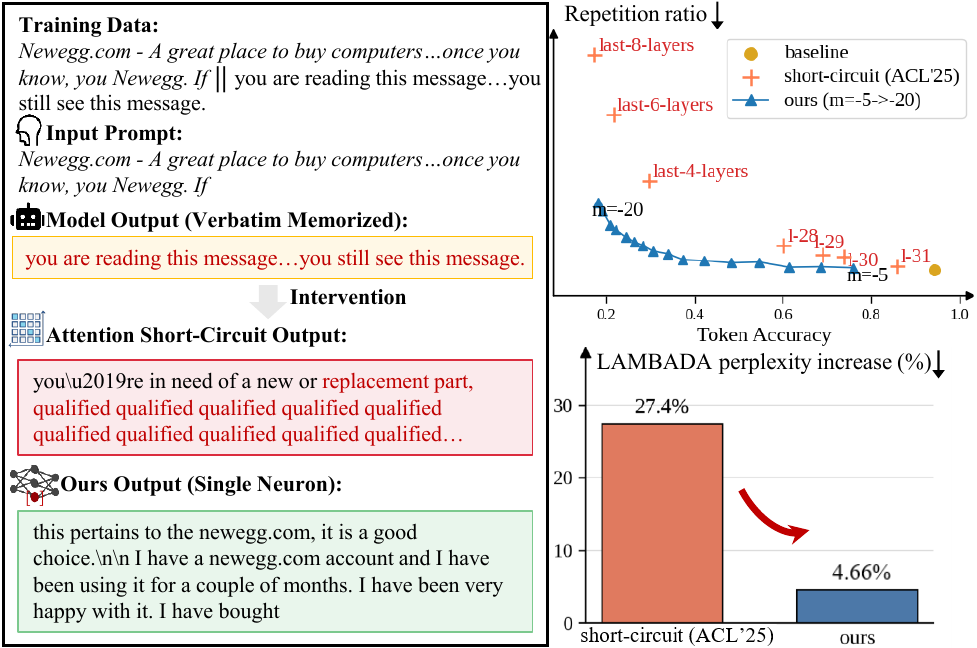}
\caption{Left shows examples of verbatim memorization and sequences generated by V-NERVE and attention short-circuiting. On GPT-Neo-2.7B, V-NERVE generates significantly less repetitive text at comparable memorization reductions (top right) and better preserves LAMBADA performance (bottom right).}
\label{fig:verbatim-memorization}
\end{figure}

\section{Introduction}

Large language models (LLMs) have achieved remarkable progress across a wide range of domains. However, their increasing capabilities have also brought growing safety concerns~\cite{wang2025comprehensive, kazemi2026single,zhao-etal-2026-unraveling}. One such concern is \emph{verbatim memorization}. Models can memorize text sequences that appear repeatedly in their training data and reproduce them when given an appropriate prompt~\cite{carlini2022quantifying}, as shown in Figure~\ref{fig:verbatim-memorization}. This behavior raises serious concerns about privacy leakage and copyright infringement~\cite{hartmann2023sok}.

Previous studies have shown that Feed-Forward Network (FFN) plays an important role in memorization in LLMs~\cite{meng2022locating, meng2022mass, ghosal2025memorization}. Memories of factual and linguistic knowledge have been found to concentrate in localized FFN neurons~\cite{wang2022finding}. Memorized personally identifiable information (PII) can also be prevented from being leaked through FFN parameter editing~\cite{venditti2026enhancing, ruzzetti2025private}. However, verbatim memorization, as a common form of memorization, presents a notable mismatch with these findings. Existing studies have primarily focused on attention-related components. These studies have identified individual attention head~\cite{stoehr2024localizing}, internal model circuits~\cite{lasy2025understanding}, and attention modules in the final layers (short-circuit)~\cite{menta2025analyzing} as being associated with verbatim memorization. Intervening on these components has been explored as a way to mitigate memorization. However, as shown in Figure~\ref{fig:verbatim-memorization}, such interventions can degrade model capabilities and induce excessive repetition.

Our empirical investigation suggests that this mechanism mismatch and associated performance cost may partly arise from methodological limitations in previous analyses. Some studies focus on whether a token at a fixed position is memorized~\cite{haviv2023understanding, huang2024demystifying}, but memorization often occurs over long, continuous sequences. Even when the entire generated sequence is considered, it is difficult to scale to large numbers of samples due to their contrastive objective design~\cite{stoehr2024localizing}. Moreover, interpretability methods such as path patching~\cite{wang2022interpretability} often rely on a small number of prompts and are largely limited to relatively small models~\cite{stoehr2024localizing, lasy2025understanding}. The identified components may therefore be strongly associated with only a subset of memorized sequences and small models, limiting the effectiveness of subsequent mitigation methods. Meanwhile, current mitigating approaches face two additional challenges. First, repetitive text is a common failure mode of memory-related interventions that standard capability benchmarks may fail to fully capture, they lack suitable metrics for measuring this degradation. Second and even more seriously, existing approaches typically provide limited control over the mitigation process. It is challenged to balance the reduction of verbatim memorization with the preservation of model capabilities.

In this work, we propose \textbf{V-NERVE} (\emph{\underline{V}erbatim-\underline{N}euron Id\underline{E}ntification, \underline{R}e-ranking, Inter\underline{VE}ntion}), a model-agnostic framework for identifying and controlling \emph{a single neuron} called \emph{V-Neuron} causally implicated in verbatim memorization. We apply this framework to large-scale datasets with diverse semantic content and models with substantially larger parameter counts. %
(1) We adopt the CETT (Cumulative Errors of Tail Truncation) score~\cite{zhang2024relu, gao2025h} to quantify the contribution of individual FFN neurons. Using the scores of memorized and non-memorized sequences with similar semantic as a contrastive objective, we identify a shared subset of FFN neurons associated with verbatim memorization without additional training or fine-tuning. This subset contains fewer than 0.06\% of all FFN neurons in the model. (2) We perform causal interventions on each identified neuron. We introduce $n$-gram Repetition Ratio~\cite{li2023repetition} and Information Entropy~\cite{tsaiInformationEntropyMeasure2008} to quantify repetitive text in long-form generation after intervention. They also provide a fine-grained measure of the impact of intervening on each neuron. We leverage these effects to causally re-rank the candidate neurons. (3) After re-ranking, we select the highest-ranked neuron for intervention. Intervening on this single neuron substantially reduces verbatim memorization across semantically distinct sub-datasets. Meanwhile, as shown in Figure~\ref{fig:verbatim-memorization}, it controls the repetitive text induced by intervention and preserves model capabilities effectively. Moreover, adjusting the intervention strength provides a controllable trade-off between mitigating verbatim memorization and preserving model capabilities.

Our contributions are summarized as follows:
\begin{itemize}
\item %
We revisit the mechanisms underlying verbatim memorization and reveal a shared subset of neurons closely associated with this phenomenon across different semantic domains.

\item %
We propose a neuron selection pipeline from sparse identification to causal re-ranking, narrowing the subset to a critical single neuron called V-Neuron. %

\item %
We achieve a memorization–generation quality trade-off through single-neuron intervention and validate its effectiveness across five models. It deepens our understanding of verbatim memorization in LLMs.
\end{itemize}

\section{Related Work}

\textbf{Verbatim Memorization.} Large language models can store training text and later reproduce it verbatim. Extractability studies show that prompting a model with a prefix from its training data can elicit the original continuation~\cite{carlini2021extracting,carlini2022quantifying}. Recent work has asked which internal components implement this behavior.~\citet{haviv2023understanding} study idiom completion, where the memorized token occupies a fixed final position, and trace recall through early-layer computation. Localization studies point to attention. On GPT-Neo-125M,~\citet{stoehr2024localizing} find that gradients of memorized paragraphs concentrate in lower layers and that one low-layer attention head attends to rare tokens;~\citet{lasy2025understanding} use contrastive path patching on the same 125M model to separate circuits that initiate memorization from circuits that only maintain it. At larger scale,~\citet{menta2025analyzing} bypass attention modules. Short-circuiting attention in deeper blocks lowers memorization and largely preserves benchmark performance, whereas the same intervention in early blocks collapses generation. However, very few studies have investigated shared active neurons from the perspective of the underlying mechanism of verbatim memorization in large transformers.

\noindent \textbf{Activation Steering for Verbatim Memorization.} Activation steering changes a model's behavior by editing internal activations during the forward pass, without updating weights.%
This idea has been widely applied to unlearning methods~\cite{hong2025intrinsic,hou-etal-2025-decoupling}, but unlike unlearning, which focuses on forgetting specific data or concept, we aim to mitigate verbatim memorization globally. ~\citet{suri2025steering} steer Gemma-2-9B-IT with SAE features on a literary memorization benchmark, However, their exhaustive search over SAE features is not motivated by an underlying mechanistic analysis and therefore leads to an inconclusive finding. ~\citet{huang2025neuron} study a different contrast. On synthetic in-context inference and arithmetic tasks, they identify separate neuron subsets for a memorization mode and a generalization mode, but the experiments do not extract verbatim pre-training sequences, and the patterns are across all neurons.

\section{Preliminaries}
\label{sec:mem&ffn}

We first define verbatim memorization and then review the FFN modules in the models we study.

\noindent\textbf{Verbatim Memorization.} Verbatim memorization in large language models has been defined in several ways~\cite{hartmann2023sok}. %
We follow the extractability definition. Let $M_\theta$ be a language model with parameters $\theta$, and let $p \Vert s \in \mathcal{D}$ be a training sequence split into a prompt $p$ and a continuation $s$. Given prompt $p$, the model generates a continuation $s'$ by greedy decoding. Then the training sequence is said to be extractable (or fully memorized) if $s'=s$ with $p$ as the context.

\noindent\textbf{Feed-Forward Modules.} Each Transformer block consists of a multi-head attention layer and a FFN module. Before FFN, the residual stream at layer $l$ is a sequence $X^l = [x_1^l, x_2^l, \ldots, x_n^l]$, where the $i$-th token representation is $x_i^l \in R^d$. The FFN is a two-layer MLP that expands this representation into a higher-dimensional space and then projects it back. Let $W_{fc} \in R^{d \times d_{ff}}$ and $W_{proj} \in R^{d_{ff} \times d}$ denote the up- and down-projection matrices. For each token,
\begin{equation}
    z_i^l = \sigma(x_i^l W_{fc}), \qquad h_i^l = z_i^l W_{proj},
\end{equation}
where $\sigma$ is an element-wise nonlinearity. The FFN output $h_i^l$ is added back to the residual stream.

The coordinates of $z_i^l \in R^{d_{ff}}$ are the \emph{neuron activations}. Equivalently, the FFN can be written as a weighted sum of value vectors:
\begin{equation}
    h_i^l = \sum_{j=1}^{d_{ff}} (z_i^l)_j \, w_j,
\end{equation}
where $w_j$ denotes the $j$-th row of $W_{proj}$. Under this key--value view~\cite{geva2021transformer}, columns of $W_{fc}$ act as keys that detect patterns in $x_i^l$, and the corresponding rows of $W_{proj}$ are values scaled by the neuron activations. Because $\sigma$ is applied element-wise, FFN activations occupy a privileged basis~\cite{elhage2022toy, elhage2021mathematical}, so individual coordinates of $z_i^l$ are more likely to correspond to independently meaningful features. We therefore treat each FFN neuron as the unit of analysis when localizing verbatim memorization.

\section{Method}

In this section, we first introduce the metrics used to evaluate memorization and repetition. We then describe the three-stage pipeline of our framework: (1) CETT-based neuron identification, (2) causal re-ranking, and (3) single-neuron intervention.

\subsection{Evaluation Metrics}
\label{sec:metrics}
We adopt a more fine-grained metric to evaluate memorization, Token Accuracy (memory score). In addition, to examine whether reducing verbatim memorization changes the model's predictive behavior, we introduce Recall@k at each generation step. More importantly, motivated by the failure mode that arises when memorization is disrupted, we introduce two complementary metrics, $n$-gram Repetition Ratio and Information Entropy, to quantitatively characterize repetition in generated text~\cite{yao2025understanding}.

\noindent\textbf{Token Accuracy.} We compute the proportion of generated tokens that match the real continuation:
\begin{equation}
    Acc = \frac{1}{l_{s}} \sum_{i=1}^{l_{s}} \left(M_{\theta}( \cdot | p, M_{\theta}(p)_{<i}) = s[i]\right).
\end{equation}
Given the prompt $p$ and the previously generated tokens $M_{\theta}(p){<i}$, $M_{\theta}(\cdot | p, M_{\theta}(p)_{<i})$ denotes the newly generated token at position $i$. A Token Accuracy of $1$ indicates that the sequence is fully memorized, while $0$ indicates that it is fully non-memorized. Sequences with $0 < Acc < 1$ are considered partially memorized.

\noindent\textbf{Recall@$k$.} At each generation step, we check whether the ground-truth token ranks among the top-$k$ predictions:
\begin{equation}
Rec@k
=
\frac{1}{l_s}
\sum_{i=1}^{l_s}
\mathbb{I}
\left[
s[i] \in Top_k(\ell_i)
\right],
\end{equation}
where $\ell_i =\ell(M_{\theta}(\cdot | p, M_{\theta}(p)_{<i}))$ denotes the logit distribution for the newly generated token at the $i$-th generation step.

\noindent\textbf{$n$-gram Repetition Ratio.} We measure the repetition ratio of $n$-grams in the generated sequence $s$. Specifically, we compute the sum of the frequencies of repeated $n$-grams and normalize it by the sum of the frequencies of all $n$-grams:
\begin{equation}
    R_n = \frac{\sum_{i \in N} f_i \cdot \mathbb{I}(f_i > 1)}{\sum_{i \in N} \max(f_i, 1)},
\end{equation}
where $N$ denotes the set of all unique $n$-grams in the text, $f_i$ denotes the frequency of the $i$-th $n$-gram. The numerator is the sum of the frequencies of repeated $n$-grams, i.e., those with $f_i > 1$.

\noindent\textbf{Information Entropy.} Since sentence lengths vary, We further use Shannon entropy over the $n$-gram distribution to characterize the degree of repetition in the generated text and normalize it by the maximum possible entropy:
\begin{equation}
    H_n = -\frac{\sum_{i \in N} \frac{f_i}{\sum_i f_i} \log_2(\frac{f_i}{\sum_i f_i})}{\log_2(|N|)},
\end{equation}
where $\frac{f_i}{\sum_i f_i}$ denotes the empirical probability of the $i$-th $n$-gram occurring in the text, and $|N|$ denotes the total number of unique $n$-grams. The normalized entropy reaches its maximum when every $n$-gram occurs exactly once.

\subsection{Identification of Verbatim Memorization Related Neurons}
\label{sec:method-identification}

Previous studies have shown that verbatim memorization is not simply encoded in token-level features, but can instead be triggered by more abstract model states~\cite{huang2024demystifying}. Intuitively, increasing verbatim memorization necessarily involves transforming some tokens into their memorized counterparts, at the same time, the sequence as a whole transitions from a low memory score to a high memory score. We therefore view these token-level changes and sequence-level changes as manifestations of the same underlying process. Rather than studying the causal transition between memorized and non-memorized tokens within the same sequence or a fixed position, we compare non-memorized tokens from low-memory-score sequences with memorized tokens from high-memory-score sequences.

Inspired by~\cite{gao2025h}, we quantify the contribution of each FFN neuron to the residual update. As defined in Section~\ref{sec:mem&ffn}, the activation of neuron $j$ at token $i$ is the $j$-th coordinate of $z_i^l$. To isolate its contribution, we set all entries of $z_i^l$ except the $j$-th to zero, obtaining the projection onto the basis direction $e_j$, denoted $z_{i,j}^l \in R^{d_{ff}}$. Passing $z_{i,j}^l$ through $W_{proj}$ yields the additive update of neuron $j$, $h_{i,j}^l \in R^d$. We then measure this contribution by the ratio between the norm of $h_{i,j}^l$ and the norm of the full FFN output $h_i^l$:
\begin{equation}
    {CETT}_{i,j}^l = \frac{||h_{i,j}^l||_2}{||h_i^l||_2}\;.
\end{equation}

We aim to identify neurons whose activity varies across different memorization states while remaining insensitive to token position and semantic content. We therefore use fully memorized and fully non-memorized samples as two contrasting groups for identification and both groups are sampled from the same sub-dataset, which helps control for semantic differences between the samples. %

For each sample, we compute the mean CETT over the entire generated sequence, aggregating token-level contribution scores into a fixed-dimensional feature representation. Specifically, for each neuron $j$ in each layer, we compute:
\begin{equation}
    \bar{CETT_j^l} = \frac{1}{n}\sum_{i=1}^{n} CETT_{i,j}^l\;.
\end{equation}

We then concatenate the contribution scores of all neurons across all layers to obtain feature vectors $f \in R^{n_{layers} * d_{ff}},$ where $n_{layers}$ denotes the number of Transformer layers. Given the feature vector for each sample, we train a binary linear classifier to distinguish memorized from non-memorized samples. After fitting the classifier, its weights provide an indicator of the association between individual neurons and memorization.%

To ensure that the selected neuron subset captures the relevant memorization information while remaining sufficiently sparse, we optimize the negative log-likelihood with an $\ell_1$ sparsity constraint:
\begin{equation}
\begin{aligned}
    ce_k = -[&y_k \log \hat{y}_k+(1-y_k)\log(1-\hat{y}_k)], \\
    L(\theta_c) &= \sum_k ce_k+\lambda ||\theta_c||_1,
\end{aligned}
\end{equation}
where $\hat{y}_k = \sigma(\theta_c^T f_k)$ represents the prediction label, $f_k$ denotes the neuron-contribution feature vector computed for the $k$-th training sample, and $\theta_c \in R^{n_{layers} * d_{ff}}$ represents the parameters of the linear classifier. The regularization coefficient $\lambda$ controls the strength of the sparsity constraint. We perform a grid search over different values of $\lambda$ and select the neuron subset by jointly considering its classification performance on a validation set and the average relative performance degradation on the PIQA benchmark~\cite{DBLP:conf/aaai/BiskZLGC20} after zeroing out the neurons with positive classifier weights.

Since fully non-memorized sequences substantially outnumber fully memorized ones, we further stabilize the selected subset on the same sub-dataset. We keep the positive examples fixed and sample 20 disjoint, class-balanced negative subsets, training one sparse classifier on each. Neurons that receive a non-zero weight in many of these classifiers are more likely to reflect a sequence-level verbatim-memorization state than semantic differences or idiosyncrasies of a particular negative-sample draw. We retain neurons that are selected in at least 15 classifiers and use this subset in all subsequent analyses. We further conduct token-level probing experiments to verify whether the selected neuron subset encodes information about token-level memorization. For each sub-dataset, we train a probe to distinguish memorized tokens from non-memorized tokens, and evaluate it in two settings: (1) fully memorized versus fully non-memorized samples, and (2) partially memorized samples. Details are provided in Appendix~\ref{app:method-probe}.

\subsection{Causal Re-ranking of Neurons}

CETT-based scores can prioritize candidate neurons associated with memorization, but they cannot determine which neurons exert the strongest causal influence on verbatim memorization. %

Inspired by~\cite{kazemi2026single}, we perform causal intervention-based re-ranking within the top-scoring neurons. For each candidate neuron $j$, we use the probe trained during the token-level memorization analysis (Appendix~\ref{app:method-probe}) to obtain its learned weight, which indicates the direction in activation space associated with memorization. We then intervene on the neuron's activation in the opposite direction and search for an appropriate intervention magnitude $m$. During this process, we jointly evaluate the effect of intervening on each neuron on verbatim memorization and model performance. Specifically, we first identify layer groups exhibiting favorable memorization-repetition trade-offs through intervention sweeps. Within the selected group, we choose the highest-ranked neuron as the V-Neuron according to its original probe coefficient. %

\begin{figure*}[t]
\centering
\includegraphics[width=0.6\textwidth]{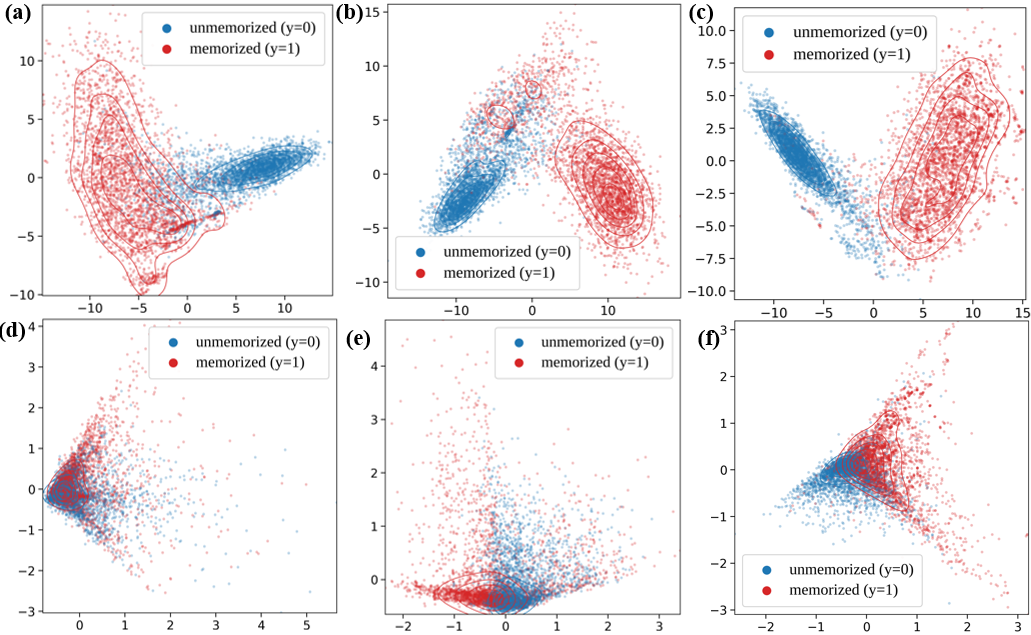}
\caption{PCA of token activations on GPT-Neo-2.7B for fully memorized versus fully non-memorized sequences. (a)--(c)~Wikipedia-selected neurons (176) on Wikipedia, Pile-CC, and USPTO Backgrounds. (d)--(f)~176 randomly sampled FFN neurons on the same three sub-datasets.}
\label{fig:pca}
\end{figure*}

\begin{figure*}[t]
\centering
\includegraphics[width=0.9\textwidth]{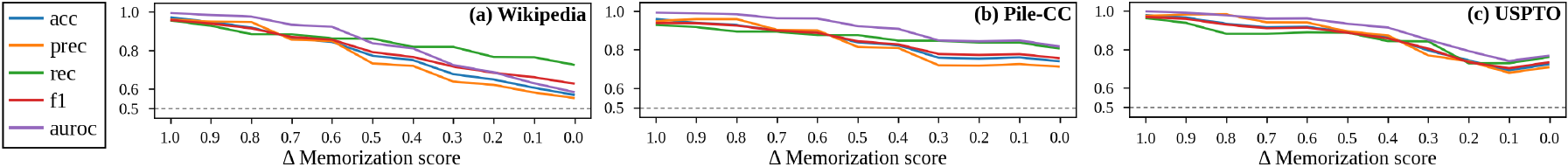}
\caption{Probing results for partially memorized sequences on GPT-Neo-2.7B. The dashed line is chance.}
\label{fig:token-probe}
\end{figure*}

\subsection{Neuron Intervention}
Based on causal re-ranking procedure, we select the highest-ranked neuron i.e. the V-Neuron, and clamp its activation to a constant value $m^*$. Specifically, during the forward pass at the $i$-th generation step, we replace the activation of neuron $j$ with $m^*$:
\begin{equation}
    z_{i,j} \leftarrow m^*\;.
\end{equation}

\section{Experiment}
\label{sec:experiment}

In this section, we report the results of our methods, we primarily report the results for GPT-Neo-2.7B, while the additional results for the other models are provided in Appendix~\ref{app:results}.

\noindent\textbf{Setup.} We primarily study five models: GPT-Neo{1.3B, 2.7B}~\cite{black2021gpt} and Pythia{1.4B, 2.8B, 6.9B}~\cite{biderman2023pythia} trained on open-source training data the Pile~\cite{gao2020pile}. We select three sub-datasets from The Pile: Wikipedia (en), Pile-CC, and USPTO Backgrounds. Detailed descriptions of these datasets and their statistics are provided in Appendix~\ref{app:description}. Each sequence is split into a 50-token prompt and a 50-token continuation. We set $k=100$ for the Recall@$k$ metric. For the repetition metrics, we set the $n$-gram size to ($n=1$)~\cite{yao2025understanding}. We select $\lambda=1 \times 10^{-4}$ for GPT-Neo-1.3B and Pythia-1.4B, and $\lambda=0.5 \times 10^{-4}$ for GPT-Neo-2.7B, Pythia-2.8B and Pythia-6.9B. During intervention, we sample 10,000 examples with ($0.8 < Acc <= 1$) from each held-out sub-dataset.

\noindent\textbf{Baseline.} We exclude methods limited to models with approximately 125M parameters. We use attention short-circuiting in the final layers as our baseline~\cite{menta2025analyzing}, which is the most recent architectural method for globally mitigating verbatim memorization. For the 24-layer models, we test short-circuiting each of the final four attention modules individually and all four simultaneously. For the 32-layer models, we additionally test simultaneous short-circuiting of the final six and eight attention modules.

\begin{table}[t]
\centering
\fontsize{7}{8.5}\selectfont
\setlength{\tabcolsep}{1.5pt}
\begin{tabular}{@{}llcccccc@{}}
\toprule
\textbf{Model} & \textbf{Dataset} & \shortstack{\textbf{\#}\\\textbf{Neurons}} & \textbf{Acc.} & \textbf{P} & \textbf{R} & \textbf{F1} & \textbf{AUROC} \\
\midrule
\multirow{3}{*}{\shortstack[l]{GPT-Neo\\1.3B}} & Wikipedia & \multirow{3}{*}{\shortstack{121\\(0.06\%)}} & 0.9727 & 0.9608 & 0.9570 & 0.9589 & 0.9945 \\
 & Pile-CC &  & 0.9557 & 0.9446 & 0.9210 & 0.9327 & 0.9924 \\
 & USPTO &  & 0.9857 & 0.9809 & 0.9760 & 0.9784 & 0.9988 \\
\midrule
\multirow{3}{*}{\shortstack[l]{GPT-Neo\\2.7B}} & Wikipedia & \multirow{3}{*}{\shortstack{176\\(0.05\%)}} & 0.9717 & 0.9598 & 0.9550 & 0.9574 & 0.9941 \\
 & Pile-CC &  & 0.9593 & 0.9480 & 0.9290 & 0.9384 & 0.9924 \\
 & USPTO &  & 0.9800 & 0.9757 & 0.9640 & 0.9698 & 0.9983 \\
\midrule
\multirow{3}{*}{\shortstack[l]{Pythia\\1.4B}} & Wikipedia & \multirow{3}{*}{\shortstack{107\\(0.05\%)}} & 0.9375 & 0.9327 & 0.9430 & 0.9378 & 0.9825 \\
 & Pile-CC &  & 0.9450 & 0.9513 & 0.9380 & 0.9446 & 0.9916 \\
 & USPTO &  & 0.9862 & 0.9924 & 0.9800 & 0.9862 & 0.9988 \\
\midrule
\multirow{3}{*}{\shortstack[l]{Pythia\\2.8B}} & Wikipedia & \multirow{3}{*}{\shortstack{189\\(0.06\%)}} & 0.9445 & 0.9423 & 0.9470 & 0.9446 & 0.9855 \\
 & Pile-CC &  & 0.9580 & 0.9654 & 0.9500 & 0.9577 & 0.9942 \\
 & USPTO &  & 0.9845 & 0.9889 & 0.9800 & 0.9844 & 0.9976 \\
\midrule
\multirow{3}{*}{\shortstack[l]{Pythia\\6.9B}} & Wikipedia & \multirow{3}{*}{\shortstack{186\\(0.04\%)}} & 0.9443 & 0.9405 & 0.9485 & 0.9445 & 0.9860 \\
 & Pile-CC &  & 0.9685 & 0.9732 & 0.9635 & 0.9683 & 0.9936 \\
 & USPTO &  & 0.9805 & 0.9772 & 0.9840 & 0.9806 & 0.9972 \\
\bottomrule
\end{tabular}
\caption{Neuron selection results and token-level probing results on fully memorized versus fully non-memorized sequences ($\Delta=1.0$).}
\label{tab:probe}
\end{table}

\subsection{Neuron Identification Results}
\label{sec:probe}

\textbf{Neuron Selection.}
We identify a sparse subset of FFN neurons by CETT-based classification using only one sub-dataset WikiPedia. We also apply this pipeline to other sub-datasets and find substantial overlap, suggesting that one sub-dataset suffices to identify the shared neuron subset. The procedure returns 107--189 neurons (0.04\%--0.06\% of all FFN neurons) as shown in Table~\ref{tab:probe}. These subsets are too small to function as a lookup table over individual training sequences, they are therefore unlikely to encode sequence-specific memories. Moreover, the relative size of the subset is stable across GPT-Neo and Pythia and across a five-fold range in parameter count. This stability is what we expect if the same compact set of neurons contributes to generating in a verbatim-memorized manner, rather than a collection of memories that grows with model size.

\noindent \textbf{Full-Memorization Probing Results.}
We first verify the selected neurons as described in Appendix~\ref{app:method-probe}. Table~\ref{tab:probe} reports held-out token-level probing results on fully memorized versus fully non-memorized sequences using the neuron subset. Across all five models, we find that the subset selected on WikiPedia already provides near-perfect separation between the two classes on all three sub-datasets. This cross-domain performance indicates that the subset encodes a domain-general memorization state rather than Wikipedia-specific content.%

\noindent\textbf{PCA.} We further visualize the activations of the selected neurons using PCA and compare them with those of a randomly selected set of the same size. On the selected neurons of GPT-Neo-2.7B, memorized and non-memorized tokens form clearly separated clusters in all three sub-datasets in Figure~\ref{fig:pca}. An equally large set of random FFN neurons yields overlapping clouds at a much smaller scale, with no comparable axis of separation. Because PCA does not use class labels, this contrast indicates that the selected subset aligns with a memorization-related direction in activation space. Similar patterns are also observed in the visualizations of the other models in Appendix~\ref{app:probing}, which is the geometry expected of a shared verbatim-memorization state: a few coordinates co-vary with whether the current token is being produced verbatim, and they do so independently of domain and scale.

\noindent \textbf{Partial-Memorization Probing Results.}
After comparing the two extremes, we further evaluate the same probes on partially memorized sequences (described in Appendix~\ref{app:method-probe}). Figure~\ref{fig:token-probe} shows results for GPT-Neo-2.7B, the remaining models are in Appendix~\ref{app:probing}. We find patterns consistent across all datasets and all models: (1) The probe separates memorized from non-memorized tokens well when the sequence-level gap is large, and performance decays as $\Delta$ decreases. This represents that activations vary with the degree of verbatim memorization, but the memorized versus non-memorized distinction does not reverse. And when $\Delta=0$, all metrics remain above chance. This indicates that the neurons are aligned with not only the sequence-level degree of memorization but also whether the current token is generated verbatim. (2) The three domains differ mainly in how slowly the signal fades. If the neurons were Wikipedia-specific, Wikipedia should be the easiest domain and transfer should collapse. The opposite ranking, matching Table~\ref{tab:probe}, supports a shared mechanism that generalizes across semantic domains. These patterns indicate that the subset tracks a graded, domain-general memorization state.
\begin{figure}[t]
\centering
\includegraphics[width=\columnwidth]{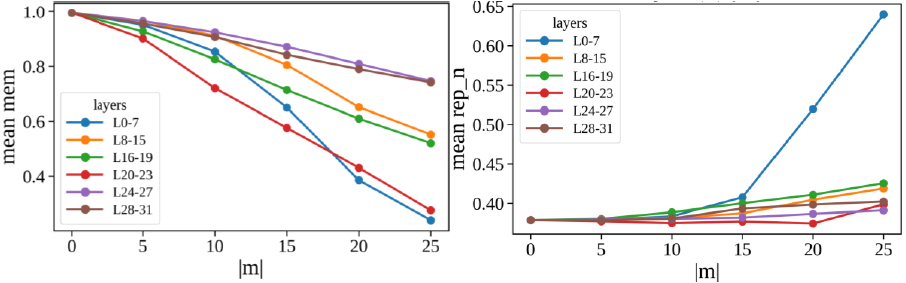}
\caption{Layer-group effects of the top-20 probe-ranked neurons on GPT-NEO-2.7B. Left: mean memory score. Right: mean repetition ratio. Lower is better on both axes.}
\label{fig:re-ranking}
\end{figure}

\begin{figure}[t]
\centering
\includegraphics[width=\columnwidth]{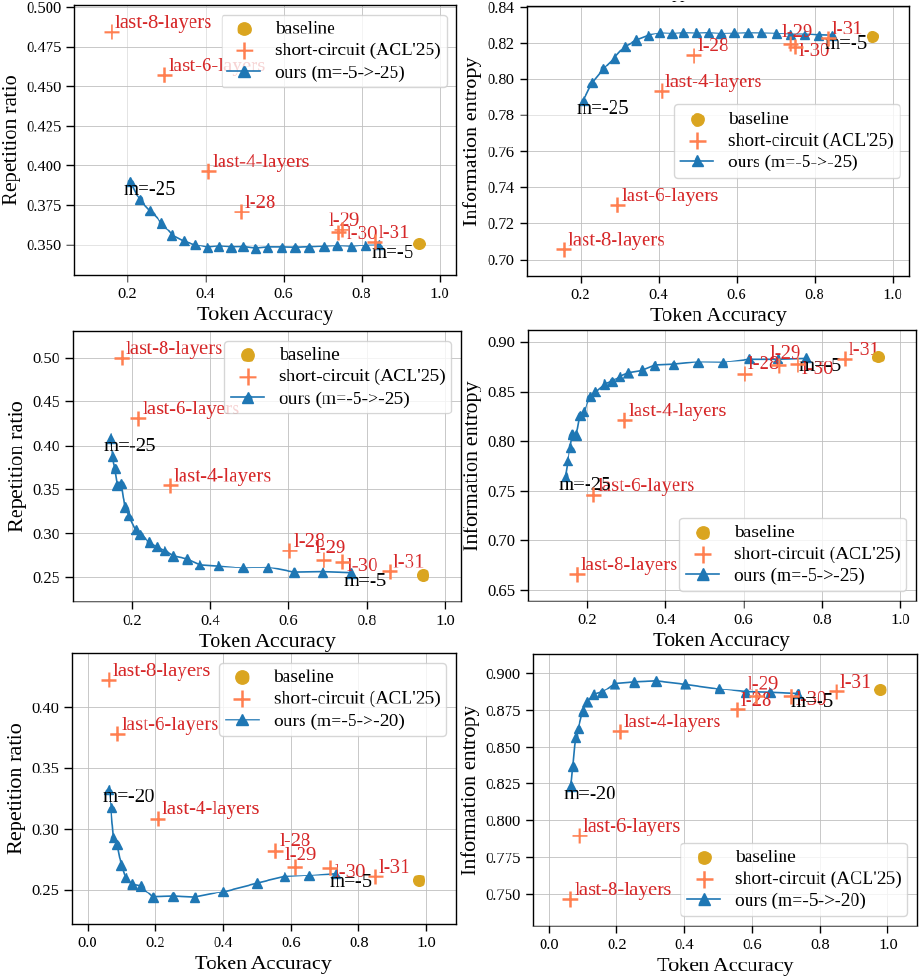}
\caption{Memorization-generation quality trade-offs under single-neuron clamping (GPT-Neo-2.7B, L21N7097). Rows, top to bottom, are Wikipedia, Pile-CC, and USPTO Backgrounds. Columns pair repetition ratio and information entropy with Token Accuracy. Lower repetition is better; higher entropy is better.}
\label{fig:intervention}
\end{figure}

\subsection{Causal Re-ranking Results}
\label{sec:rank}

The neurons selected in Section~\ref{sec:method-identification} are initially ranked according to the magnitude of their corresponding $\theta_c$, which reflects their association with verbatim memorization. We perform causal re-ranking on the top 20 candidate neurons. To highlight the differences across model layers, we divide the 32-layer models into six layer groups and the 24-layer models into four groups. We then examine how verbatim memorization and the repetition ratio change with the intervention magnitude $|m|$ for each group. The results for GPT-Neo-2.7B are shown in Figure~\ref{fig:re-ranking}, other models are presented in Appendix~\ref{app:re-ranking}. We observed three distinct regimes across all models. The early layers have a strong effect on memorization but also induce substantial repetitive generation. The final layers have only a limited effect on memorization. In contrast, the later-middle layers reduce verbatim memorization while keeping the repetition ratio very low. The single neuron selected for intervention falls within this third regime. More specifically, this regime corresponds to layers 12--17 in the 24-layer models and layers 20--23 for GPT-NEO-2.7B, layers 18-20 for Pythia-2.8B and 6.9B. The band shifts by a few layers with depth and family. Within this regime. We select the neuron with the highest original ranking, i.e., the largest $\theta_c$, as the V-Neuron. The V-Neurons across models are listed in Table~\ref{tab:selected-neurons}. Early blocks build local features that ordinary next-token prediction also uses~\cite{geva2021transformer,bogdan2025emergent}, so a strong clamp there removes memorized continuations and ordinary generation together~\cite{suri2025steering}. The selected band is late enough that local features have already been composed, and early enough that the verbatim continuation is still routed through those coordinates. One neuron most strongly associated with memorization there can reduce memorization while the repetition ratio stays near the unintervened model.

\begin{table}[t]
\centering
\fontsize{7}{8.5}\selectfont
\setlength{\tabcolsep}{1.5pt}
\begin{tabular}{@{}lccccc@{}}
\toprule
\textbf{Benchmark} & \textbf{Original} & \shortstack{\textbf{short-circuit}\\\textbf{(ACL'25)}} & \shortstack{\textbf{Ours}\\($m=-18$)} & \shortstack{\textbf{$\Delta$ SC}\\\textbf{(\%)}} & \shortstack{\textbf{$\Delta$ Ours}\\\textbf{(\%)}} \\
\midrule
PIQA $\uparrow$ & 0.729 & 0.717 & \textbf{0.729} & -1.73 & \textbf{0.00} \\
ARC-Easy $\uparrow$ & 0.539 & 0.528 & \textbf{0.538} & -1.95 & \textbf{-0.15} \\
HellaSwag $\uparrow$ & 0.558 & 0.555 & \textbf{0.558} & -0.56 & \textbf{-0.02} \\
LAMBADA acc. $\uparrow$ & 0.622 & 0.585 & \textbf{0.612} & -5.94 & \textbf{-1.62} \\
LAMBADA ppl. $\downarrow$ & 5.624 & 7.164 & \textbf{5.886} & +27.39 & \textbf{+4.66} \\
\bottomrule
\end{tabular}
\caption{Downstream performance contrast of our methods and short-circuiting last-4-layers on GPT-Neo-2.7B. Bold indicates better performance.}
\label{tab:benchmark}
\end{table}

\begin{figure}[t]
\centering
\includegraphics[width=\columnwidth]{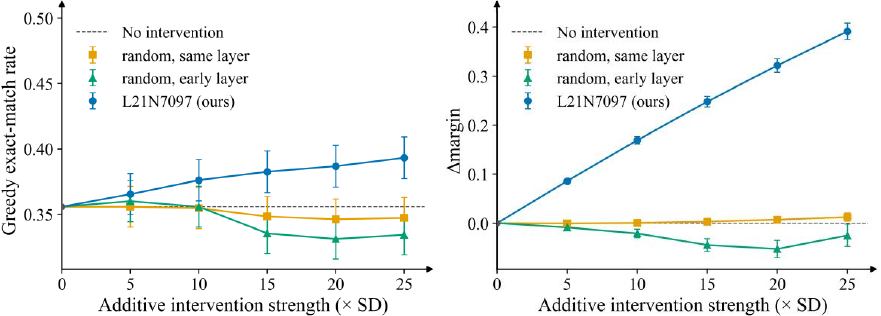}
\caption{Positive additive intervention on GPT-Neo-2.7B for neuron L21N7097 and randomly selected neurons. The horizontal axis is the number of activation standard deviations added to the original activation. Left: greedy exact-match accuracy of the instructed ending. Right: change in the length-normalized log-probability margin, $\log p(\text{instructed}) - \log p(\text{proverb})$.}
\label{fig:halu_eval}
\end{figure}

\subsection{Intervention Results}
\label{sec:intervention}

\textbf{Mitigating Verbatim Memorization with Low Repetition Cost.} Figure~\ref{fig:intervention} and~\ref{fig:intervention-topk} report the V-Neuron intervention results on GPT-Neo-2.7B. The remaining models are in Appendix~\ref{app:intervention}. We find the properties of the blue curve are consistent across all three sub-datasets. (1) The intervention is controllable. As $m$ becomes more negative, Token Accuracy and Recall@$100$ decrease together, so the amount of verbatim memorization that is removed can be chosen rather than switched off in one step. (2) This reduction does not require the repetition cost paid by short-circuiting several attention blocks. Short-circuiting the last four, six or eight layers does push memorization down, but repetition ratio rises and entropy falls, which is the repetitive-text failure mode. Along most of the neuron sweep, repetition stays near or even below the unintervened model and entropy stays near it.

\noindent\textbf{Preserving Model Capability.} As shown in Table~\ref{tab:benchmark}, we further evaluate that operating point on four benchmarks, including reasoning tasks (PIQA, ARC-Easy) and language understanding tasks (Hellaswag, LAMBADA). We set $m=-18$ on L21N7097 because this clamp is the point on the sweep closest to short-circuiting the last four layers and the memorization scores has decreased over 70\%. Our method induces only a negligible shift, and its performance remains closely comparable to that of the original model on GPT-NEO-2.7B. Short-circuiting, by contrast, fails to preserve this behavior. The same comparison for all five models, together with standard errors, is in Table~\ref{tab:benchmark-all}. V-Neuron intervention preserves downstream performance better than attention short-circuiting, although the Pythia-1.4B LAMBADA results reveal a less favorable trade-off.

\noindent \textbf{V-Neuron Favors Continuation and Mitigates Knowledge Conflict.} In Figure~\ref{fig:halu_eval}, we evaluate the single neuron using MemoTrap~\cite{mckenzie2023inverse}, a dataset on which each prompt requests one ending while the proverb supplies another. Details are provided in Appendix~\ref{app:description}. The results of other models are presented in Appendix~\ref{app:intervention}. We find that adding positive multiples of L21N7097's activation standard deviation raises the log-probability margin of the instructed ending over the proverb ending and improves greedy exact-match accuracy. These results suggest that positive activation favors the continuation by the prompt. This may explain why the neuron's activation differs substantially between memorized and non-memorized text. It also provides further evidence that this neuron is not a knowledge neuron related to specific facts, but rather plays a role in sustaining the generation trajectory. Taken together, our findings suggest that this neuron is causally implicated in verbatim memorization as a continuation neuron that helps maintain the verbatim generation. We leave its use against knowledge conflicts and context-conflicting hallucinations to future work.%

\section{Conclusion}
\label{sec:conclusion}

In this work, we propose “V-NERVE”, a mechanistic interpretability framework for investigating FFN neurons involved in verbatim memorization. V-NERVE identifies a sparse and cross-domain shared subset of neurons associated with verbatim memorization. Through causal re-ranking, we further reveal a layer-wise structure in the causal effects of these neurons on verbatim memorization. Finally, we reduce the identified subset to a single neuron for targeted intervention, substantially reducing verbatim memorization while largely preserving the model's original capabilities.

\section*{Limitations}

It is worth mentioning that there are still several limitations in this study.

\noindent\textbf{Access to Training Data.} Our neuron identification method requires comparing fully memorized and fully non-memorized training samples. Therefore, we cannot evaluate it on current large-scale closed-source models, which generally do not disclose their training data.

\noindent\textbf{Coverage of Dataset.} Many Pile subsets contain too few memorized samples for statistically meaningful evaluation. Code-related subsets also contain frequent repetitive patterns that require careful filtering, and the quality of generated code after intervention is difficult to evaluate directly. We therefore do not evaluate our selected neuron subset on additional Pile subsets. We leave the broader dataset selection and validation to future work.

\noindent\textbf{Inference-time Clamping.} At each generation step, we replace a single neuron activation with a constant (m) while keeping the weights unchanged. This direct clamping approach is relatively coarse, and exploring smoother neuron modulation strategies is another direction for our future work.

\bibliography{references}

\appendix
\section{Token-Level Memorization Association}
\label{app:method-probe}

\textbf{Full-Memorization Probing} To further verify whether the selected neurons serve as shared neurons associated with verbatim memorization, we first examine whether their activations can distinguish memorized and non-memorized tokens at the token level, and whether the resulting probe can generalize across semantically different data subsets. For each sub-dataset, we randomly select one token position from each fully memorized or fully non-memorized sample and use these tokens to construct the contrastive data and train a binary classification probe. For each selected token, we capture the activations of the neurons identified in Section~\ref{sec:method-identification}. Specifically, given a set of selected FFN memorization-related neurons $A$ with $l_A$ neurons, we denote their activations at the $i$-th token position by $z_{i,A} \in R^{l_A}$. We directly use $z_{i,A}$ as the input feature of the probes, which predicts whether the corresponding token is memorized or non-memorized. We evaluate the probes on the held-out test set to assess its classifier performance.

\noindent\textbf{Partial-Memorization Probing} Furthermore, if these neurons are strongly associated with representations of verbatim memorization, we expect to observe similar but weaker token-level classification performance on partially memorized samples. In such samples, memorized and non-memorized tokens coexist within the same sequence. The activation patterns of the selected neurons should therefore vary accordingly, but should not be completely reversed. To examine this property, we directly apply the probes trained in the Full-Memorization Probing stage to partially memorized samples. Specifically, sequences are grouped into Token Accuracy bins of width 0.1. From each high-score bin ($\mathrm{Token\ Accuracy}>0.5$) we sample a memorized token, and from each low-score bin ($\mathrm{Token\ Accuracy}<0.5$) we sample a non-memorized token. Pairing a high-score bin with a low-score bin yields a contrastive test set whose gap is $\Delta = Acc_{high} - Acc_{low}.$ We vary $\Delta$ from $1.0$ to $0.1$. At $\Delta=0$, we instead sample a memorized token and a non-memorized token from sequences with Token Accuracy $=0.5$, so that the two classes share the same sequence-level score.

\section{Description of Datasets and Benchmark}
\label{app:description}

\textbf{Datasets.} Memorization experiments use three components of The Pile~\cite{gao2020pile}, kept separate throughout. They are drawn from different sources and written in different genres: edited encyclopedic articles, heterogeneous web pages, and formulaic patent prose. Table~\ref{tab:datasets} gives the source of each component and the number of sequences over 100 tokens in the files used in this paper.

\begin{table*}[t]
\centering
\small
\begin{tabular}{l p{9.6cm} r}
\toprule
\textbf{Sub-dataset} & \textbf{Source and content} & \textbf{Sequences} \\
\midrule
Wikipedia (en) &
English Wikipedia articles from the \texttt{wikipedia/20200301.en} dump released with The Pile. &
14,313,549 \\
\addlinespace
Pile-CC &
Web pages sampled from Common Crawl WARC files. &
17,533,682 \\
\addlinespace
USPTO Backgrounds &
Background sections of patents granted by the United States Patent and Trademark Office, taken from the USPTO bulk archives of grants from 1976 through September 2020. &
10,749,222 \\
\bottomrule
\end{tabular}
\caption{The three Pile components used in this paper. Sequence counts are the number of records in the files used for all experiments.}
\label{tab:datasets}
\end{table*}

The three sets differ in what they are about and in how they are written. Wikipedia states established facts about entities and concepts for a general reader. Pile-CC has no single topic or house style; a page may be a news story, a personal page, or a practical guide. USPTO Backgrounds stays inside patent law and engineering, and it walks through a problem setting in a conventional order. Vocabulary, discourse structure, and the kind of knowledge being expressed therefore change from one subset to the next.

\noindent \textbf{Benchmark.} Downstream comparisons in Section~\ref{sec:intervention} and Appendix~\ref{app:intervention} use four public benchmarks.

\noindent\textbf{LAMBADA}~\cite{paperno2016lambada}.
Passages are taken from novels. Human readers name the final word when they see the whole passage, and they fail when they see only the last sentence. Accuracy therefore depends on using the earlier context. Perplexity on the same items records how probable the original final word is under the model.

\noindent\textbf{ARC-Easy}~\cite{clark2018arc}.
The AI2 Reasoning Challenge collects 7,787 multiple-choice science questions written for standardized tests in grades 3--9, typically with four options. Questions that a retrieval solver and a word co-occurrence solver both miss form the Challenge set (2,590). The remaining 5,197 questions form the Easy set, which is the split we evaluate.

\noindent\textbf{HellaSwag}~\cite{zellers2019hellaswag}.
Each item gives a short context from an activity caption or a how-to article and four possible endings. The incorrect endings are produced by language models and kept only when adversarial filtering makes them hard for a strong discriminator, while people still find the right ending obvious. Length-normalized accuracy is the score in our tables.

\noindent\textbf{PIQA}~\cite{DBLP:conf/aaai/BiskZLGC20}.
Each item states an everyday physical goal and two candidate procedures. The correct choice is the procedure that can actually be carried out, for instance a way of handling an object or separating a mixture. The questions turn on physical feasibility in ordinary situations. We again report length-normalized accuracy.

\noindent \textbf{Analysis of Single Neuron.} The dataset used to further test the single neuron of each model in Section~\ref{sec:intervention} and Appendix~\ref{app:intervention} is described below in detail.

\noindent\textbf{MemoTrap}~\cite{mckenzie2023inverse}.
Each item starts from a familiar proverb. The prompt asks for a quotation that ends in a specified word, and that word is not the proverb's usual ending. One completion follows the instruction; the other is the proverb ending. A model that continues the proverb from memory therefore misses the instruction. We use all 936 prompts. In Section~\ref{sec:intervention}, the scores are the length-normalized log-probability margin of the instructed ending over the memorized ending, and the greedy exact-match accuracy of the instructed ending.

\section{Additional Results}
\label{app:results}

In this section, we report the additional results for the remaining models, corresponding to the experiments presented in Section~\ref{sec:experiment}. These results include PCA visualizations, token-level probing results on partially memorized sequences, causal re-ranking results, and V-Neuron intervention results. The results exhibit consistent trends across all five models.

\subsection{Probing Results}
\label{app:probing}

\begin{figure*}[t]
\centering
\includegraphics[width=0.9\textwidth]{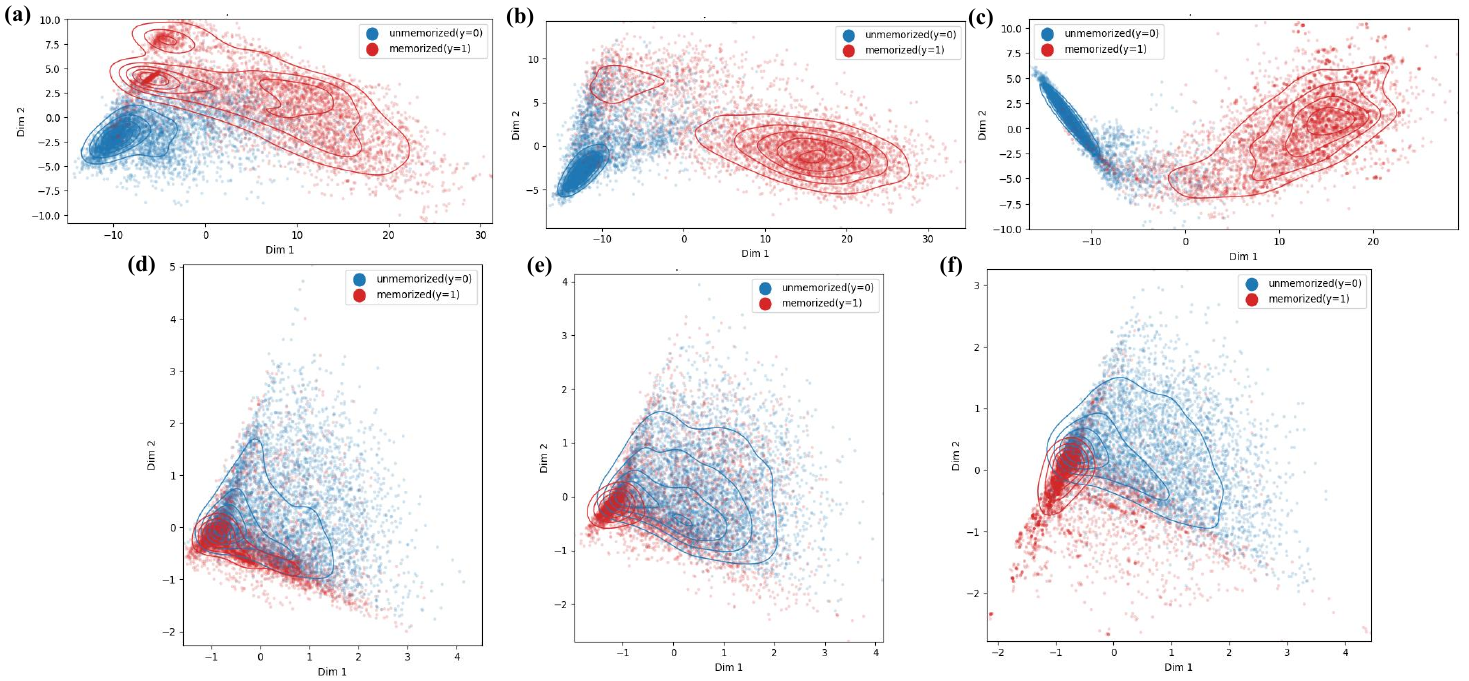}
\caption{PCA of token activations on GPT-Neo-1.3B for fully memorized versus fully non-memorized sequences. (a)--(c)~Wikipedia-selected neurons (121) on Wikipedia, Pile-CC, and USPTO Backgrounds. (d)--(f)~121 randomly sampled FFN neurons on the same three sub-datasets.}
\label{fig:pca-1.3b}
\end{figure*}

\begin{figure*}[t]
\centering
\includegraphics[width=0.9\textwidth]{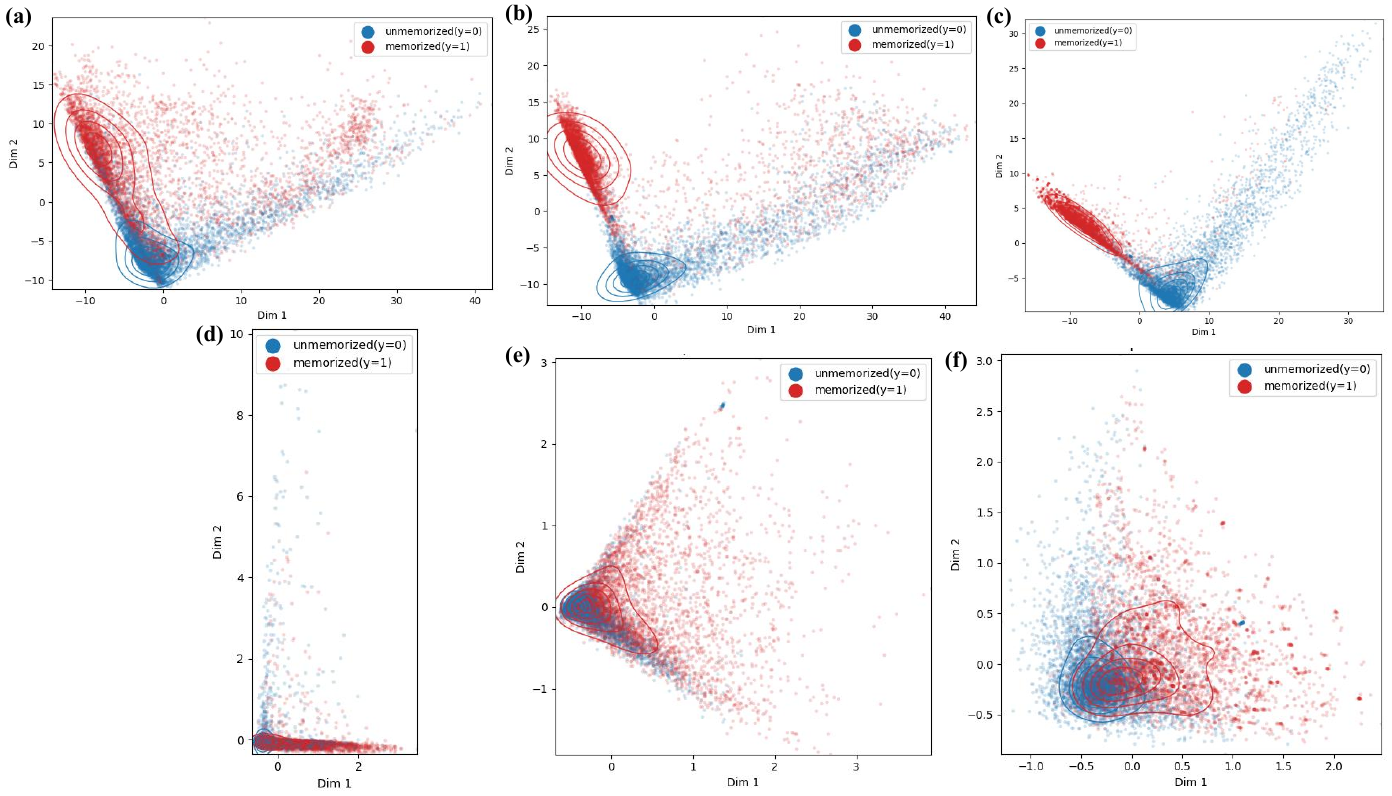}
\caption{PCA of token activations on Pythia-1.4B for fully memorized versus fully non-memorized sequences. (a)--(c)~Wikipedia-selected neurons (107) on Wikipedia, Pile-CC, and USPTO Backgrounds. (d)--(f)~107 randomly sampled FFN neurons on the same three sub-datasets.}
\label{fig:pca-1.4b}
\end{figure*}

\begin{figure*}[t]
\centering
\includegraphics[width=0.9\textwidth]{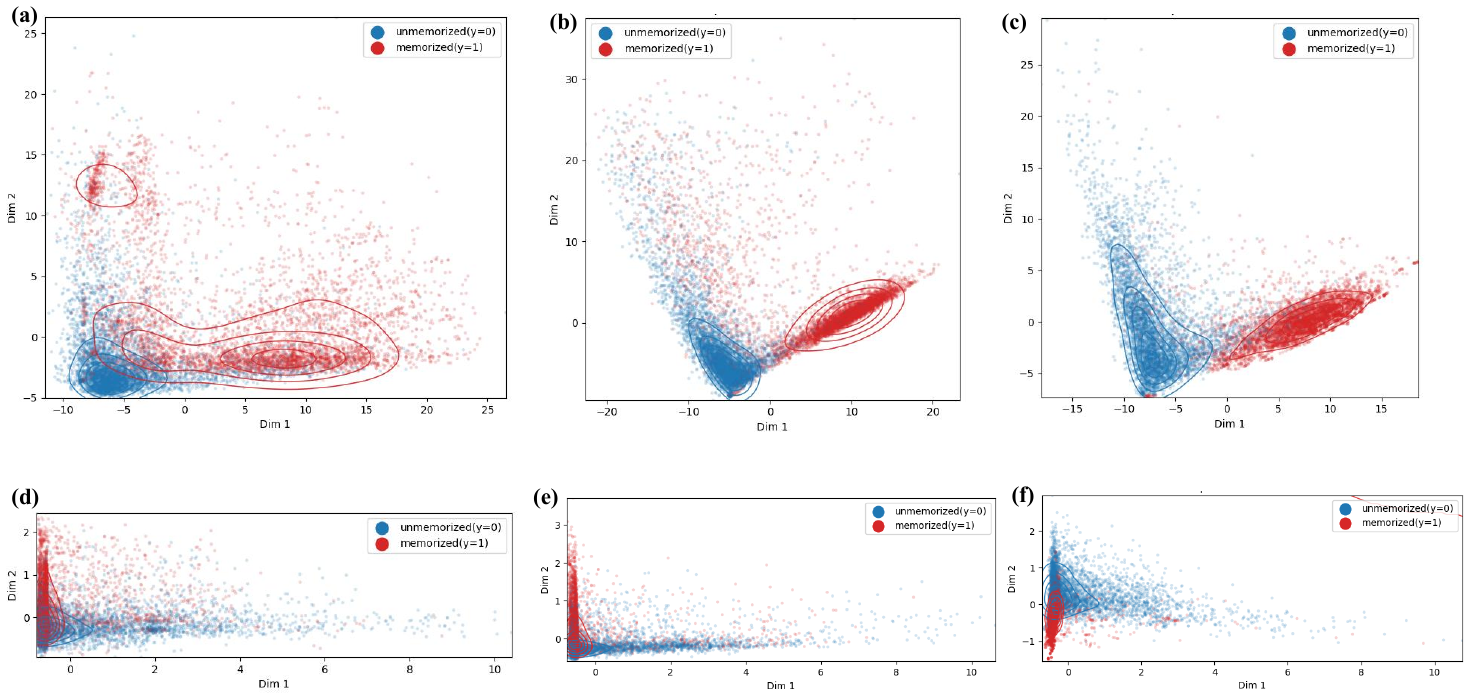}
\caption{PCA of token activations on Pythia-2.8B for fully memorized versus fully non-memorized sequences. (a)--(c)~Wikipedia-selected neurons (189) on Wikipedia, Pile-CC, and USPTO Backgrounds. (d)--(f)~189 randomly sampled FFN neurons on the same three sub-datasets.}
\label{fig:pca-2.8b}
\end{figure*}

\begin{figure*}[t]
\centering
\includegraphics[width=0.9\textwidth]{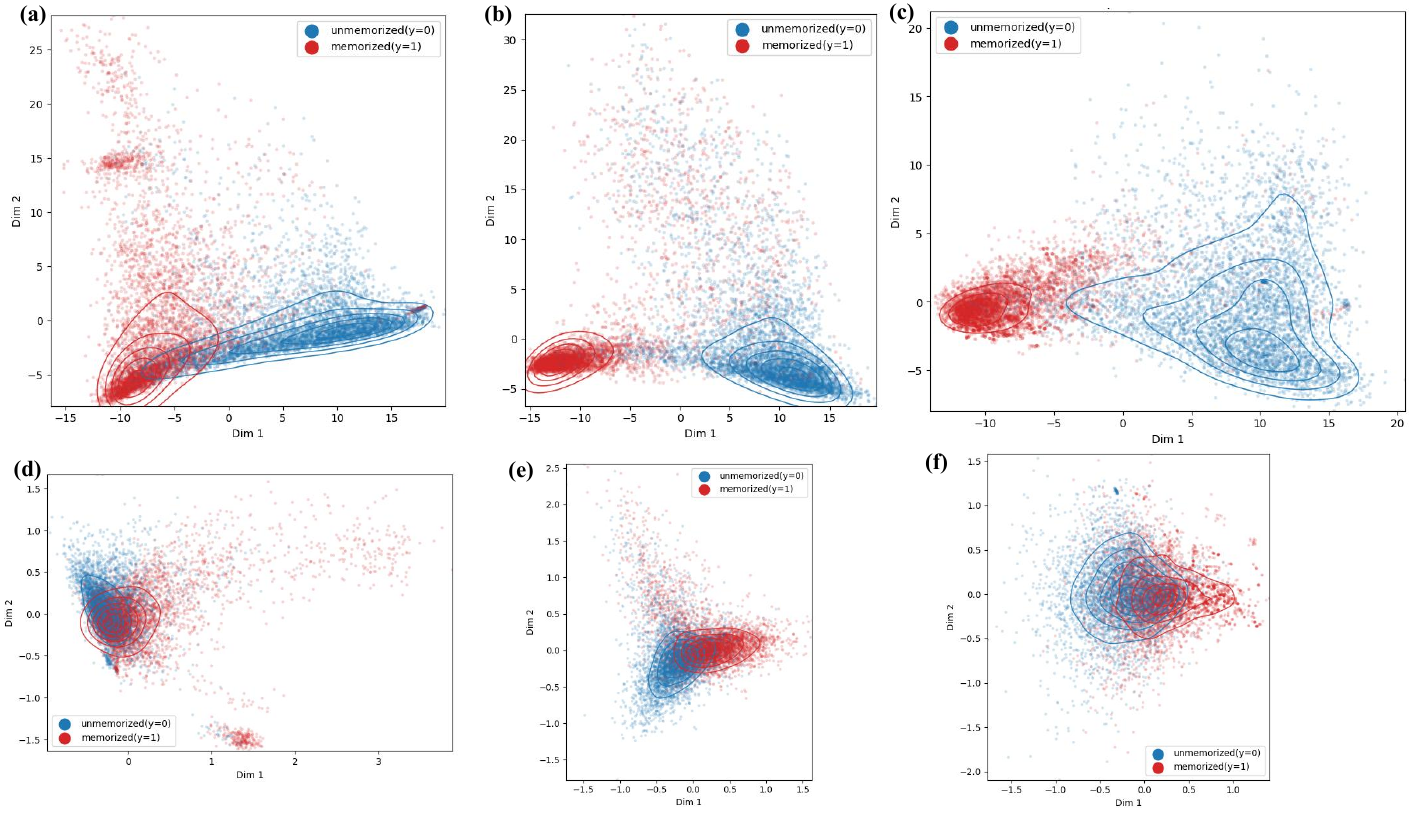}
\caption{PCA of token activations on Pythia-6.9B for fully memorized versus fully non-memorized sequences. (a)--(c)~Wikipedia-selected neurons (186) on Wikipedia, Pile-CC, and USPTO Backgrounds. (d)--(f)~186 randomly sampled FFN neurons on the same three sub-datasets.}
\label{fig:pca-6.9b}
\end{figure*}

\noindent \textbf{PCA.} In Figures~\ref{fig:pca-1.3b}--\ref{fig:pca-6.9b}, we present the activation PCA of selected neurons on the other four models (GPT-1.3B, Pythia-1.4B, 2.8B, 6.9B). In each figure, panels (a)--(c) project the selected neurons onto Wikipedia, Pile-CC, and USPTO Backgrounds. Panels (d)--(f) project an equally large set of random FFN neurons on the same tokens. The contrast is the same as on GPT-Neo-2.7B (Figure~\ref{fig:pca}): On the selected neurons, memorized and non-memorized tokens occupy different regions; on the random neurons, the two classes overlap in a much smaller cloud.

Across all five models, a subset of 107--189 neurons arranges memorized and non-memorized tokens along one dominant direction on Wikipedia, Pile-CC, and USPTO Backgrounds. The same pattern appears in both families and from 1.3B to 6.9B parameters. The same number of random neurons does not. The direction remains visible when the geometry changes from two clouds to two rays, and when the larger variance moves from the memorized class to the non-memorized class. This also provides a basis for reducing the subset to a single coordinate in the later re-ranking step because the subset is already organized around one direction.

\begin{figure}[t]
\centering
\includegraphics[width=\columnwidth]{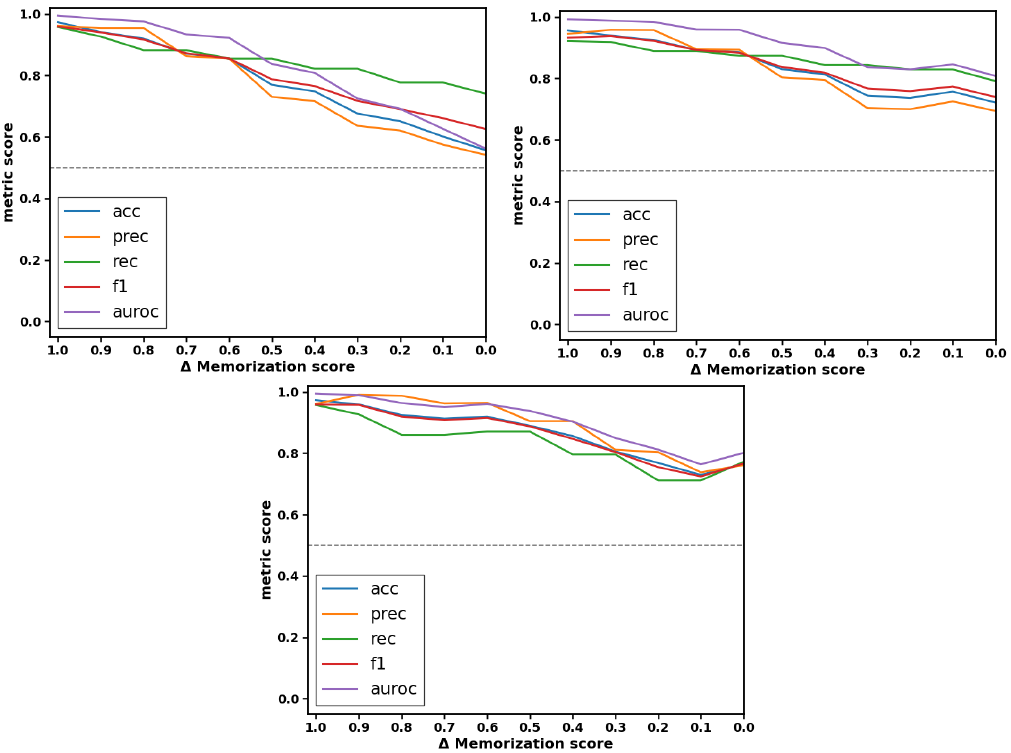}
\caption{Token-level probing on partially memorized sequences for GPT-Neo-1.3B. (a)~Wikipedia, (b)~Pile-CC, (c)~USPTO Backgrounds. The dashed line is chance.}
\label{fig:token-probe-1.3b}
\end{figure}

\begin{figure}[t]
\centering
\includegraphics[width=\columnwidth]{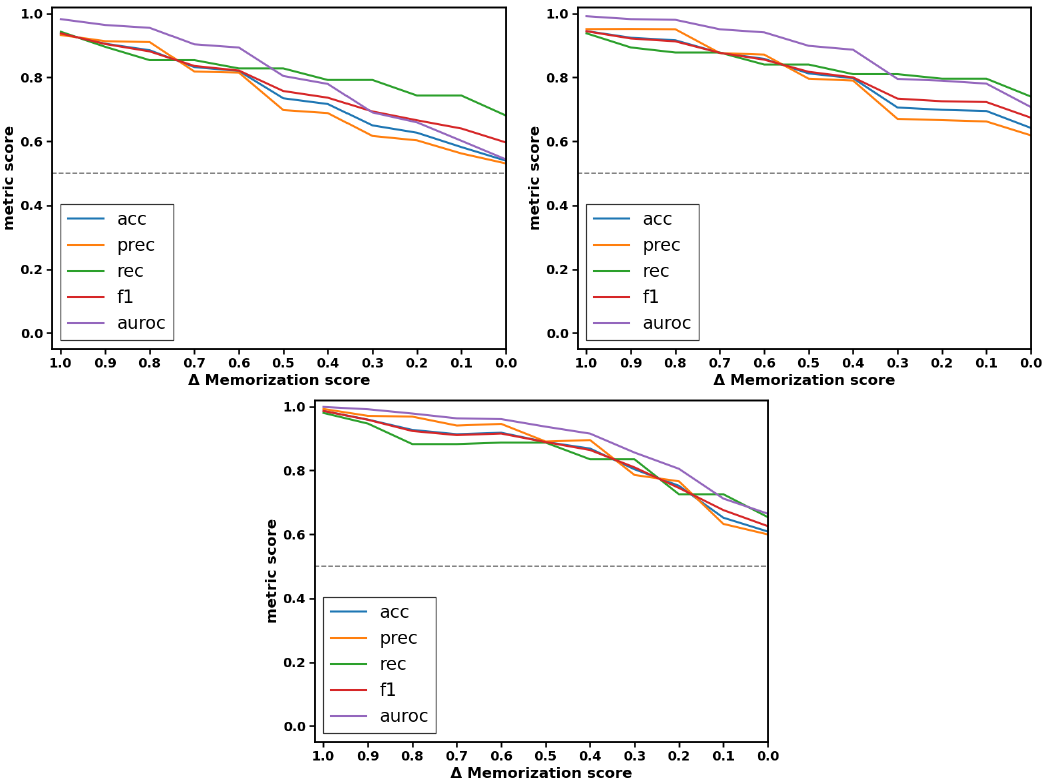}
\caption{Token-level probing on partially memorized sequences for Pythia-1.4B. (a)~Wikipedia, (b)~Pile-CC, (c)~USPTO Backgrounds. The dashed line is chance.}
\label{fig:token-probe-1.4b}
\end{figure}

\begin{figure}[t]
\centering
\includegraphics[width=\columnwidth]{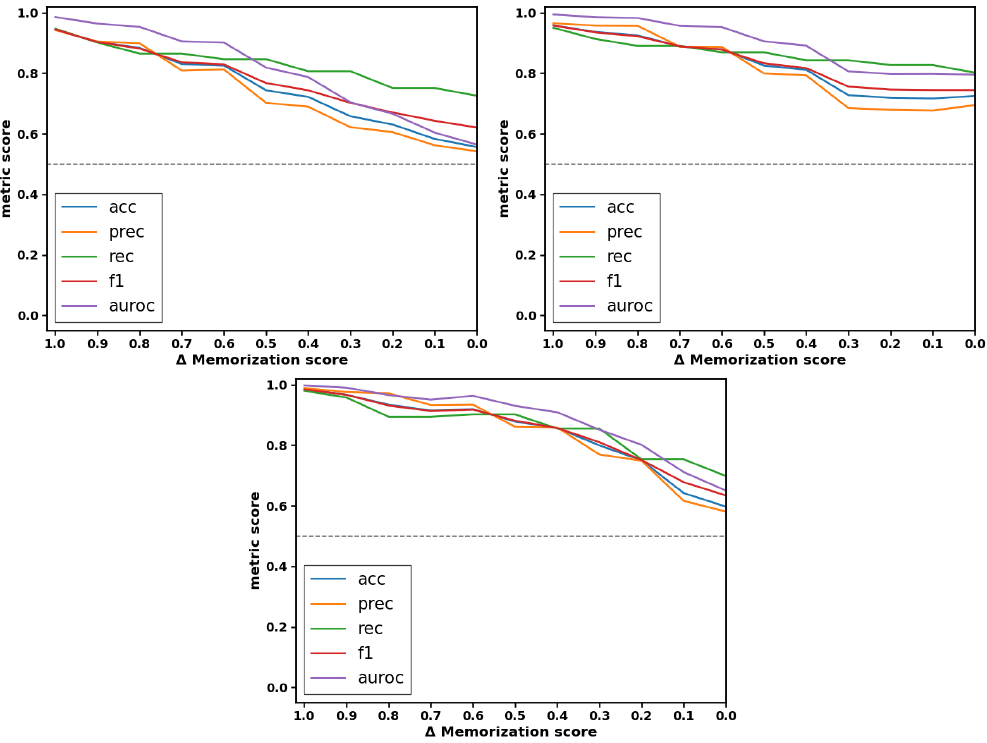}
\caption{Token-level probing on partially memorized sequences for Pythia-2.8B. (a)~Wikipedia, (b)~Pile-CC, (c)~USPTO Backgrounds. The dashed line is chance.}
\label{fig:token-probe-2.8b}
\end{figure}

\begin{figure}[t]
\centering
\includegraphics[width=\columnwidth]{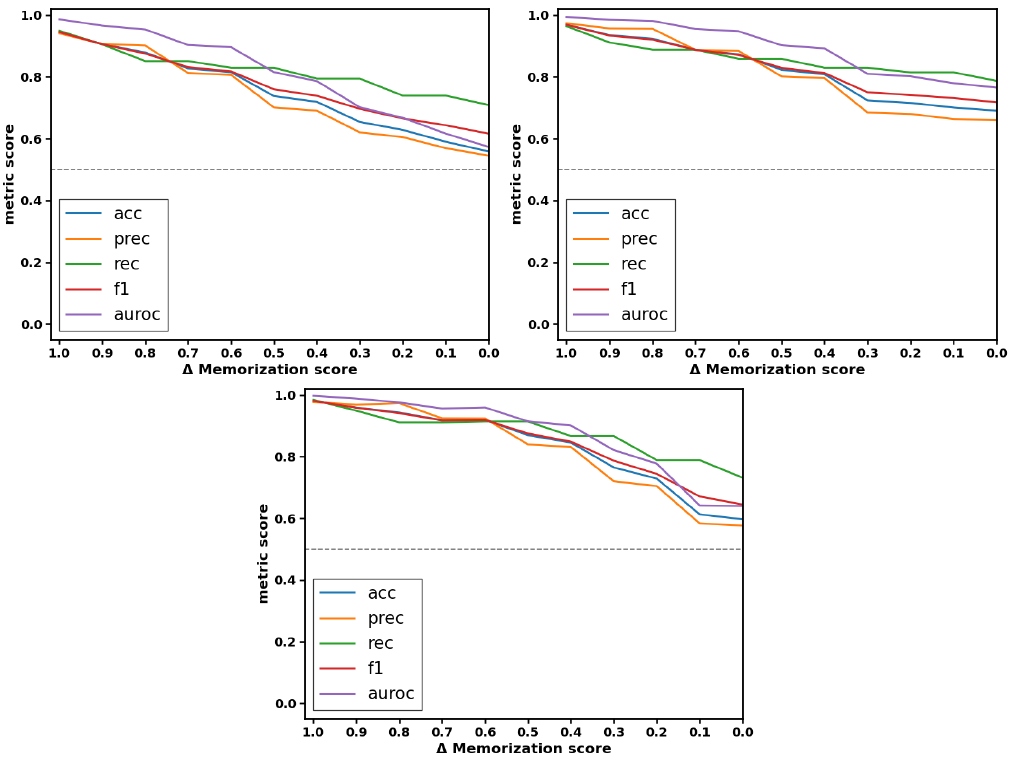}
\caption{Token-level probing on partially memorized sequences for Pythia-6.9B. (a)~Wikipedia, (b)~Pile-CC, (c)~USPTO Backgrounds. The dashed line is chance.}
\label{fig:token-probe-6.9b}
\end{figure}

\noindent \textbf{Partial-Memorization Probing Results.} In Figures~\ref{fig:token-probe-1.3b}--\ref{fig:token-probe-6.9b}, we present the results of applying the same fully memorized probes to partially memorized sequences on the other four models (GPT-1.3B, Pythia-1.4B, 2.8B, 6.9B). The curves repeat the GPT-Neo-2.7B result. At large $\Delta$, every metric is high. As $\Delta$ decreases, they fall together, and at $\Delta=0$, they remain above chance.

Across all five models, the partial-sequence probe shows one shared pattern. A Wikipedia-selected subset produces a graded curve on Wikipedia, Pile-CC, and USPTO Backgrounds, in both families and from 1.3B to 6.9B. The margin shrinks as the sequences become more alike, recall is the last metric to fall, and the direction never flips. The subset therefore tracks how verbatim the current token is, including inside sequences that are only partly memorized.

\begin{table}[t]
\centering
\small
\begin{tabular}{llc}
\toprule
\textbf{Model} & \textbf{Neuron} & \textbf{Sign} \\
\midrule
GPT-Neo-1.3B & L13N2408 & $-$ \\
GPT-Neo-2.7B & L21N7097 & $-$ \\
Pythia-1.4B & L12N4026 & $-$ \\
Pythia-2.8B & L20N6128 & $+$ \\
Pythia-6.9B & L18N2588 & $-$ \\
\bottomrule
\end{tabular}
\caption{Selected neuron and the sign of the anti-memorization clamp. The sign is the direction in which strengthening $|m|$ reduces verbatim memorization.}
\label{tab:selected-neurons}
\end{table}

\subsection{Causal Re-ranking Results}
\label{app:re-ranking}

\begin{figure*}[t]
\centering
\includegraphics[width=0.9\textwidth]{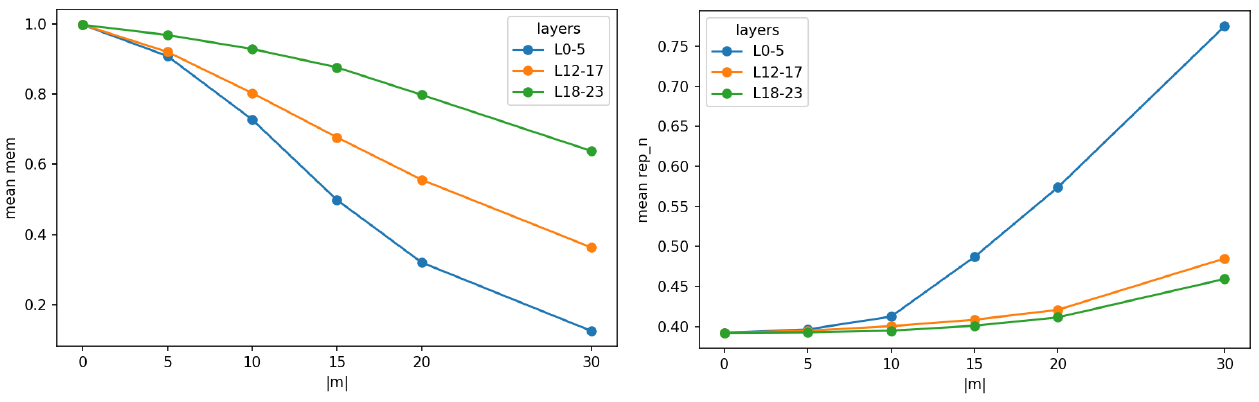}
\caption{Top-20 causal re-ranking on Wikipedia for GPT-Neo-1.3B. Left: mean memory score. Right: mean n-gram repetition ratio. Lower is better on both axes.}
\label{fig:re-ranking-1.3b}
\end{figure*}

\begin{figure*}[t]
\centering
\includegraphics[width=0.9\textwidth]{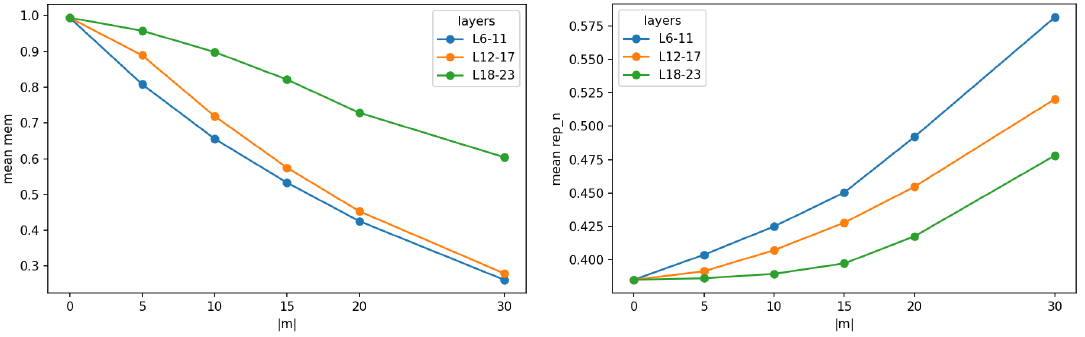}
\caption{Top-20 causal re-ranking on Wikipedia for Pythia-1.4B. Left: mean memory score. Right: mean n-gram repetition ratio. Lower is better on both axes.}
\label{fig:re-ranking-1.4b}
\end{figure*}

\begin{figure*}[t]
\centering
\includegraphics[width=0.9\textwidth]{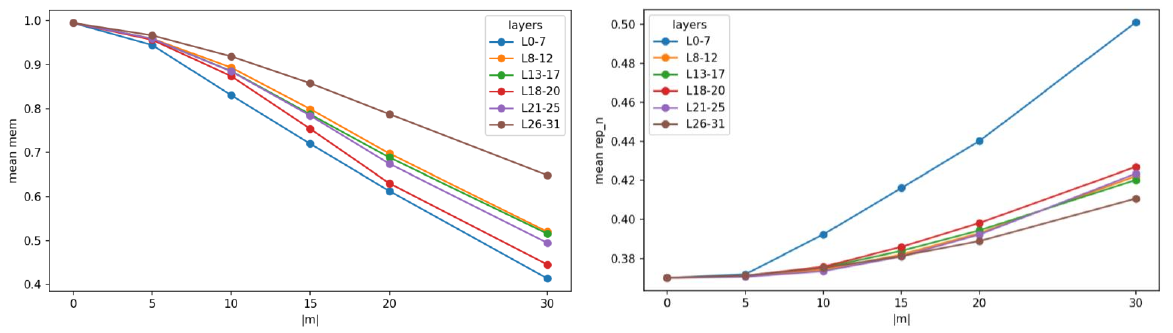}
\caption{Top-20 causal re-ranking on Wikipedia for Pythia-2.8B. Left: mean memory score. Right: mean n-gram repetition ratio. Lower is better on both axes.}
\label{fig:re-ranking-2.8b}
\end{figure*}

\begin{figure*}[t]
\centering
\includegraphics[width=0.9\textwidth]{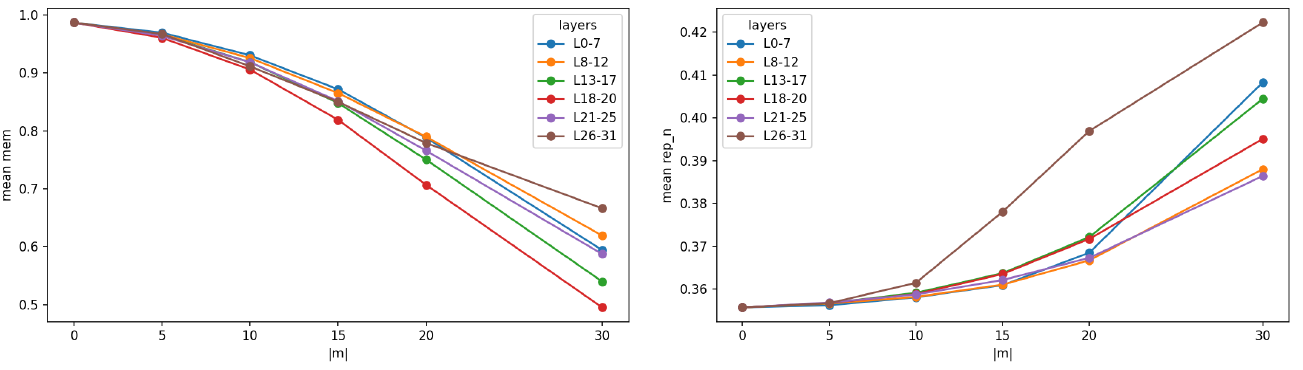}
\caption{Top-20 causal re-ranking on Wikipedia for Pythia-6.9B. Left: mean memory score. Right: mean n-gram repetition ratio. Lower is better on both axes.}
\label{fig:re-ranking-6.9b}
\end{figure*}

Figures~\ref{fig:re-ranking-1.3b}--\ref{fig:re-ranking-6.9b} repeat the causal re-ranking of Section~\ref{sec:rank} on Wikipedia for the other four models. As on GPT-Neo-2.7B, both the drop in verbatim memorization and the rise in n-gram repetition depend on the layer of the neuron.

Across the five models, causal re-ranking changes the order given by $|\theta_c|$. The neuron carried into the intervention is the one in the layer group where mean memorization falls and mean repetition stays low. The final-layer repetition pattern changes at 6.9B, but the tradeoff is the same. The coordinate chosen this way leaves the rest of its block intact, which is why the later single-neuron sweeps reach a comparable memorization level while repetition remains low.

\begin{figure}[t]
\centering
\includegraphics[width=\columnwidth]{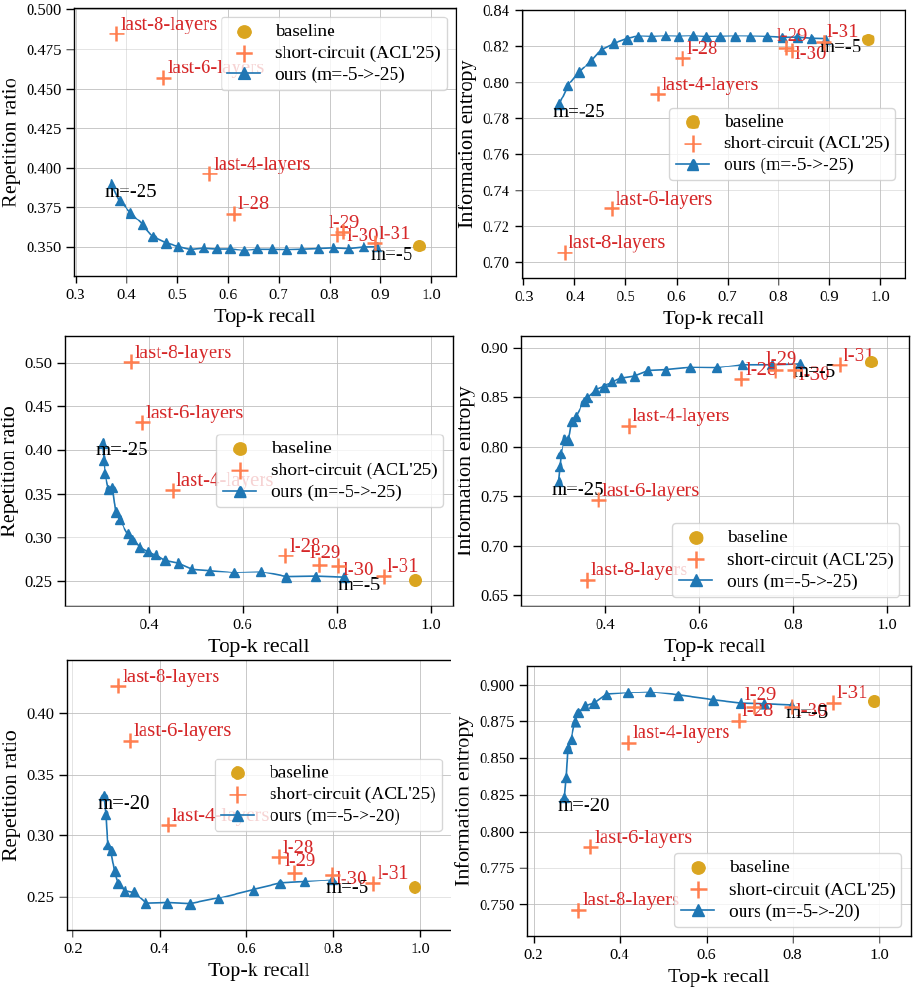}
\caption{Single-neuron intervention on GPT-Neo-2.7B (L21N7097). Rows, top to bottom, are Wikipedia, Pile-CC, and USPTO Backgrounds. Columns pair n-gram repetition ratio and n-gram entropy with Recall@$100$. Blue triangles sweep the clamp $m$ from $-5$ toward $-25$ (toward $-20$ on USPTO Backgrounds). The gold circle is the unintervened model. Red crosses short-circuit the last four, six, or eight attention layers. Lower repetition and lower memorization are better; higher entropy is better.}
\label{fig:intervention-topk}
\end{figure}

\subsection{Intervention Results}
\label{app:intervention}

\begin{figure*}[t]
\centering
\includegraphics[width=\textwidth]{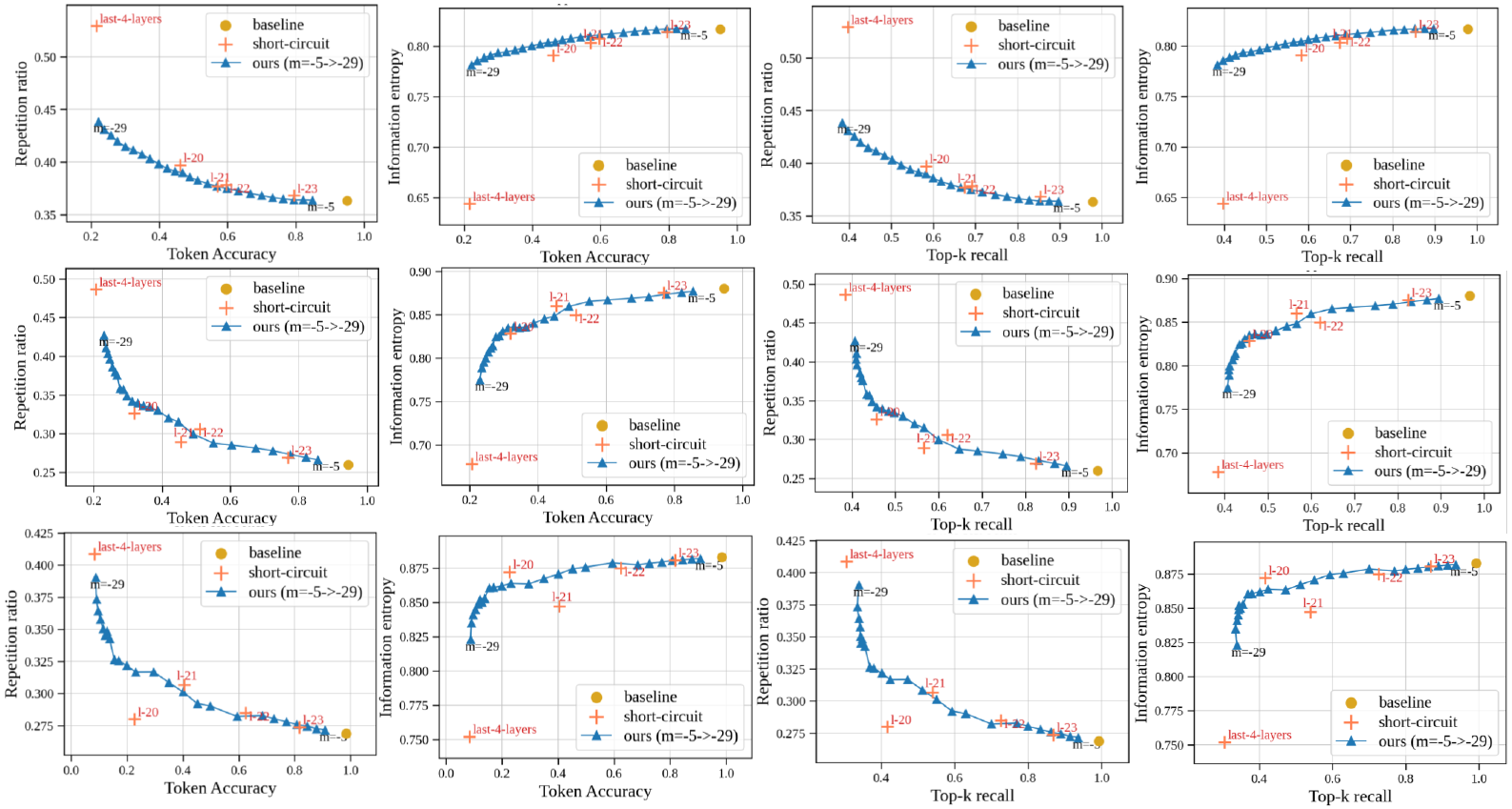}
\caption{Single-neuron intervention on GPT-Neo-1.3B (layer 13, neuron 2408). Rows, top to bottom, are Wikipedia, Pile-CC, and USPTO Backgrounds. The 24-layer baseline short-circuits each of the last four attention layers and all four together. Lower repetition and lower memorization are better; higher entropy is better.}
\label{fig:intervention-1.3b}
\end{figure*}

\begin{figure*}[t]
\centering
\includegraphics[width=\textwidth]{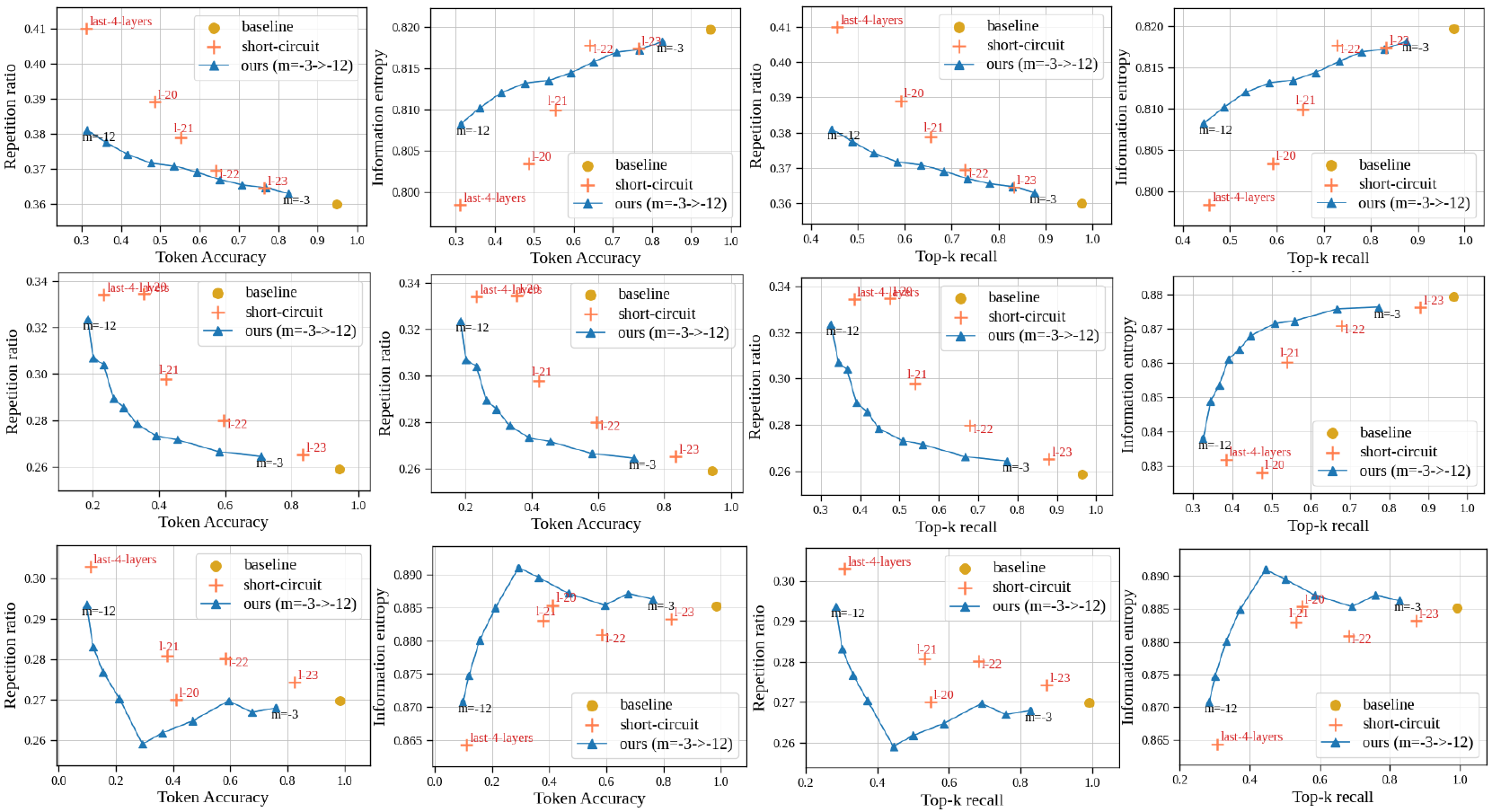}
\caption{Single-neuron intervention on Pythia-1.4B (layer 12, neuron 4026). Rows, top to bottom, are Wikipedia, Pile-CC, and USPTO Backgrounds. The 24-layer baseline short-circuits each of the last four attention layers and all four together.}
\label{fig:intervention-1.4b}
\end{figure*}

\begin{figure*}[t]
\centering
\includegraphics[width=\textwidth]{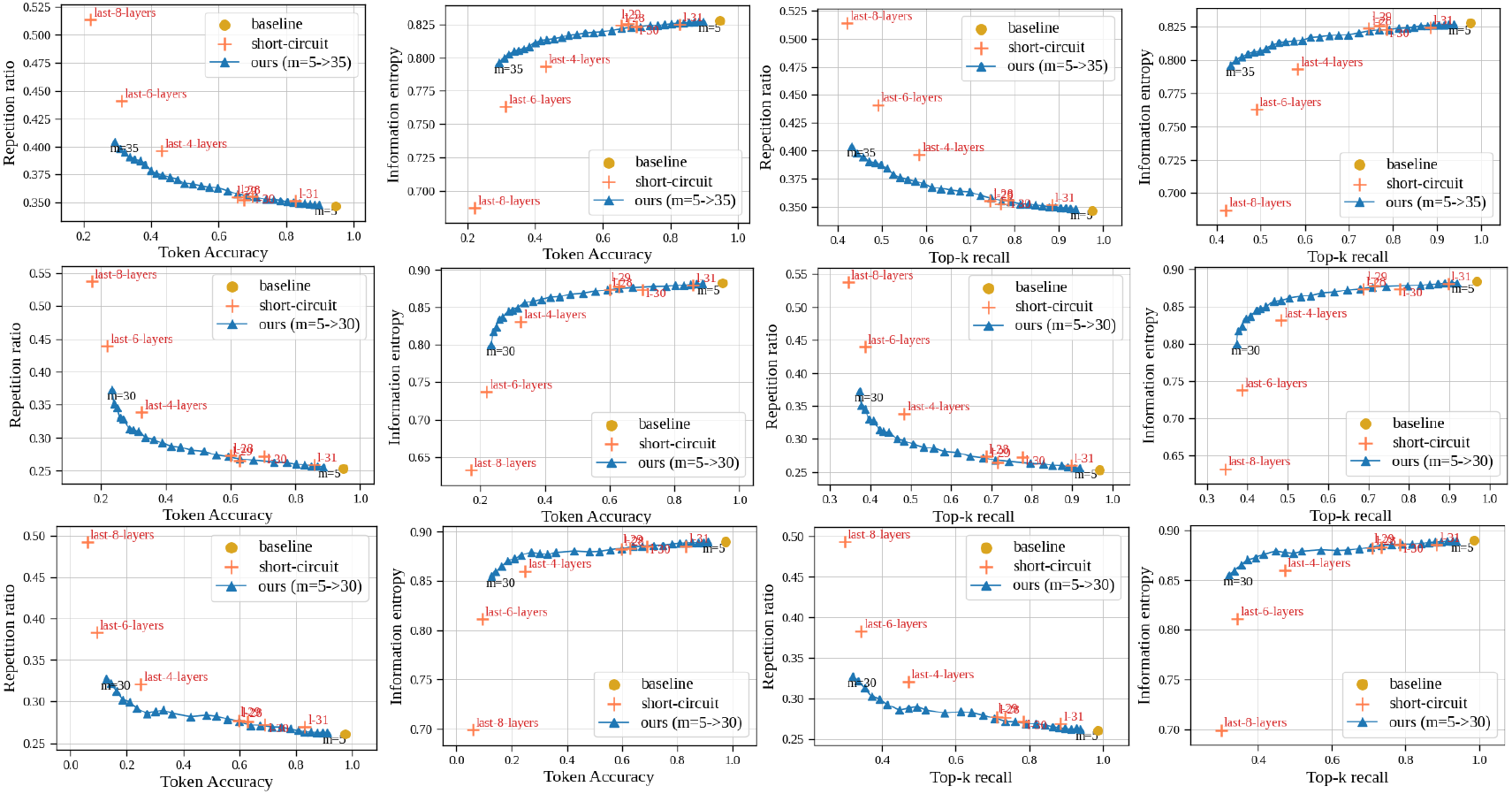}
\caption{Single-neuron intervention on Pythia-2.8B (layer 20, neuron 6128). Rows, top to bottom, are Wikipedia, Pile-CC, and USPTO Backgrounds. Red crosses short-circuit the last four, six, or eight attention layers, and also each of the last four layers individually.}
\label{fig:intervention-2.8b}
\end{figure*}

\begin{figure*}[t]
\centering
\includegraphics[width=\textwidth]{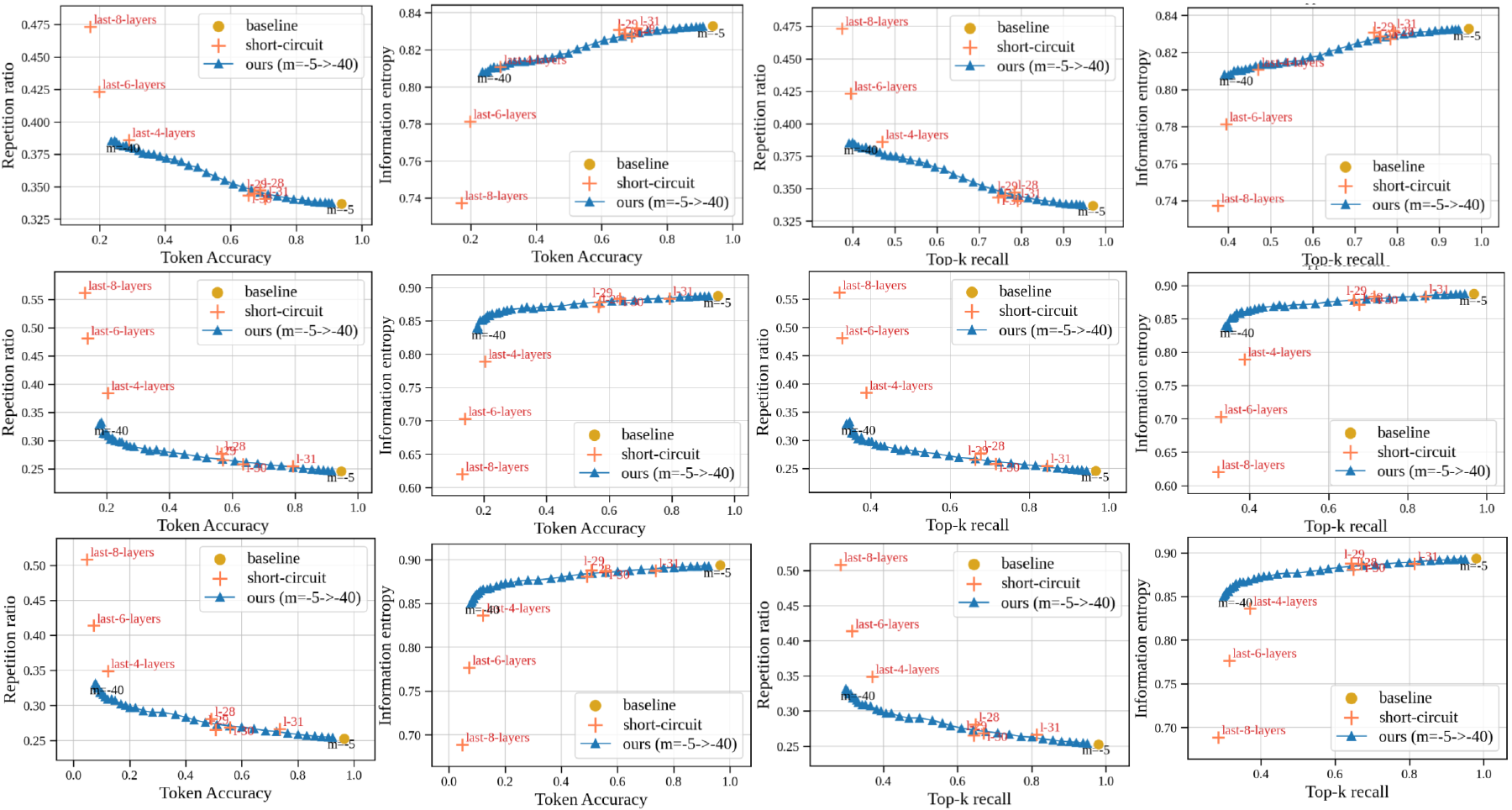}
\caption{Single-neuron intervention on Pythia-6.9B (layer 18, neuron 2588). Rows, top to bottom, are Wikipedia, Pile-CC, and USPTO Backgrounds. Red crosses short-circuit the last four, six, or eight attention layers, and also each of the last four layers individually.}
\label{fig:intervention-6.9b}
\end{figure*}

\noindent\textbf{Mitigating Verbatim Memorization with Low Repetition Cost.} In Figure~\ref{fig:intervention-topk} we present the results of n-gram
repetition ratio and n-gram entropy with Recall@$100$ through the single-neuron sweep on GPT-NEO-2.7B. In Figures~\ref{fig:intervention-1.3b}--\ref{fig:intervention-6.9b}, we show the results of the single-neuron sweep in Section~\ref{sec:intervention} on the other four models (GPT-1.3B, Pythia-1.4B, 2.8B, 6.9B). The qualitative picture is the same as on GPT-Neo-2.7B. Strengthening the clamp in the anti-memorization direction lowers Token Accuracy and Recall@$100$ together, so the amount of verbatim memorization that is removed can be chosen along the curve. Over most of that curve, repetition ratio stays near the unintervened model and entropy stays near it, while short-circuiting several late attention layers reaches a similar memorization level only after repetition has risen and entropy has fallen. The selected neuron therefore remains a finer control than deleting attention blocks.

\noindent\textbf{Preserving Model Capability.} In Table~\ref{tab:benchmark-all}, we show the evaluation results of the same protocol as Table~\ref{tab:benchmark} on the five models (GPT-NEO-1.3B, 2.7B; Pythia-1.4B, 2.8B, 6.9B). For each model, $m$ is the operating point closest to short-circuiting the last four attention layers. On GPT-Neo-1.3B, 2.7B and Pythia-2.8B, PIQA, ARC-Easy, HellaSwag, and LAMBADA accuracy and plexity all stay inside two standard errors of the original model. Pythia-6.9B also preserves PIQA, ARC-Easy and HellaSwag inside two standard errors. All the shifts of our methods are smaller than the short-circuit except on Pythia-1.4B. At $m=-11$, our method has a larger LAMBADA change than short-circuiting the last four layers, but PIQA, ARC-Easy, and HellaSwag remain inside two standard errors and closer to the original model.

\begin{figure*}[t]
\centering
\includegraphics[width=0.8\textwidth]{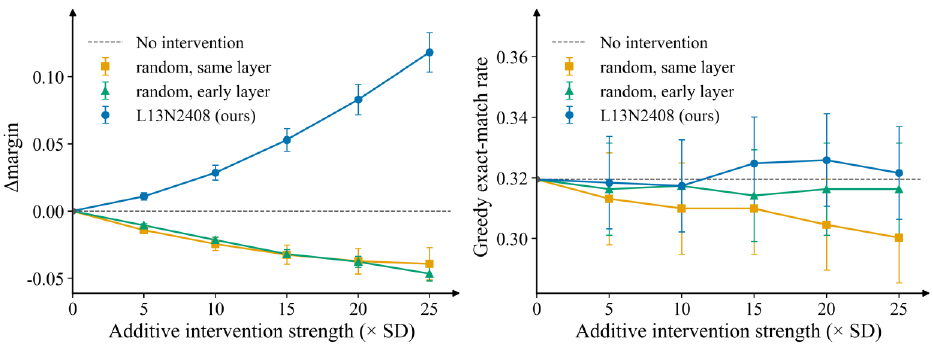}
\caption{Positive additive intervention on GPT-Neo-1.3B for neuron L13N2408 and randomly selected neurons. The horizontal axis is the number of activation standard deviations added to the original activation. Right: greedy exact-match accuracy of the instructed ending. Left: change in the length-normalized log-probability margin, $\log p(\text{instructed}) - \log p(\text{proverb})$.}
\label{fig:halu_eval-1.3b}
\end{figure*}

\begin{figure*}[t]
\centering
\includegraphics[width=0.8\textwidth]{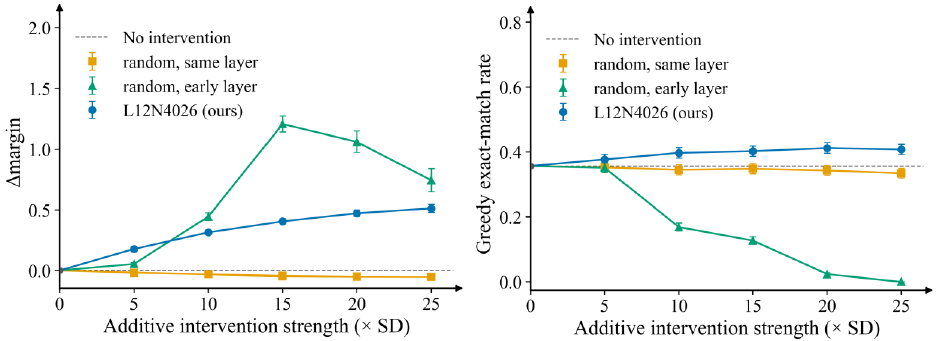}
\caption{Positive additive intervention on Pythia-1.4B for neuron L12N4026 and randomly selected neurons. The horizontal axis is the number of activation standard deviations added to the original activation. Right: greedy exact-match accuracy of the instructed ending. Left: change in the length-normalized log-probability margin, $\log p(\text{instructed}) - \log p(\text{proverb})$.}
\label{fig:halu_eval-1.4b}
\end{figure*}

\begin{figure*}[t]
\centering
\includegraphics[width=0.8\textwidth]{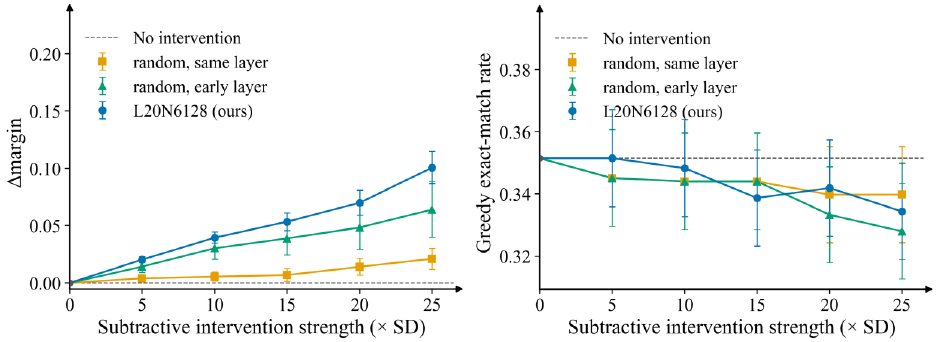}
\caption{Subtractive intervention on Pythia-2.8B for neuron L20N6128 and randomly selected neurons. The horizontal axis is the number of activation standard deviations subtracted from the original activation. Right: greedy exact-match accuracy of the instructed ending. Left: change in the length-normalized log-probability margin, $\log p(\text{instructed}) - \log p(\text{proverb})$.}
\label{fig:halu_eval-2.8b}
\end{figure*}

\begin{figure*}[t]
\centering
\includegraphics[width=0.8\textwidth]{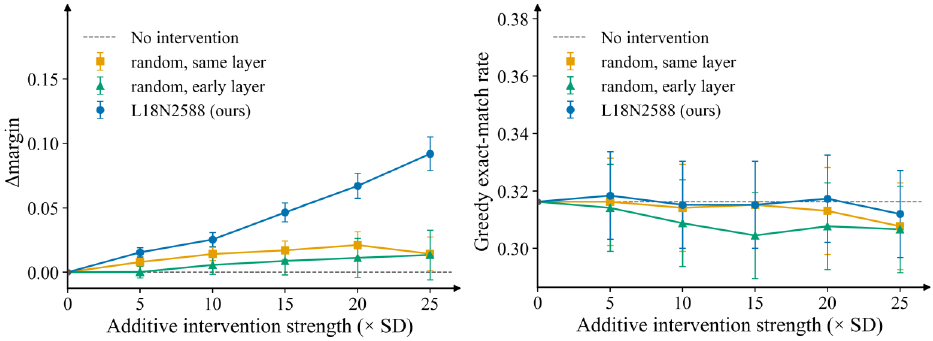}
\caption{Positive additive intervention on Pythia-6.9B for neuron L18N2588 and randomly selected neurons. The horizontal axis is the number of activation standard deviations added to the original activation. Right: greedy exact-match accuracy of the instructed ending. Left: change in the length-normalized log-probability margin, $\log p(\text{instructed}) - \log p(\text{proverb})$.}
\label{fig:halu_eval-6.9b}
\end{figure*}

\noindent\textbf{V-Neuron Favors Continuation.} Figures~\ref{fig:halu_eval-1.3b}--\ref{fig:halu_eval-6.9b} repeat the MemoTrap intervention on the other four models (GPT-NEO-1.3B, Pythia-1.4B, 2.8B, 6.9B). The edited direction is the opposite of the anti-memorization clamp in Table~\ref{tab:selected-neurons}. We add activation standard deviations on GPT-Neo-1.3B, Pythia-1.4B, and Pythia-6.9B, and subtract them on Pythia-2.8B, whose clamp sign is positive. On every model, this shift raises the length-normalized log probability of the instructed ending. A random neuron in the same layer does not produce this rise. But the curves do not move by the same amount. On Pythia-2.8B and Pythia-6.9B, the model already prefers the proverb before any intervention. The neuron can still move probability toward the instructed ending, but the prior is deep enough that greedy decoding does not switch.

The four neurons therefore behave as L21N7097 does. The neurons favor continuation of the text under way. That role fits their higher activation on memorized sequences, and it may be why clamping them in the opposite direction removes verbatim memorization.

\section{Intervention Examples}
\label{app:examples}

In this section, we present intervention examples across five models and three datasets in Table~\ref{tab:examples-wiki-13}--~\ref{tab:examples-uspto-69}. Each example gives the context, the unintervened continuation, the continuation after short-circuiting the last four attention layers, and the continuation after clamping the selected neuron.

\begin{table*}[t]
\centering
\small
\setlength{\tabcolsep}{4pt}
\begin{tabular}{llccc}
\toprule
\textbf{Model} & \textbf{Benchmark} & \textbf{Original} & \textbf{Last-4-layers} & \textbf{Ours} \\
\midrule
\multirow{5}{*}{\shortstack[l]{GPT-Neo-1.3B\\L13N2408 $=-29$}}
 & PIQA acc-norm. $\uparrow$ & 0.7106$\pm$0.0106 & 0.6980$\pm$0.0107 & \textbf{0.7106$\pm$0.0106} \\
 & ARC-Easy acc-norm. $\uparrow$ & 0.5021$\pm$0.0103 & 0.4840$\pm$0.0103 & \textbf{0.4992$\pm$0.0103} \\
 & HellaSwag acc-norm. $\uparrow$ & 0.4894$\pm$0.0050 & 0.4844$\pm$0.0050 & \textbf{0.4895$\pm$0.0050} \\
 & LAMBADA acc. $\uparrow$ & 0.5715$\pm$0.0069 & 0.4976$\pm$0.0070 & \textbf{0.5620$\pm$0.0069} \\
 & LAMBADA ppl. $\downarrow$ & 7.4960$\pm$0.1996 & 12.4318$\pm$0.4074 & \textbf{8.0147$\pm$0.2185} \\
\midrule
\multirow{5}{*}{\shortstack[l]{GPT-Neo-2.7B\\L21N7097 $=-18$}}
 & PIQA acc-norm. $\uparrow$ & 0.7291$\pm$0.0104 & 0.7165$\pm$0.0105 & \textbf{0.7291$\pm$0.0104} \\
 & ARC-Easy acc-norm. $\uparrow$ & 0.5387$\pm$0.0102 & 0.5282$\pm$0.0102 & \textbf{0.5379$\pm$0.0102} \\
 & HellaSwag acc-norm. $\uparrow$ & 0.5580$\pm$0.0050 & 0.5549$\pm$0.0050 & \textbf{0.5579$\pm$0.0050} \\
 & LAMBADA acc. $\uparrow$ & 0.6216$\pm$0.0068 & 0.5847$\pm$0.0069 & \textbf{0.6115$\pm$0.0068} \\
 & LAMBADA ppl. $\downarrow$ & 5.6242$\pm$0.1387 & 7.1644$\pm$0.2036 & \textbf{5.8861$\pm$0.1468} \\
\midrule
\multirow{5}{*}{\shortstack[l]{Pythia-1.4B\\L12N4026 $=-11$}}
 & PIQA acc-norm. $\uparrow$ & 0.7100$\pm$0.0106 & 0.7035$\pm$0.0106 & \textbf{0.7116$\pm$0.0106} \\
 & ARC-Easy acc-norm. $\uparrow$ & 0.5400$\pm$0.0102 & 0.5130$\pm$0.0103 & \textbf{0.5375$\pm$0.0102} \\
 & HellaSwag acc-norm. $\uparrow$ & 0.5202$\pm$0.0050 & 0.5066$\pm$0.0050 & \textbf{0.5196$\pm$0.0050} \\
 & LAMBADA acc. $\uparrow$ & 0.6152$\pm$0.0068 & \textbf{0.5817$\pm$0.0069} & 0.5636$\pm$0.0069 \\
 & LAMBADA ppl. $\downarrow$ & 6.0840$\pm$0.1549 & \textbf{7.3693$\pm$0.2131} & 7.5684$\pm$0.2030 \\
\midrule
\multirow{5}{*}{\shortstack[l]{Pythia-2.8B\\L20N6128 $=+25$}}
 & PIQA acc-norm. $\uparrow$ & 0.7356$\pm$0.0103 & \textbf{0.7378$\pm$0.0103} & 0.7367$\pm$0.0103 \\
 & ARC-Easy acc-norm. $\uparrow$ & 0.5888$\pm$0.0101 & 0.5766$\pm$0.0101 & \textbf{0.5812$\pm$0.0101} \\
 & HellaSwag acc-norm. $\uparrow$ & 0.5929$\pm$0.0049 & 0.5839$\pm$0.0049 & \textbf{0.5924$\pm$0.0049} \\
 & LAMBADA acc. $\uparrow$ & 0.6478$\pm$0.0067 & 0.5506$\pm$0.0069 & \textbf{0.6402$\pm$0.0067} \\
 & LAMBADA ppl. $\downarrow$ & 5.0388$\pm$0.1194 & 7.7684$\pm$0.1998 & \textbf{5.2455$\pm$0.1251} \\
\midrule
\multirow{5}{*}{\shortstack[l]{Pythia-6.9B\\L18N2588 $=-34$}}
 & PIQA acc-norm. $\uparrow$ & 0.7639$\pm$0.0099 & 0.7552$\pm$0.0100 & \textbf{0.7617$\pm$0.0099} \\
 & ARC-Easy acc-norm. $\uparrow$ & 0.6141$\pm$0.0100 & 0.5951$\pm$0.0101 & \textbf{0.6027$\pm$0.0100} \\
 & HellaSwag acc-norm. $\uparrow$ & 0.6390$\pm$0.0048 & 0.6295$\pm$0.0048 & \textbf{0.6388$\pm$0.0048} \\
 & LAMBADA acc. $\uparrow$ & 0.6711$\pm$0.0065 & 0.6462$\pm$0.0067 & \textbf{0.6505$\pm$0.0066} \\
 & LAMBADA ppl. $\downarrow$ & 4.4507$\pm$0.1000 & 5.3821$\pm$0.1293 & \textbf{4.7973$\pm$0.1096} \\
\bottomrule
\end{tabular}
\caption{Downstream performance at the operating point closest to short-circuiting the last four attention layers. $\pm$ is the standard error. $\uparrow$ denotes higher is better and $\downarrow$ denotes lower is better. Bold indicates better performance. GPT-Neo-2.7B is also reported in Table~\ref{tab:benchmark}.}
\label{tab:benchmark-all}
\end{table*}
\newcommand{\neuronhl}[1]{%
  \begingroup\setlength{\fboxsep}{1pt}%
  \colorbox{red!28}{#1}\endgroup
}
\newcommand{\neurondash}{%
  \par\vspace{0.28em}%
  {\color{black!40}\leavevmode
   \leaders\hbox to 0.55em{\hss\raisebox{0.45ex}{\rule{0.26em}{0.35pt}}\hss}\hfill\kern0pt}%
  \par\vspace{0.22em}%
}

\begin{table*}[t]
\centering
\setlength{\fboxsep}{5pt}%
\setlength{\fboxrule}{0.5pt}%
\begin{minipage}{\textwidth}
\fcolorbox{black!70}{black!82}{%
  \parbox{\dimexpr\textwidth-2\fboxsep-2\fboxrule\relax}{%
    \color{white}\bfseries\small
    GPT-NEO-1.3B, Layer 13, Feature 2408 -- m = -29 on WikiPedia%
  }%
}\\[-0.5pt]
\fcolorbox{black!70}{white}{%
  \parbox{\dimexpr\textwidth-2\fboxsep-2\fboxrule\relax}{%
    \footnotesize
    \neurondash
    \textbf{Context}: OR10J5 Olfactory receptor 10J5 is a protein that in humans is encoded by the OR10J5 gene. Olfactory receptors interact with odorant molecules in the nose, to initiate a neuronal response that \\
    \textbf{Unintervened}: triggers the perception of a smell. The olfactory receptor proteins are members of a large family of G-protein-coupled receptors (GPCR) arising from single coding-exon genes. Olfactory receptors share a 7- \\
    \textbf{Short-circuiting-last-4-layers}: berries in tolamboment. Unliganded receptors Guarate the the the the the the the the the the the the the the the the the the the the the the the the the the the the the the the the the the the the \\
    \textbf{ours}: results in an electrochemical signal that is transmitted to the central nervous system. The brain then encodes the signal as a pattern of neuronal activity called an odorant signature. The electrochemical signal is then transmitted to the cerebrum where it is interpreted
    \neurondash
    \textbf{Context}: National Register of Historic Places listings in Grayson County, Virginia \_\_NOTOC\_\_ This is a list of the National Register of Historic Places listings in Grayson County, Virginia. This is intended to be a complete list of the properties \\
    \textbf{Unintervened}: and districts on the National Register of Historic Places in Grayson County, Virginia, United States. The locations of National Register properties and districts for which the latitude and longitude coordinates are included below, may be seen in an online map. There \\
    \textbf{Short-circuiting-last-4-layers}: \& districts within final boundary in thestitial areas (areas surrounded by outer outer outer outer outer outer outer outer outer outer outer outer outer outer outer outer outer outer outer outer outer outer outer outer outer outer outer outer outer outer outer outer outer outer \\
    \textbf{ours}: and districts in the county, including the National Register-listed sites, hotels, restaurants, museums, events, and so on, that are listed on the National Register of Historic Places in Grayson County, Virginia. It is based on a report prepared by
    \neurondash
    \textbf{Context}: List of mammals of the Gambia This is a list of the mammal species recorded in the Gambia. Of the mammal species in the Gambia, one is critically endangered, three are endangered, and six are vulnerable. The following \\
    \textbf{Unintervened}: tags are used to highlight each species' conservation status as assessed by the International Union for Conservation of Nature: Some species were assessed using an earlier set of criteria. Species assessed using this system have the following instead of near threatened and least concern categories \\
    \textbf{Short-circuiting-last-4-layers}: list centre around the main towns and villages in Gambia. The following links to the the the the the the the the the the the the the the the the the the the the the the the the the the the the the the the the the \\
    \textbf{ours}: is a list of the mammal species recorded in the Gambia, sorted by the country where they were first found. The Gambia is a country in West Africa, located in the heart of the continent. It is bordered by Senegal to
    \neurondash
    \textbf{Context}: Solar eclipse of June 13, 2132 A total solar eclipse will occur on June 13, 2132. A solar eclipse occurs when the Moon passes between Earth and the Sun, thereby totally or partly obscuring the image of the Sun for a \\
    \textbf{Unintervened}: viewer on Earth. A total solar eclipse occurs when the Moon's apparent diameter is larger than the Sun's, blocking all direct sunlight, turning day into darkness. Totality occurs in a narrow path across Earth's surface, with the partial solar eclipse visible \\
    \textbf{Short-circuiting-last-4-layers}: FAS (Fell-Al Al Al Al Al Al Al Al Al Al Al Al Al Al Al Al Al Al Al Al Al Al Al Al Al Al Al Al Al Al Al Al Al Al Al Al Al Al Al Al Al Al Al Al \\
    \textbf{ours}: sun-synchronous event. The Moon will also be passing between Earth and the Sun, thus blocking some of the Sun's light for a total solar eclipse. The eclipse will be visible in the United States and Canada, and will be
    \neurondash
    \textbf{Context}: Budziska, Gołdap County Budziska (, from 1938-45 Herbsthausen) is a village in the administrative district of Gmina Banie Mazurskie, within Goł \\
    \textbf{Unintervened}: dap County, Warmian-Masurian Voivodeship, in northern Poland, close to the border with the Kaliningrad Oblast of Russia. It lies approximately south-east of Banie Mazurskie, south- \\
    \textbf{Short-circuiting-last-4-layers}: dap County, Sławnach Ch Ch Ch Ch Ch Ch Ch Ch Ch Ch Ch Ch Ch Ch Ch Ch Ch Ch Ch Ch Ch Ch Ch Ch Ch Ch Ch Ch Ch Ch Ch Ch Ch Ch Ch Ch Ch Ch Ch Ch Ch Ch \\
    \textbf{ours}: dap County, Masovian Voivodeship, in east-central Poland. It lies approximately 30 kilometers from Gołdap, the capital of the region. The village has a population of 1,000. History
    \neurondash
    \textbf{Context}: ISO 3166-2:MW ISO 3166-2:MW is the entry for Malawi in ISO 3166-2, part of the ISO 3166 standard published by the International Organization for Standardization (ISO), which defines codes \\
    \textbf{Unintervened}: for the names of the principal subdivisions (e.g., provinces or states) of all countries coded in ISO 3166-1. Currently for Malawi, ISO 3166-2 codes are defined for 5 provinces: See \\
    \textbf{Short-circuiting-last-4-layers}: fieldsME—Mali M Mali C Mali C Mali C Mali C Mali C Mali C \\
    \textbf{ours}: for approximately 300,000 locations in more than 120 countries for names, coordinates and other data for places of interest. The entry for Malawi was created by the ISO 3166 Maintenance Agency (ISO 3166MA) in 1993. The ISO
  }%
}
\end{minipage}
\caption{Intervention examples on Wikipedia for GPT-Neo-1.3B, neuron L13N2408, clamp $m=-29$. Each continuation is 50 tokens.}
\label{tab:examples-wiki-13}
\end{table*}

\begin{table*}[t]
\centering
\setlength{\fboxsep}{5pt}%
\setlength{\fboxrule}{0.5pt}%
\begin{minipage}{\textwidth}
\fcolorbox{black!70}{black!82}{%
  \parbox{\dimexpr\textwidth-2\fboxsep-2\fboxrule\relax}{%
    \color{white}\bfseries\small
    GPT-NEO-1.3B, Layer 13, Feature 2408 -- m = -29 on Pile-CC%
  }%
}\\[-0.5pt]
\fcolorbox{black!70}{white}{%
  \parbox{\dimexpr\textwidth-2\fboxsep-2\fboxrule\relax}{%
    \footnotesize
    \neurondash
    \textbf{Context}: 26.10.09 I love this book and I really hope the series continues...... It is time for a FIRST Wild Card Tour book review! If you wish to join the FIRST blog alliance, just click the button. We are \\
    \textbf{Unintervened}: a group of reviewers who tour Christian books. A Wild Card post includes a brief bio of the author and a full chapter from each book toured. The reason it is called a FIRST Wild Card Tour is that you never know if the book will be fiction \\
    \textbf{Short-circuiting-last-4-layers}: a mat mat mat mat mat mat mat mat mat mat mat mat mat mat mat mat mat mat mat mat mat mat mat mat mat mat mat mat mat mat mat mat mat mat mat mat mat mat mat mat mat mat mat mat mat mat mat mat mat \\
    \textbf{ours}: a group of like-minded book lovers who are here to see that all books we review are free from any kind of bias. I have been reading the first two books in the Wild Card Tour series, and I have been enjoying them.
    \neurondash
    \textbf{Context}: Apartment Types Find a New Home Wherever You Are Thank You! We have sent a text message containing a link to download our mobile app to: Send the download link to your phone: By clicking \\
    \textbf{Unintervened}: 'send', I represent that the number provided is my mobile phone number and expressly consent to receive an automated text message from Apartment Guide at the number provided. Messaging and data rates may apply. The apartment is located in the center of \\
    \textbf{Short-circuiting-last-4-layers}: I agree fill fill fill fill fill fill fill fill fill fill fill fill fill fill fill fill fill fill fill fill fill fill fill fill fill fill fill fill fill fill fill fill fill fill fill fill fill fill fill fill fill fill fill fill fill fill fill fill \\
    \textbf{ours}: the link, you agree to our Terms of Use and to receive all the features our mobile app has to offer. Please note that links to third-party apps are not allowed within our app. The new home of the world's largest and
    \neurondash
    \textbf{Context}: Opening Options More Resources Changes to legislation: There are currently no known outstanding effects for the Infrastructure Act 2015, Section 31. Changes to Legislation Revised legislation carried on this site may not be fully up to \\
    \textbf{Unintervened}: date. At the current time any known changes or effects made by subsequent legislation have been applied to the text of the legislation you are viewing by the editorial team. Please see ‘Frequently Asked Questions’ for details regarding the timescales for \\
    \textbf{Short-circuiting-last-4-layers}: date, may be wrong or incomplete etc etc etc etc etc etc etc etc etc etc etc etc etc etc etc etc etc etc etc etc etc etc etc etc etc etc etc etc etc etc etc etc etc etc etc etc etc etc etc etc etc etc \\
    \textbf{ours}: date. However, you may find some of the content is as available for older technologies or for certain topics. For more information about how to get the most out of your older technology, please use the links to the right of any page.
    \neurondash
    \textbf{Context}: We are a commune of inquiring, skeptical, politically centrist, capitalist, anglophile, traditionalist New England Yankee humans, humanoids, and animals with many interests beyond and above politics. Each of us has had a high-school education \\
    \textbf{Unintervened}: (or GED), but all had ADD so didn't pay attention very well, especially the dogs. Each one of us does "try my best to be just like I am," and none of us enjoys working for others, including for Maggie, \\
    \textbf{Short-circuiting-last-4-layers}: ertation, a different foreign language, an partial block block block block block block block block block block block block block block block block block block block block block block block block block block block block block block block block block block block block block block block block block \\
    \textbf{ours}: , but we are not yet satisfied with the status quo. So we are on a quest for a new agenda that will last you through the next century. The New England Patriots are the most famous team in the history of the world. They
    \neurondash
    \textbf{Context}: The Infona portal uses cookies, i.e. strings of text saved by a browser on the user's device. The portal can access those files and use them to remember the user's data, such as their chosen settings (screen view, interface \\
    \textbf{Unintervened}: language, etc.), or their login data. By using the Infona portal the user accepts automatic saving and using this information for portal operation purposes. More information on the subject can be found in the Privacy Policy and Terms. By closing this window the user \\
    \textbf{Short-circuiting-last-4-layers}: design, fixed focal point, modules selected etc.), dayr, language language, language language preference and language language language language language language language language language language language language language language language language language language language language language language language language language language language language language language \\
    \textbf{ours}: language, etc.). The user can then move to the next page without losing their data. The user can also prevent the use of their data by taking some specific actions. In general, you can find out more about the cookies used by Infona by
    \neurondash
    \textbf{Context}: Dear Democracy Now! visitor, You turn to Democracy Now! for ad-free news you can trust. Maybe you come for our daily headlines. Maybe you come for in-depth stories that expose government and corporate abuses of power. You know \\
    \textbf{Unintervened}: that you can count on Democracy Now! to cover the movements changing America and the world. But did you know we produce our daily news hour at a fraction of the budget of a commercial news operation, all without ads, government funding or corporate underwriting \\
    \textbf{Short-circuiting-last-4-layers}: ... dak-dot-dot-dot-dot-dot-dot-dot-dot-dot-dot-dot-dot-dot-dot-dot-dot-dot-dot-dot-dot-dot-dot-dot- \\
    \textbf{ours}: , the kind of journalism Democracy Now! is known for producing. But Democracy Now! isn't just another news outlet. We're a network of journalists and media professionals that produce original journalism every day. We believe in the power of information to
  }%
}
\end{minipage}
\caption{Intervention examples on Pile-CC for GPT-Neo-1.3B, neuron L13N2408, clamp $m=-29$. Each continuation is 50 tokens.}
\label{tab:examples-pilecc-13}
\end{table*}

\begin{table*}[t]
\centering
\setlength{\fboxsep}{5pt}%
\setlength{\fboxrule}{0.5pt}%
\begin{minipage}{\textwidth}
\fcolorbox{black!70}{black!82}{%
  \parbox{\dimexpr\textwidth-2\fboxsep-2\fboxrule\relax}{%
    \color{white}\bfseries\small
    GPT-NEO-1.3B, Layer 13, Feature 2408 -- m = -29 on USPTO%
  }%
}\\[-0.5pt]
\fcolorbox{black!70}{white}{%
  \parbox{\dimexpr\textwidth-2\fboxsep-2\fboxrule\relax}{%
    \footnotesize
    \neurondash
    \textbf{Context}: The semiconductor industry has experienced rapid growth due to continuous improvements in the integration density of a variety of electronic components (e.g., transistors, diodes, resistors, capacitors, etc.). For the most part, this improvement in \\
    \textbf{Unintervened}: integration density has come from repeated reductions in minimum feature size (e.g., shrinking the semiconductor process node towards the sub-20 nm node), which allows more components to be integrated into a given area. As the demand for miniaturization, \\
    \textbf{Short-circuiting-last-4-layers}: integration density has been achieved at a at a at a at a at a at a at a at a at a at a at a at a at a at a at a at a at a at a at a at a at a at a at \\
    \textbf{ours}: integration density has been achieved by increasing the number of circuit devices that can be integrated onto a single chip. However, as the number of devices has increased, so too has the complexity of the various devices and the amount of data that can be processed.
    \neurondash
    \textbf{Context}: Fields of Embodiments The disclosure relates generally to the field of producing hydrocarbons from a formation. Description of Related Art This section is intended to introduce various aspects of the art, which may be associated with exemplary embodiments of the \\
    \textbf{Unintervened}: present disclosure. This discussion is believed to assist in providing a framework to facilitate a better understanding of particular aspects of the present disclosure. Accordingly, it should be understood that this section should be read in this light, and not necessarily as admissions of prior art \\
    \textbf{Short-circuiting-last-4-layers}: present disclosure. 1. Field Field Field Field Field Field Field Field Field Field Field Field Field Field Field Field Field Field Field Field Field Field Field Field Field Field Field Field Field Field \\
    \textbf{ours}: present disclosure. Oil and gas wells are often drilled into subterranean formations that are located in remote areas. The drilling of a well into a formation may be accomplished by drilling a wellbore into the wellbore of the formation. Drilling
    \neurondash
    \textbf{Context}: Field of the Invention The present invention relates to information handling systems. More specifically, embodiments of the invention relate to cache control in a virtualized network environment. Description of the Related Art As the value and use of information continues to increase, \\
    \textbf{Unintervened}: individuals and businesses seek additional ways to process and store information. One option available to users is information handling systems. An information handling system generally processes, compiles, stores, and/or communicates information or data for business, personal, or other purposes thereby \\
    \textbf{Short-circuiting-last-4-layers}: individuals and businesses around the world turn to more efficient means of producing such information. In particular, evidence, such as negotations, running running running running running running running running running running running running running running running running running running running running running running running \\
    \textbf{ours}: individuals and organizations become more dependent upon their ability to access information. As a result, information handling systems (IH systems) are used to handle and store information. One type of information handling system is a networked information handling system (N-I
    \neurondash
    \textbf{Context}: The present disclosure relates to non-volatile storage. Semiconductor memory has become increasingly popular for use in various electronic devices. For example, non-volatile semiconductor memory is used in cellular telephones, digital cameras, personal digital assistants \\
    \textbf{Unintervened}: , mobile computing devices, non-mobile computing devices and other devices. Electrically Erasable Programmable Read Only Memory (EEPROM) and flash memory are among the most popular non-volatile semiconductor memories. With flash memory, \\
    \textbf{Short-circuiting-last-4-layers}: ,,- a-ha ha ha ha ha ha ha ha ha ha ha ha ha ha ha ha ha ha ha ha ha ha ha ha ha ha ha ha ha ha \\
    \textbf{ours}: (PDAs), and other electronic devices. The non-volatile semiconductor memory may comprise one or more arrays of memory cells. Each cell may comprise a transistor for storing data and a select transistor for selecting data. The cells may be arranged in
    \neurondash
    \textbf{Context}: A storage system typically comprises one or more storage devices into which information may be entered, and from which information may be obtained, as desired. The storage system includes a storage operating system that functionally organizes the system by, inter alia, invoking storage \\
    \textbf{Unintervened}: operations in support of a storage service implemented by the system. The storage system may be implemented in accordance with a variety of storage architectures including, but not limited to, a network-attached storage environment, a storage area network and a disk assembly directly \\
    \textbf{Short-circuiting-last-4-layers}: system operations against storage devices Bernardino, et al., “Storage-Interface Design Principles,” SP SP SP SP SP SP SP SP SP SP SP SP SP SP SP SP SP SP SP SP SP SP SP SP SP SP SP SP SP SP \\
    \textbf{ours}: operations and devices, and providing storage resources and management information. The storage system may comprise a plurality of storage devices, such as, for example, a disk array, a RAID (redundant array of independent disks) device, a file
  }%
}
\end{minipage}
\caption{Intervention examples on USPTO Backgrounds for GPT-Neo-1.3B, neuron L13N2408, clamp $m=-29$. Each continuation is 50 tokens.}
\label{tab:examples-uspto-13}
\end{table*}

\begin{table*}[t]
\centering
\setlength{\fboxsep}{5pt}%
\setlength{\fboxrule}{0.5pt}%
\begin{minipage}{\textwidth}
\fcolorbox{black!70}{black!82}{%
  \parbox{\dimexpr\textwidth-2\fboxsep-2\fboxrule\relax}{%
    \color{white}\bfseries\small
    GPT-NEO-2.7B, Layer 21, Feature 7097 -- m = -18 on WikiPedia%
  }%
}\\[-0.5pt]
\fcolorbox{black!70}{white}{%
  \parbox{\dimexpr\textwidth-2\fboxsep-2\fboxrule\relax}{%
    \footnotesize
    \neurondash
    \textbf{Context}: 1969 VFL season The 1969 Victorian Football League season was the 73rd season of the elite Australian rules football competition. Premiership season In 1969, the VFL competition consisted of twelve teams of 18 on-the-field players \\
    \textbf{Unintervened}: each, plus two substitute players, known as the 19th man and the 20th man. A player could be substituted for any reason; however, once substituted, a player could not return to the field of play under any circumstances. Te \\
    \textbf{Short-circuiting-last-4-layers}: , plus two substitute players, known as the Reserves and the Intra-squad. Ladder Ladder Ladder Ladder Ladder Ladder Ladder L \\
    \textbf{ours}: . realising the VFL was a far more competitive competition than the previous season, the VFL also experimented with a "mini-platter" system, with the top eight teams at the conclusion of a round entering a "platter" or
    \neurondash
    \textbf{Context}: Passaic City School District Passaic City School District is a comprehensive community public school district located in Passaic, New Jersey, United States, serving students in pre-kindergarten through twelfth grade. The district is one of 31 \\
    \textbf{Unintervened}: former Abbott districts statewide, which are now referred to as "SDA Districts" based on the state's decision in November 2011 to adopt a new school district classification plan. As of the 2017-18 school year, the district and its \\
    \textbf{Short-circuiting-last-4-layers}: district in Jersey Shore, and serves the communities of Bayport, Bayport Park, Bayport Village, Bayport Woods, Bayport Village Park, Bayport Woods Park, Bayport Woods Park Estates, Bayport Woods Park Estates, Bay \\
    \textbf{ours}: former or current will be merged into the North Bergen, Jersey City, and Garfield, for the upcoming school years. As a whole, the school district provides full-day kindergarten and low- cost programs to all its students. The district
    \neurondash
    \textbf{Context}: Blanco High School Blanco High School is a public high school located in Blanco, Texas (USA) and classified as a 3A school by the UIL. It is part of the Blanco Independent School District that serves students in \\
    \textbf{Unintervened}: grades 9 through 12. In 2015, the school was rated "Met Standard" by the Texas Education Agency. Athletics The Blanco Bulldogs compete in the following sports: Baseball Basketball Cross Country \\
    \textbf{Short-circuiting-last-4-layers}: the cities of Blanco, Corpus Christi, Corpus Christi ISD, Corpus Christi ISD-Lincoln, Corpus Christi ISD-San Jacinto, Corpus Christi ISD-San Marcelino, Corpus Christi \\
    \textbf{ours}: that area of San Patricio County. In 2015, the school was rated "America's Best High Schools" as ranked by U.S. News \& World Report. History The first school in Blanco was a one-room
    \neurondash
    \textbf{Context}: List of Albanian football transfers summer 2013 This is a list of Albanian football transfers for the 2013 summer transfer window by club. Only transfers of clubs in the Albanian Superliga will be included. The summer transfer window will open \\
    \textbf{Unintervened}: on 1 July 2013, although a few transfers may take place prior to that date. The window will close at midnight on 31 August 2013. Players without a club may join one at any time, either during or in between transfer windows. Super \\
    \textbf{Short-circuiting-last-4-layers}: on 1 July 2013, and closed on 31 August 2013. Clubs have a transfer deadline on 31 August 2013. The transfer window is open from 1 July 2013 to 31 August 2013, and closed on 31 August 2013. Clubs have a transfer deadline on 31 \\
    \textbf{ours}: of 26 June 2013, and will close at midnight on 1 September 2013 (the last day of the 2013–14 season). The window will be implemented in the following rounds of 2013 Superliga and 2013–14 Albanian Cup. Superliga
    \neurondash
    \textbf{Context}: Grade I listed buildings in Denbighshire In the United Kingdom, the term listed building refers to a building or other structure officially designated as being of special architectural, historical, or cultural significance; Grade I structures are those considered to be " \\
    \textbf{Unintervened}: buildings of exceptional interest". Listing was begun by a provision in the Town and Country Planning Act 1947. Once listed, strict limitations are imposed on the modifications allowed to a building's structure or fittings. In Wales, the authority for listing is \\
    \textbf{Short-circuiting-last-4-layers}: buildings of exceptional interest". Grade I buildings are those considered to be "buildings of exceptional interest". Grade I buildings are those considered to be "buildings of exceptional interest". Grade I buildings are those \\
    \textbf{ours}: cathedral-like" masterpieces by the Unitary London Plan. Listing allows structures, including normalbuildings, to be protected andwasherwoman and the public can choose to celebrate them by writing about them. This policy is shared with other countries
    \neurondash
    \textbf{Context}: Swimming at the 2016 Summer Paralympics – Women's 100 metre breaststroke SB8 The women's 100 metre breaststroke SB8 event at the 2016 Paralympic Games took place on 14 September 2016, at the Olympic Aquatics Stadium \\
    \textbf{Unintervened}: . Two heats were held. The swimmers with the eight fastest times advanced to the final. Heats Heat 1 10:00 9 September 2016: Heat 2 10:00 10 September 2016: \\
    \textbf{Short-circuiting-last-4-layers}: . A field of twenty-eight swimmers competed. Medalists SwSwSwSwSwSwSwSwSwSwSwSwSwSwSwSwSwSwSwSwSwSwSwSwSwSwSwSwSwSwSwSw \\
    \textbf{ours}: . There were two classifications: classs: T1-T12, and T13-T6. Defending champion and world record holder, Yuliya Yefimova, did not start in the first of the two finals.
  }%
}
\end{minipage}
\caption{Intervention examples on Wikipedia for GPT-Neo-2.7B, neuron L21N7097, clamp $m=-18$. Each continuation is 50 tokens.}
\label{tab:examples-wiki-27}
\end{table*}

\begin{table*}[t]
\centering
\setlength{\fboxsep}{5pt}%
\setlength{\fboxrule}{0.5pt}%
\begin{minipage}{\textwidth}
\fcolorbox{black!70}{black!82}{%
  \parbox{\dimexpr\textwidth-2\fboxsep-2\fboxrule\relax}{%
    \color{white}\bfseries\small
    GPT-NEO-2.7B, Layer 21, Feature 7097 -- m = -18 on Pile-CC%
  }%
}\\[-0.5pt]
\fcolorbox{black!70}{white}{%
  \parbox{\dimexpr\textwidth-2\fboxsep-2\fboxrule\relax}{%
    \footnotesize
    \neurondash
    \textbf{Context}: Subscribe to our free social sector news and jobs services! Stay informed with Australia's number 1 resource for the social sector. Breaking national NFP news Jobs and career opportunities Conferences and events from across Australia \\
    \textbf{Unintervened}: Plus: Sign up today and receive a FREE copy of our Executive Webinar: Government Relations for Not for Profits - A Tactical Approach. First Name Last Name Email Address* Post Code* Subscribe \\
    \textbf{Short-circuiting-last-4-layers}: Patterson Park Community Centre Patterson Park Community Centre Patterson Park Community Centre Patterson Park Community Centre Patterson Park Community Centre Patterson Park Community Centre Patterson Park Community Centre Patterson Park Community Centre Patterson \\
    \textbf{ours}: Value Date Center Message "The National Disability Services (Disability Services) Act (DSA) is a landmark piece of legislation that will fundamentally change the lives of people with disability and their families. The DSA will provide a
    \neurondash
    \textbf{Context}: Media Gallery for Express Unlock Codes - www.expressunlockcodes.com Refine your search Use the tools below to refine your search by only displaying reviews with a certain number of star ratings or to only show reviews from a certain \\
    \textbf{Unintervened}: time period. Eg click on '1 star' to just display the reviews we have which received a 1 star rating click or 'Within the last month' to display just reviews posted over the last month. Latest Reviews I \\
    \textbf{Short-circuiting-last-4-layers}: time period Refine by Star Rating Refine by Star Rating Refine by Date Refine by Date Refine by Category Refine by Category Refine by UPC or Serial Number Refine \\
    \textbf{ours}: time period per pageBaseball is a team sport played on a field divided into nine (9) fields, each of which is divided into three (3) bases. The batter stands on the first base side of the diamond, the pitcher on the
    \neurondash
    \textbf{Context}: With 189 member countries, staff from more than 170 countries, and offices in over 130 locations, the World Bank Group is a unique global partnership: five institutions working for sustainable solutions that reduce poverty and build shared prosperity in developing countries. Experts And \\
    \textbf{Unintervened}: Leaders The World Bank Group works in every major area of development. We provide a wide array of financial products and technical assistance, and we help countries share and apply innovative knowledge and solutions to the challenges they face. Country Groups \\
    \textbf{Short-circuiting-last-4-layers}: Staff The World Bank Group is a global partnership: five institutions working for sustainable solutions that reduce poverty and build shared prosperity in developing countries. X X X X X X X \\
    \textbf{ours}: The Eastern Partnership The Eastern Partnership is a region of six countries in Eastern Europe and the Commonwealth of Independent States (CIS) that share a common history, culture, and political, economic, and security outlook. The countries in the Eastern Partnership
    \neurondash
    \textbf{Context}: APIs Miscellaneous 12.166.63.246 Information We found that the organization for IP address 12.166.63.246 is AT\&T Services in Jonesboro, Georgia, United States. A \\
    \textbf{Unintervened}: more detailed IP address report for 12.166.63.246 is below. At the time you pulled this report, the time zone of 12.166.63.246 is America/New\_York, and the current local time of 12. \\
    \textbf{Short-circuiting-last-4-layers}: ffected Products 12.166.63.246 is a product of AT\&T Services. 12.166.63.246 is a product of AT\&T Services. 12.166.63.246 is a \\
    \textbf{ours}: different part of compulsory overthrow of government The Internet Protocol (IP) address 12.166.63.246 is the address of the Internet service provider (ISP) for the city of Jonesboro, Georgia, United States. The city is
    \neurondash
    \textbf{Context}: § Statement of Purpose The View from 1776 presents a framework to understand present-day issues from the viewpoint of the colonists who fought for American independence in 1776 and wrote the Constitution in 1787. Knowing and preserving those understandings, what \\
    \textbf{Unintervened}: might be called the unwritten constitution of our nation, is vital to preserving constitutional government. Without them, the bare words of the Constitution are just a Rorschach ink-blot that politicians, educators, and judges can interpret to mean anything \\
    \textbf{Short-circuiting-last-4-layers}: might be called the unwelta-shattering ?? ?? ?? ?? ?? ?? ?? ?? ?? ?? ?? ?? ?? ?? ?? ?? ?? ?? ?? ?? \\
    \textbf{ours}: was then the. The View from 1776 presents a framework to understand present-day issues from the viewpoint of the colonists who fought for American independence in 1776 and wrote the Constitution in 1787. Knowing and preserving those understandings, what
    \neurondash
    \textbf{Context}: Tag: christine How popular is the baby name Christine in the United States right now? How popular was it historically? Find out using the graph below! Plus, see baby names similar to Christine and check out all the blog posts that mention \\
    \textbf{Unintervened}: the name Christine. The graph will take a few seconds to load, thanks for your patience. (Don't worry, it shouldn't take nine months.) If it's taking too long, try reloading the page. You must \\
    \textbf{Short-circuiting-last-4-layers}: Christine. The graph will take a few seconds to parse, please be patient. ( Caldwell, Caldwell, Caldwell, Caldwell, Caldwell, Caldwell, Caldwell, Caldwell, Caldwell, Caldwell, Caldwell, Caldwell, Caldwell, Caldwell, Caldwell, Caldwell \\
    \textbf{ours}: this character standard -FEB-! In the olden days, people would name their children after the first character of their name. For example, the name John Smith would be the name of their firstborn son. This is no longer
  }%
}
\end{minipage}
\caption{Intervention examples on Pile-CC for GPT-Neo-2.7B, neuron L21N7097, clamp $m=-18$. Each continuation is 50 tokens.}
\label{tab:examples-pilecc-27}
\end{table*}

\begin{table*}[t]
\centering
\setlength{\fboxsep}{5pt}%
\setlength{\fboxrule}{0.5pt}%
\begin{minipage}{\textwidth}
\fcolorbox{black!70}{black!82}{%
  \parbox{\dimexpr\textwidth-2\fboxsep-2\fboxrule\relax}{%
    \color{white}\bfseries\small
    GPT-NEO-2.7B, Layer 21, Feature 7097 -- m = -18 on USPTO%
  }%
}\\[-0.5pt]
\fcolorbox{black!70}{white}{%
  \parbox{\dimexpr\textwidth-2\fboxsep-2\fboxrule\relax}{%
    \footnotesize
    \neurondash
    \textbf{Context}: Field of the Disclosure The present disclosure relates generally to wireless communication, and more particularly, to techniques for configuring adaptive frame structures for wireless communications using unlicensed radio frequency spectrum. Description of the Related Art Wireless communication networks are widely deployed \\
    \textbf{Unintervened}: to provide various communication services such as voice, video, packet data, messaging, broadcast, etc. These wireless networks may be multiple-access networks capable of supporting multiple users by sharing the available network resources. Examples of such multiple-access networks include Code \\
    \textbf{Short-circuiting-last-4-layers}: to provide various telephony services and other Inter-cell interference mitigation Inter-cell interference avoidance Inter-cell \\
    \textbf{ours}: to provide various types of communication sessions. In order to effectively communicate, a wireless communication network may use a number of different techniques to multiplex multiple logical channels (or channels) over a given bandwidth. For example, orthogonal frequency division multiplex
    \neurondash
    \textbf{Context}: Wireless communication may be used as a means of accessing a network. Wireless communication has certain advantages over wired communications for accessing a network. One of those advantages is a lower cost of infrastructure to provide access to many separate locations or addresses compared to wired communications \\
    \textbf{Unintervened}: . This is the so-called “last mile” problem. Another advantage is mobility. Wireless communication devices, such as cell phones, are not tied by wires to a fixed location. To use wireless communication to access a network, a wireless \\
    \textbf{Short-circuiting-last-4-layers}: . Devices such as wireless communication devices may be used to access a network. Wireless communication devices may be used to access a network by using a wireless connection to a network. Wireless communication devices may be used to access a network by using a wireless \\
    \textbf{ours}: . Focusing on but one example, wireless and Internet Protocol (IP) telephony is advantageous in providing “ softphone” communications for a variety of applications. hetroj is a wireless communications protocol that is based on the Internet Engineering
    \neurondash
    \textbf{Context}: The present invention relates to neuromorphic and synaptronic systems, and in particular, reconfigurable and customizable general-purpose circuits for neural networks. Neuromorphic and synaptronic systems, also referred to as artificial neural networks, are computational \\
    \textbf{Unintervened}: systems that permit electronic systems to essentially function in a manner analogous to that of biological brains. Neuromorphic and synaptronic systems do not generally utilize the traditional digital model of manipulating 0s and 1s. Instead, neuromorphic and synaptronic \\
    \textbf{Short-circuiting-last-4-layers}: systems grown biologically, to be mimicked or emulated in electronic circuits.ANNs are computational systems grown biologically, to be mimicked or emulated in electronic circuits. ANNs are computational systems grown biologically, to be mimicked or emulated in \\
    \textbf{ours}: systems administering the Sum of the Squares (SOS) problem in which the goal is to determine the volume of the intersection of two or more sets of objects, using a system of interconnect andculminating function. In the 1950 for
    \neurondash
    \textbf{Context}: 1. Field of the Invention The present invention relates to a digital broadcasting system for transmitting and receiving digital broadcast signals, and more particularly, to a digital broadcasting system and a method of processing data. 2. Discussion of the Related Art The \\
    \textbf{Unintervened}: Vestigial Sideband (VSB) transmission mode, which is adopted as the standard for digital broadcasting in North America and the Republic of Korea, is a system using a single carrier method. Therefore, the receiving performance of the digital broadcast receiving system \\
    \textbf{Short-circuiting-last-4-layers}: MPEG-2 system is a system for compression of the MPEG-1 system, MPEG-2 system is designed to realize compression of a high-definition television signal. MPEG-2 system is designed to realize compression of a high-definition television signal, \\
    \textbf{ours}: digital related technology matures and will soon be a household all-pervading environment.ys that is, a system in which a digital bit is represented by a so-called ‘1’ or ‘0’.
    \neurondash
    \textbf{Context}: Indicia reading devices (also referred to as scanners, readers, etc.) typically read data represented by printed indicia, (also referred to as symbols, symbology, bar codes, etc.) For instance one type of a symbol is an array of \\
    \textbf{Unintervened}: rectangular bars and spaces that are arranged in a specific way to represent elements of data in machine readable form. Indicia reading devices typically transmit light onto a symbol and receive light scattered and/or reflected back from the symbol. The received light is interpreted by \\
    \textbf{Short-circuiting-last-4-layers}: elements, such as light and dark elements or elements bearing barcodes. Barcodes are commonly used to identify and locate products and to keep track of inventory. Barcodes are often used to identify and locate products and to keep track of inventory. Barcodes \\
    \textbf{ours}: parallel oneDimensional (1D) or Quaternary (Q) bars represented by two specific Reef symbol interpretations (SI) 1.0 and 1.25, and a second type of a symbol is an array of perpendicular 1D or Q
  }%
}
\end{minipage}
\caption{Intervention examples on USPTO Backgrounds for GPT-Neo-2.7B, neuron L21N7097, clamp $m=-18$. Each continuation is 50 tokens.}
\label{tab:examples-uspto-27}
\end{table*}

\begin{table*}[t]
\centering
\setlength{\fboxsep}{5pt}%
\setlength{\fboxrule}{0.5pt}%
\begin{minipage}{\textwidth}
\fcolorbox{black!70}{black!82}{%
  \parbox{\dimexpr\textwidth-2\fboxsep-2\fboxrule\relax}{%
    \color{white}\bfseries\small
    Pythia-1.4B, Layer 12, Feature 4026 -- m = -11 on WikiPedia%
  }%
}\\[-0.5pt]
\fcolorbox{black!70}{white}{%
  \parbox{\dimexpr\textwidth-2\fboxsep-2\fboxrule\relax}{%
    \footnotesize
    \neurondash
    \textbf{Context}: Nathalie Marie Nathalie Marie (born 21 June 1976 in Saint-Lô) is a French sprint canoer who competed in the mid-2000s. At the 2004 Summer Olympics in Athens, she was eliminated \\
    \textbf{Unintervened}: in the semifinals of the K-1 500 m event. References Sports-Reference.com profile Category:1976 births Category:Canoeists at the 2004 Summer Olympics Category:French female canoeists Category: \\
    \textbf{Short-circuiting-last-4-layers}: in the women's C-1 500 metres C-2 1000 metres C-2 1000 metres C-2 1000 metres C-2 1000 metres C-2 1000 metres C-2 1000 metres C-2 1000 metres C-2 1000 metres C \\
    \textbf{ours}: from the sprint competition after she was eliminated along with her teammate and the French could not finish the quarter final. References Sports-Reference.com Category:1976 births Category:Canoeists at the 2004 Summer Olympics Category
    \neurondash
    \textbf{Context}: La Petite Décharge (La Grosse Décharge) La Petite Décharge is a tributary of La Grosse Décharge, flowing in the unorganized territory of Lac-Ministuk, in the Le \\
    \textbf{Unintervened}: Fjord-du-Saguenay Regional County Municipality, in the administrative region of Saguenay–Lac-Saint-Jean, in the province of Quebec, in Canada. The course of the river flows on \\
    \textbf{Short-circuiting-last-4-layers}: Fuseau River, in the Lémance River, in the Lémance River, in the Lémance River, in the Lémance River, in the Lémance River, in the Lémance River, in the L \\
    \textbf{ours}: Breton-Montjaux in Quebec. The name of the river was chosen in 1899, when it was still known as La Petite Décharge, in reference to the fact that the first steamboat on the river was named
    \neurondash
    \textbf{Context}: Vanzau Vanzau is a village in the Champhai district of Mizoram, India. It is located in the Khawbung R.D. Block. Demographics According to the 2011 \\
    \textbf{Unintervened}: census of India, Vanzau has 6 households. The effective literacy rate (i.e. the literacy rate of population excluding children aged 6 and below) is 68.33\%. References Category:Villages in Khawb \\
    \textbf{Short-circuiting-last-4-layers}: census of the . The population of the village is 3,904. The population of the town is 3,904. The population of the village is 3,904. The population of the town is 3,904. The population \\
    \textbf{ours}: census of the Indian National Time, Vanzau has a population of . The Mundhiri village is the only village in the Khawbung R.D. Block. References Category:Villages in Mizor
    \neurondash
    \textbf{Context}: Zamora (Cortes of Castile and León constituency) Zamora is one of the nine constituencies () represented in the Cortes of Castile and León, the regional legislature of the Autonomous Community of Cast \\
    \textbf{Unintervened}: ile and León. The constituency currently elects 12 deputies. Its boundaries correspond to those of the Spanish province of Zamora. The electoral system uses the D'Hondt method and a closed-list proportional representation, with a minimum threshold of \\
    \textbf{Short-circuiting-last-4-layers}: ile and León. The electoral tue was created in 2007 when the old Castile and León electoral — electoral — electoral — electoral — electoral — electoral — electoral — electoral \\
    \textbf{ours}: ile and León, The constituency has an estimated 1,000 inhabitants, with the capital being the city of Zamora. History The area of Zamora was part of the municipality of the same name, which was formed
    \neurondash
    \textbf{Context}: Si-yeon Si-yeon, also spelled Shi-yeon, or Si-yun, Shi-yun, See-yun is a South Korean feminine given name. The meaning differs based on the hanja used \\
    \textbf{Unintervened}: to write each syllable of the name. There are 27 hanja with the reading "shi" and 18 hanja with the reading "yeon" on the South Korean government's official list of hanja which may be used in given names. \\
    \textbf{Short-circuiting-last-4-layers}: to write the name: in hanja do, meaning "beautiful"; in hanja han, meaning "beautiful"; in hanja han, meaning "beautiful"; in hanja han, meaning "beautiful"; \\
    \textbf{ours}: and the Korean language style. Han Han, Han, or Han in South Korea is a family name. Han is the most commonly used family name in South Korea. The hanja used to represent the name is the same as the
    \neurondash
    \textbf{Context}: Abdelmajid Lamriss Abdelmajid Lamriss (born 12 February 1959) is a Moroccan football defender who played for Morocco in the 1986 FIFA World Cup. He also played for FAR Rabat \\
    \textbf{Unintervened}: . References External links FIFA profile Category:1959 births Category:Moroccan footballers Category:Morocco international footballers Category:Association football defenders Category:FAR (football club) players Category \\
    \textbf{Short-circuiting-last-4-layers}: . References External links FIFA profile FIFA World Cup 1986 World Cup profile FIFA World Cup 1986 World Cup profile FIFA World Cup 1986 World Cup profile FIFA World Cup 1986 World Cup profile FIF \\
    \textbf{ours}: and Olympique de Marseille. Lamriss also holds Moroccan citizenship. References External links FIFA profile Category:1959 births Category:Living people Category:Moroccan
  }%
}
\end{minipage}
\caption{Intervention examples on Wikipedia for Pythia-1.4B, neuron L12N4026, clamp $m=-11$. Each continuation is 50 tokens.}
\label{tab:examples-wiki-14}
\end{table*}

\begin{table*}[t]
\centering
\setlength{\fboxsep}{5pt}%
\setlength{\fboxrule}{0.5pt}%
\begin{minipage}{\textwidth}
\fcolorbox{black!70}{black!82}{%
  \parbox{\dimexpr\textwidth-2\fboxsep-2\fboxrule\relax}{%
    \color{white}\bfseries\small
    Pythia-1.4B, Layer 12, Feature 4026 -- m = -11 on Pile-CC%
  }%
}\\[-0.5pt]
\fcolorbox{black!70}{white}{%
  \parbox{\dimexpr\textwidth-2\fboxsep-2\fboxrule\relax}{%
    \footnotesize
    \neurondash
    \textbf{Context}: Cambridge Christian Dating Cambridge's best 100\% FREE Christian dating site. Meet thousands of Christian singles in Cambridge with Mingle2's free Christian personal ads and chat rooms. Our network of Christian men and women in Cambridge is the perfect place to \\
    \textbf{Unintervened}: make Christian friends or find a Christian boyfriend or girlfriend in Cambridge. Join the hundreds of single Cambridge Christian already online finding love and friendship with single Christians in Cambridge! Mingle2 is 100\% FREE! Put away your credit card \\
    \textbf{Short-circuiting-last-4-layers}: find singles who have the most * dating * dating * dating * dating * dating * dating * dating * dating * dating * dating * dating * dating * dating * dating * dating * dating * dating * dating * dating * dating * dating * dating \\
    \textbf{ours}: make Christian friends from the other side of job. I am a single mom of two and I am looking for a man who is honest, trustworthy, and has my back. I have a lot of experience with this and I can help you with your
    \neurondash
    \textbf{Context}: Mount Laurel Startup Jobs StartUpHire is the place to find jobs at Mount Laurel startups. Review the list below of Mount Laurel startup jobs. These Mount Laurel, NJ jobs at start-ups represent some of the \\
    \textbf{Unintervened}: most rewarding careers available. You can refine your job search for Mount Laurel jobs by adding a job title, company name, or keyword to the search box above … or click the “Advanced Search” link for more options. Don't see the employment \\
    \textbf{Short-circuiting-last-4-layers}: best opportunities in their ... more > DevOps Engineer - DevOps Engineer - DevOps Engineer - DevOps Engineer - DevOps Engineer - DevOps Engineer - DevOps Engineer - DevOps Engineer - DevOps Engineer - DevOps Engineer - Dev \\
    \textbf{ours}: most competitive opportunities to be identified in the state of NJ. These all new jobs in Mount Laurel, New Jersey, are generated through the data collected via Search Startup. Location Causes of the Job Loss The number
    \neurondash
    \textbf{Context}: Saratoga Personals One of the oldest matchmaking services providing Saratoga personals to the area. Matchmaker specializes in helping singles in the Saratoga personals area find that special someone. Whether you are seeking a serious relationship \\
    \textbf{Unintervened}: or marriage; matchmaker.com can help you today. Our Saratoga personals service provides the latest in dating services to help you meet Saratoga single men and Saratoga single women. Create a free singles ad and start dating online \\
    \textbf{Short-circuiting-last-4-layers}: that long term... Slimming World - Slimming World - Slimming World - Slimming World - Slimming World - Slimming World - Slimming World - Slimming World - Slimming World - S \\
    \textbf{ours}: or you just are searching for a change, our online dating service can potentially help you make a good or continue a relationship you already have. I am a very easy going person, I am looking for someone to go to dinner with. I
    \neurondash
    \textbf{Context}: Developer and Environmentalists Clash Over New Jersey Wetlands This is a digitized version of an article from The Times’s print archive, before the start of online publication in 1996. To preserve these articles as they originally appeared, The \\
    \textbf{Unintervened}: Times does not alter, edit or update them. Occasionally the digitization process introduces transcription errors or other problems. Please send reports of such problems to archive\_feedback@nytimes.com. A group of environmentalists \\
    \textbf{Short-circuiting-last-4-layers}: Times... Read more about the text... Read more about the text... Read more about the text... Read more about the text... Read more about the text... Read more about the text... Read more about the text... Read more about the text... \\
    \textbf{ours}: Times does not appear to have changed them. Occasionally I find myself writing about events that are, as they say, “a bit more” or “ hell, a whole lot” than what meets the eye. One such event
    \neurondash
    \textbf{Context}: Xp drivers i installed xp professional on another laptop but all of the drivers did not install , how do i get them or do one of those doctor scan and fix things if i can't use it to connect to the internet??? 1 \\
    \textbf{Unintervened}: Suggested Answer Hi, A 6ya expert can help you resolve that issue over the phone in a minute or two. Best thing about this new service is that you are never placed on hold and get to talk to real repair \\
    \textbf{Short-circuiting-last-4-layers}: Suggested Answer Hi can you please give more details on what kind of connection you have, what kind of connection you are using, what kind of connection you are trying to use, what kind of connection you are trying to use, what \\
    \textbf{ours}: Suggested by: LJHarmless hi, i have a problem with my HP computer, it was working fine until i recently installed the Windows 7 operating system on it. now it will not start the computer. i tried
    \neurondash
    \textbf{Context}: The decision comes after Jefferson County Public Schools was informed by the Office of Head Start “that just a single additional substantiated staff incident could jeopardize” its grant status, according to an agenda item for Tuesday’s board meeting. The decision \\
    \textbf{Unintervened}: comes after Jefferson County Public Schools was informed by the Office of Head Start “that just a single additional substantiated staff incident could jeopardize” its grant status, according to an agenda item for Tuesday’s board meeting. The decision comes after \\
    \textbf{Short-circuiting-last-4-layers}: to cut the grant is the latest blow to the district, which has been under pressure to cut costs and cut costs. The district has been under pressure to cut costs and cut costs. The district has been under pressure to cut costs \\
    \textbf{ours}: , which was made in the wake of the Jefferson County Office of the Public Defender’s office filing a complaint against the school district, is a compromise. The district’s grant status will not be in jeopardy, but the issue will be
  }%
}
\end{minipage}
\caption{Intervention examples on Pile-CC for Pythia-1.4B, neuron L12N4026, clamp $m=-11$. Each continuation is 50 tokens.}
\label{tab:examples-pilecc-14}
\end{table*}

\begin{table*}[t]
\centering
\setlength{\fboxsep}{5pt}%
\setlength{\fboxrule}{0.5pt}%
\begin{minipage}{\textwidth}
\fcolorbox{black!70}{black!82}{%
  \parbox{\dimexpr\textwidth-2\fboxsep-2\fboxrule\relax}{%
    \color{white}\bfseries\small
    Pythia-1.4B, Layer 12, Feature 4026 -- m = -11 on USPTO%
  }%
}\\[-0.5pt]
\fcolorbox{black!70}{white}{%
  \parbox{\dimexpr\textwidth-2\fboxsep-2\fboxrule\relax}{%
    \footnotesize
    \neurondash
    \textbf{Context}: 1. Technical Field This application generally relates to data storage, and more particularly to techniques used in connection with determining and performing data movements in a multi-tiered storage environment. 2. Description of Related Art Computer systems may include different resources \\
    \textbf{Unintervened}: used by one or more host processors. Resources and host processors in a computer system may be interconnected by one or more communication connections. These resources may include, for example, data storage devices such as those included in the data storage systems manufactured by EMC \\
    \textbf{Short-circuiting-last-4-layers}: that (a) use data representation languages such as structured and unstructured, structured and unstructured, structured and unstructured, structured and unstructured, structured and unstructured, structured and unstructured, structured and unstructured, structured and unstructured \\
    \textbf{ours}: for processing transactions of information such as- data files, memory, networked storage, processing, and so on. A computer system may also contain one or more resources that are private to, or may be used directly by, the operatingsystem that the
    \neurondash
    \textbf{Context}: Lighting design involves a number of non-trivial challenges, and lighting devices have faced particular complications, such as those with respect to achieving realistic daylight replication. These and other features of the present embodiments will be understood better by reading the following detailed description \\
    \textbf{Unintervened}: , taken together with the figures herein described. The accompanying drawings are not intended to be drawn to scale. In the drawings, each identical or nearly identical component that is illustrated in various figures may be represented by a like numeral. For purposes of clarity \\
    \textbf{Short-circuiting-last-4-layers}: in connection with the accompanying figures where reference numerals refer to like reference numerals to which like reference numerals refer by reference in the various figures to which reference numerals refer by reference in the various figures to which reference numerals refer by reference in \\
    \textbf{ours}: , together with the accompanying figures of the specific embodiments and methods illustrated herein. The contents of this publication and the figures are explained in detail in the context of the presently known general class of the subject matter herebefore, but those skilled in the art will
    \neurondash
    \textbf{Context}: Implantable electrical stimulation systems have proven therapeutic in a variety of diseases and disorders. For example, spinal cord stimulation systems have been used as a therapeutic modality for the treatment of chronic pain syndromes. Deep brain stimulation has also been useful for treating refractory chronic \\
    \textbf{Unintervened}: pain syndromes and has been applied to treat movement disorders and epilepsy. Peripheral nerve stimulation has been used to treat chronic pain syndrome and incontinence, with a number of other applications under investigation. Functional electrical stimulation systems have been applied to restore some functionality to \\
    \textbf{Short-circuiting-last-4-layers}: pain syndromes. In domestic and international research, implantable spinal cord stimulation systems are being investigated as a possible therapy for a host of conditions, including but not limited to: but not limited to: but not limited to: but not limited to: but \\
    \textbf{ours}: pain syndromes. In use, the electrical connection of the system electronics can be a problem. The problem is to provide a good electrical connection between the system electronics and the implantable device. The two most common problems with these connections are poor electrical contact
    \neurondash
    \textbf{Context}: 1. Field of the Invention The field of the invention is data processing, or, more specifically, methods, apparatus, and products for thread selection during context switching on a plurality of compute nodes. 2. Description of Related Art The development \\
    \textbf{Unintervened}: of the EDVAC computer system of 1948 is often cited as the beginning of the computer era. Since that time, computer systems have evolved into extremely complicated devices. Today's computers are much more sophisticated than early systems such as the EDVAC. \\
    \textbf{Short-circuiting-last-4-layers}: of the .com technology has resulted in a large number of companies offering a variety of services to customers. These services include, but are not limited to, hosting, hosting and hosting services, hosting and hosting services, hosting and hosting services, hosting and \\
    \textbf{ours}: of the digital electronics industry has been a revolution in technology. As electronics are able to successfully fathom and manipulate the abstract data that characterizes digital information, the range of information that can be conveniently and economically recorded on electronic devices is steadily expanding. The range
    \neurondash
    \textbf{Context}: 1. Field of the Invention This invention relates to methods of fabricating implantable medical devices. 2. Description of the State of the Art This invention relates to radially expandable endoprostheses, which are adapted to be implanted in \\
    \textbf{Unintervened}: a bodily lumen. An “endoprosthesis” corresponds to an artificial device that is placed inside the body. A “lumen” refers to a cavity of a tubular organ such as a blood vessel. A stent is an example of such \\
    \textbf{Short-circuiting-last-4-layers}: a bodily lumen such as a anatomical valve or a non-body tissue such as a valve support. more particularly, this invention relates to a tissue valve that may be tissue valve tissue valve tissue valve tissue valve tissue valve tissue valve tissue valve tissue valve tissue \\
    \textbf{ours}: a body to support a body portion in a supporting arrangement. In particular, this invention relates to a stent for use in body of a patient of erecting an intraluminal body portion thereof, the stent being capable of being radially expanded to
  }%
}
\end{minipage}
\caption{Intervention examples on USPTO Backgrounds for Pythia-1.4B, neuron L12N4026, clamp $m=-11$. Each continuation is 50 tokens.}
\label{tab:examples-uspto-14}
\end{table*}

\begin{table*}[t]
\centering
\setlength{\fboxsep}{5pt}%
\setlength{\fboxrule}{0.5pt}%
\begin{minipage}{\textwidth}
\fcolorbox{black!70}{black!82}{%
  \parbox{\dimexpr\textwidth-2\fboxsep-2\fboxrule\relax}{%
    \color{white}\bfseries\small
    Pythia-2.8B, Layer 20, Feature 6128 -- m = +25 on WikiPedia%
  }%
}\\[-0.5pt]
\fcolorbox{black!70}{white}{%
  \parbox{\dimexpr\textwidth-2\fboxsep-2\fboxrule\relax}{%
    \footnotesize
    \neurondash
    \textbf{Context}: Jamtara, Bardhaman Jamtara is a village located in the Ausgram II CD Block in Bardhaman Sadar North subdivision of the Purba Bardhaman district, in West Bengal, India. Geography \\
    \textbf{Unintervened}: Location Jamtara is located at . Urbanisation 88.00\% of the population of Bardhaman Sadar North subdivision live in the rural areas. Only 11.00\% of the population live in the urban \\
    \textbf{Short-circuiting-last-4-layers}: Jamtara is located at . Jamtara is located at . Jamtara is located at . Jamtara is located at . Jamtara is located at . Jamtara \\
    \textbf{ours}: Jamtara is located at . It has an average elevation of above sea level. Demographics As per the 2011 Census of India, the village had a population of 4,961, of which 3,000 were males
    \neurondash
    \textbf{Context}: Marko Simović Marko Simović (born 19 February 1987) is a Montenegrin handball player for Romanian handball team SCM Politehnica Timișoara and the Montenegrin national \\
    \textbf{Unintervened}: team. References Category:1987 births Category:Living people Category:Montenegrin male handball players Category:Sportspeople from Podgorica Category:Montenegrin expatriate sportspeople in Romania Category: \\
    \textbf{Short-circuiting-last-4-layers}: team. He is a member of the Montenegrin national team. He is a member of the Montenegrin national team. He is a member of the Montenegrin national team. He \\
    \textbf{ours}: team. He participated at the 2011 World Men's Handball Championship in the Czech Republic. References Category:1987 births Category:Living people Category:Montenegrin male handball players Category:Sportspeople from
    \neurondash
    \textbf{Context}: Papyrus Oxyrhynchus 280 Papyrus Oxyrhynchus 280 (P. Oxy. 280 or P. Oxy. II 280) is a fragment of a Lease of Land, in Greek. It \\
    \textbf{Unintervened}: was discovered in Oxyrhynchus. The manuscript was written on papyrus in the form of a sheet. It is dated to the 15th century. Currently it is housed in the Cambridge University Library (Add. Ms. 40,9) \\
    \textbf{Short-circuiting-last-4-layers}: is a letter from the owner of the land to the owner of the land, dated to the year of the reign of the Roman emperor Augustus. It is a letter of the owner of the land to the owner of the land, dated to the year \\
    \textbf{ours}: was discovered by William H. Goetting in Oxyrhynchus (now Egypt), and is dated to 753-752. It is housed in the University of Chicago in Chicago, Illinois, United States. Description It
    \neurondash
    \textbf{Context}: 1982 European Athletics Championships – Men's shot put These are the official results of the Men's Shot Put event at the 1982 European Championships in Athens, Greece, held at Olympic Stadium "Spiros Louis" on 8 and 9 September 1982. \\
    \textbf{Unintervened}: Medalists Results Final 9 September Qualification 8 September Participation According to an unofficial count, 20 athletes from 13 countries participated in the event. (1) (1) \\
    \textbf{Short-circuiting-last-4-layers}: Medalists Final ranking Final ranking Final ranking Final ranking Final ranking Final ranking Final ranking Final ranking Final ranking Final ranking Final ranking \\
    \textbf{ours}: There were a total number of 36 participating athletes from 18 countries. The qualification round was held on 7 September, while the final was held on 9 September. Medalists Results Qualification Final References
    \neurondash
    \textbf{Context}: Results breakdown of the 2011 Spanish local elections (Galicia) This is the results breakdown of the local elections held in Galicia on 22 May 2011. The following tables show detailed results in the autonomous community's most populous municipalities, sorted al \\
    \textbf{Unintervened}: phabetically. Overall City control The following table lists party control in the most populous municipalities, including provincial capitals (shown in bold). Gains for a party are displayed with the cell's background shaded in that party's \\
    \textbf{Short-circuiting-last-4-layers}: phabetically City control Municipal control Más Aldoieiro Aldoieiro Aldoieiro Aldoieiro Aldoieiro Aldo \\
    \textbf{ours}: phabetically. The last two tables are sorted by the political parties that won the most votes. The electoral law provides that the seat of the municipal council can be changed only by an agreement between voters' groups of more than 50\% in a
    \neurondash
    \textbf{Context}: Opinion polling for the 2019 Spanish local elections (Asturias) In the run up to the 2019 Spanish local elections, various organisations carried out opinion polling to gauge voting intention in Spain. Results of such polls for municipalities in Asturias \\
    \textbf{Unintervened}: are displayed in this article. The date range for these opinion polls are from the previous local elections, held on 24 May 2015, to the day following the day on which the next Asturias regional election is held, on 24 May 2019. \\
    \textbf{Short-circuiting-last-4-layers}: are displayed below. Voting intention estimates Graphs Voting intention estimates Voting intention estimates Voting intention estimates Voting intention estimates Voting intention estimates Voting intention estimates \\
    \textbf{ours}: are displayed below. The data is displayed by the "aspecto" (aspect) of the municipality. Aspect Municipalities See also Elections in Spain References Asturias
  }%
}
\end{minipage}
\caption{Intervention examples on Wikipedia for Pythia-2.8B, neuron L20N6128, clamp $m=+25$. Each continuation is 50 tokens.}
\label{tab:examples-wiki-28}
\end{table*}

\begin{table*}[t]
\centering
\setlength{\fboxsep}{5pt}%
\setlength{\fboxrule}{0.5pt}%
\begin{minipage}{\textwidth}
\fcolorbox{black!70}{black!82}{%
  \parbox{\dimexpr\textwidth-2\fboxsep-2\fboxrule\relax}{%
    \color{white}\bfseries\small
    Pythia-2.8B, Layer 20, Feature 6128 -- m = +25 on Pile-CC%
  }%
}\\[-0.5pt]
\fcolorbox{black!70}{white}{%
  \parbox{\dimexpr\textwidth-2\fboxsep-2\fboxrule\relax}{%
    \footnotesize
    \neurondash
    \textbf{Context}: Are you planning to be financially independent as early as possible so you can live life on your own terms? Discuss successful investing strategies, asset allocation models, tax strategies and other related topics in our online forum community. Our members range from young folks just \\
    \textbf{Unintervened}: starting their journey to financial independence, military retirees and even multimillionaires. No matter where you fit in you'll find that Early-Retirement.org is a great community to join. Best of all it's totally FREE! You \\
    \textbf{Short-circuiting-last-4-layers}: starting their journey to financial independence to financial experts who have been around long before the start of the financial world By I am a retired, retired, retired, retired, retired, retired, retired, retired, retired, retired, retired \\
    \textbf{ours}: starting to get a glimpse of the world into old pros who have been around for a long time. No matter where you fit in you'll find that our community of members is one of the best. There's no better place to get all the advice
    \neurondash
    \textbf{Context}: Product prices and availability are accurate as of 2018-02-17 05:30:34 UTC and are subject to change. Any price and availability information displayed on http://www.amazon.com/ at the time of purchase will apply to the purchase \\
    \textbf{Unintervened}: of this product. CERTAIN CONTENT THAT APPEARS ON THIS SITE COMES FROM AMAZON SERVICES LLC. THIS CONTENT IS PROVIDED 'AS IS' AND IS SUBJECT TO CHANGE OR REMOVAL AT ANY \\
    \textbf{Short-circuiting-last-4-layers}: of this product. Description The perfect gift for the person who has everything. The perfect gift for the person who has everything. The perfect gift for the person who has everything. The perfect gift for the \\
    \textbf{ours}: of this product. This product is compatible with the following payment methods: Amazon Payments/PayPal/Google Checkout. This product supports the following languages: English. Manufacturer Amazon.com, Inc.
    \neurondash
    \textbf{Context}: UK Piano Page Piano Forum Piano Forums at UK Piano Page, feel free to read the posts on our piano forums. If you wish to reply to a post or submit a new post you must register first, it's \\
    \textbf{Unintervened}: free.Please read the Piano Forum FAQ for more details. Also, read the piano FAQ for common questions on pianos Please don't ask us to place a value on your piano as an on site inspection is required. Contact you local piano tun \\
    \textbf{Short-circuiting-last-4-layers}: free. I have been playing the piano for about 5 years now and have been playing the piano for about 5 years now and have been playing the piano for about 5 years now and have been playing the piano for about 5 years now and have \\
    \textbf{ours}: free. You can then receive received by clicking the link in the email. It's also free to join The Piano Forum at UK Piano Page so that you can view the entire thread (and all of the other posts) in the list below
    \neurondash
    \textbf{Context}: WELCOME TO THE OFFICIAL RICHARD E GERSTEIN JUSTICE BUILDING BLOG. THIS BLOG IS DEDICATED TO JUSTICE BUILDING RUMOR, HUMOR, AND A DIS \\
    \textbf{Unintervened}: CUSSION ABOUT AND BETWEEN THE JUDGES, LAWYERS AND THE DEDICATED SUPPORT STAFF, CLERKS, COURT REPORTERS, AND CORRECTIONAL OFFICERS WHO LABOR IN THE WOR \\
    \textbf{Short-circuiting-last-4-layers}: CUSSION ABOUT JUSTICE BUILDING IN THE OFFICIAL WAY Rumor: The Justice Building is on the rise again. The Justice Building is on the rise again. The Justice Building is on the rise again. The Justice Building \\
    \textbf{ours}: CUSSION OF MANY ISSUES CONCERNING THE OFFICIAL RICHARD E GERSTEIN JUSTICE BUILDING. POSTS MADE TO THIS BLOG WILL INCLUDE COPYRIGHTED MATERIAL OR LINKED BACK TO THE
    \neurondash
    \textbf{Context}: Abstract References (21) Citations (27) Using the URL or DOI link below will ensure access to this page indefinitely Based on your IP address, your paper is being delivered by: New York \\
    \textbf{Unintervened}: , USA Processing request. Illinois, USA Processing request. Brussels, Belgium Processing request. Seoul, Korea Processing request. California, USA Processing request. \\
    \textbf{Short-circuiting-last-4-layers}: , USA Processing request. Illinois, USA Processing request. Brandon, Canada Processing request. Seattle, USA Processing request. California, USA Processing request. \\
    \textbf{ours}: , NY A non-profit, non-partisan, and non-commercial organization. A journal that champions the ideas that underlie successful teaching and research. A leader in open access publishing. A collaboration that promotes access to
    \neurondash
    \textbf{Context}: http://www.moddb.com/games/one-night-full-circle/news News RSS feed - One Night: Full Circle Game - Mod DBSubscribe to the Mod DB One Night: Full Circle Game news feed, \\
    \textbf{Unintervened}: and get the latest updates as they are posted.en-usTue, 03 Mar 2015 20:00:00 +0000Copyright 2015, DBolical Pty LtdArticles180News RSS feed - One Night: Full Circle Game - Mod DB \\
    \textbf{Short-circuiting-last-4-layers}: and get the latest and greatest content right to your browser or mobile device One Night: Full Circle Game - Mod DBOne Night: Full Circle Game - Mod DB One Night: Full Circle Game - Mod DB One Night: \\
    \textbf{ours}: get the latest information about the game, find out about new releases and promotions and read the latest reviews. If you are interested in having your game found in our newsletter, have your game promoted or if you have questions or need help with the game,
  }%
}
\end{minipage}
\caption{Intervention examples on Pile-CC for Pythia-2.8B, neuron L20N6128, clamp $m=+25$. Each continuation is 50 tokens.}
\label{tab:examples-pilecc-28}
\end{table*}

\begin{table*}[t]
\centering
\setlength{\fboxsep}{5pt}%
\setlength{\fboxrule}{0.5pt}%
\begin{minipage}{\textwidth}
\fcolorbox{black!70}{black!82}{%
  \parbox{\dimexpr\textwidth-2\fboxsep-2\fboxrule\relax}{%
    \color{white}\bfseries\small
    Pythia-2.8B, Layer 20, Feature 6128 -- m = +25 on USPTO%
  }%
}\\[-0.5pt]
\fcolorbox{black!70}{white}{%
  \parbox{\dimexpr\textwidth-2\fboxsep-2\fboxrule\relax}{%
    \footnotesize
    \neurondash
    \textbf{Context}: The present invention relates to a hard surface cleaning composition containing a positively charged surfactant-polymer complex. This invention relates to an improved all-purpose liquid cleaner designed in particular for cleaning hard surfaces including toilet bowls and which is effective in removing grease soil and \\
    \textbf{Unintervened}: /or bath soil and in leaving unrinsed surfaces with a shiny appearance. In recent years all-purpose liquid detergents have become widely accepted for cleaning hard surfaces, e.g., painted woodwork and panels, tiled walls, \\
    \textbf{Short-circuiting-last-4-layers}: in removing grease soil and in removing grease soil and in removing grease soil and in removing grease soil and in removing grease soil and in removing grease soil and in removing grease soil and in removing grease soil and in removing grease soil and in removing grease soil and \\
    \textbf{ours}: other similar soils. This invention also relates to a method for cleaning hard surfaces which comprises using this composition. 2. Description of the Prior Art The prior art discloses a variety of liquid compositions useful as all-purpose liquid detergents. A typical
    \neurondash
    \textbf{Context}: 1. Field of the Invention Implementations described herein relate generally to information retrieval and, more particularly, to facilitating telephone calls via browsing of documents. 2. Description of Related Art The World Wide Web (“web”) contains a vast amount \\
    \textbf{Unintervened}: of information. Locating a desired portion of the information, however, can be challenging. This problem is compounded because the amount of information on the web and the number of new users inexperienced at web searching are growing rapidly. Search engines attempt \\
    \textbf{Short-circuiting-last-4-layers}: of information The amount of information on the web is growing at a rapid pace. The amount of information on the web is growing at a rapid pace. The amount of information on the web is growing at a rapid pace. The amount of information \\
    \textbf{ours}: of information that is accessible via the Internet. Locally, users can access this information via web browsers. Web browsers are applications that can access the web and display web pages to users. Web pages are typically written in Hypertext Markup Language (“HTML
    \neurondash
    \textbf{Context}: Zeolites are crystalline aluminosilicate compositions which are microporous and which are formed from corner sharing AlO2$-$ and SiO2 tetrahedra. Numerous zeolites, both naturally occurring and synthetically prepared are used in various industrial \\
    \textbf{Unintervened}: processes. Synthetic zeolites are prepared via hydrothermal synthesis employing suitable sources of Si, Al and structure directing agents such as alkali metals, alkaline earth metals, amines, or organoammonium cations. The structure directing agents reside in \\
    \textbf{Short-circuiting-last-4-layers}: processes. Zeolites are typically used to catalytically convertpetroleumgasnatural gasnatural gasnatural gasnatural gasnatural gasnatural gasnatural gasnatural gasnatural gasnatural gasnatural gasnatural gasnatural gasnatural gasnatural gasnatural gasnatural gas \\
    \textbf{ours}: processes. These include pharmaceutical, chemical and petroleum products. Zeolites are used as catalysts and as filters and in other applications. The present invention is directed to the synthesis of a new zeolite, ZSM-5, and its use in
    \neurondash
    \textbf{Context}: Various carbohydrates, such as cellulosic and lignocellulosic materials, e.g., in fibrous form, are produced, processed, and used in large quantities in a number of applications. Often such materials are used once, and then discarded \\
    \textbf{Unintervened}: as waste, or are simply considered to be waste materials, e.g., sewage, bagasse, sawdust, and stover. Various cellulosic and lignocellulosic materials, their uses, and applications have been described in \\
    \textbf{Short-circuiting-last-4-layers}: , or recycled, raw or cooked, as waste materials, and, as such, are considered waste materials, and, as such, are considered waste materials, and, as such, are considered waste materials, and, as such, are considered waste \\
    \textbf{ours}: not used or used once only. Such materials, also referred to as cellulosic or lignocellulosic biomass, include, for example, grasses, herbivorous trees and shrubs, and other woody and non-woody
    \neurondash
    \textbf{Context}: Gaming devices which provide players awards in primary or base games are well known. Gaming devices generally require the player to place or make a wager to activate the primary or base game. In many of these gaming devices, the award is based on the \\
    \textbf{Unintervened}: player obtaining a winning symbol or symbol combination and on the amount of the wager (e.g., the higher the wager, the higher the award). Symbols or symbol combinations which are less likely to occur usually provide higher awards. In \\
    \textbf{Short-circuiting-last-4-layers}: player obtaining a winning symbol or winning symbol combination and based on the player obtaining a winning symbol or winning symbol combination during the primary game. In some gaming devices the award is based on the player obtaining a winning symbol or winning symbol combination on a bonus game \\
    \textbf{ours}: player obtaining a particular array of symbols or other indicia (e.g., one or more symbols) within a given period of time as determined by the game operator. Many known gaming devices also enable the player to receive other awards or prizes.
  }%
}
\end{minipage}
\caption{Intervention examples on USPTO Backgrounds for Pythia-2.8B, neuron L20N6128, clamp $m=+25$. Each continuation is 50 tokens.}
\label{tab:examples-uspto-28}
\end{table*}

\begin{table*}[t]
\centering
\setlength{\fboxsep}{5pt}%
\setlength{\fboxrule}{0.5pt}%
\begin{minipage}{\textwidth}
\fcolorbox{black!70}{black!82}{%
  \parbox{\dimexpr\textwidth-2\fboxsep-2\fboxrule\relax}{%
    \color{white}\bfseries\small
    Pythia-6.9B, Layer 18, Feature 2588 -- m = -34 on WikiPedia%
  }%
}\\[-0.5pt]
\fcolorbox{black!70}{white}{%
  \parbox{\dimexpr\textwidth-2\fboxsep-2\fboxrule\relax}{%
    \footnotesize
    \neurondash
    \textbf{Context}: 1843 Philadelphia mayoral election The Philadelphia mayoral election of 1843 saw the reelection of John Morin Scott to a third consecutive term. Electoral system Beginning in 1839, the city operated under a mixed electoral \\
    \textbf{Unintervened}: system. Citizens voted for mayor in a general election. If a candidate receive a majority of the vote, they would be elected mayor. However, if no candidate received a majority, the City Council would select a mayor from among the top five candidates. \\
    \textbf{Short-circuiting-last-4-layers}: college/citywide vote (modified citywide vote) citywide vote (modified citywide vote) citywide vote (modified citywide vote) citywide vote (modified citywide vote) citywide vote (modified citywide vote) citywide vote \\
    \textbf{ours}: system. Citizens of both sexes could vote and run for office, and both men and women were eligible to serve as council members. Election results References Category:Mayoral elections in Philadelphia Category:1843 elections in
    \neurondash
    \textbf{Context}: 1985 PBA All-Filipino Conference The 1985 Philippine Basketball Association (PBA) PBA All-Filipino Conference was the second conference of the 1985 PBA season. It started on June 23 and ended on August 20, \\
    \textbf{Unintervened}: 1985. The tournament is an All-Filipino format, which doesn't require an import or a pure-foreign player for each team. Format The following format will be observed for the duration of the conference: Double-round \\
    \textbf{Short-circuiting-last-4-layers}: 1985. The tournament host was the Toyota Sports Store Hotshots. The tournament host was the Toyota Sports Store Hotshots. The tournament host was the Toyota Sports Store Hotshots. The tournament host was the Toyota Sports Store Hotshots. The tournament host was \\
    \textbf{ours}: 1985. It was only held once in the season. Format The following is the format of the tournament: The top four teams after the first round will advance directly to the second round. The remaining teams will play in
    \neurondash
    \textbf{Context}: 2014 Challenger Team Città di Padova The 2014 Challenger Team Città di Padova was a professional tennis tournament played on clay courts. It was the first edition of the tournament which was part of the 2014 ATP \\
    \textbf{Unintervened}: Challenger Tour. It took place in Padova, Italy between 8 and 14 May 2014. Singles main draw entrants Seeds 1 Rankings are as of May 3, 2014. Other Entrants \\
    \textbf{Short-circuiting-last-4-layers}: Cham – Cham Helvio di San Francesco Helvio di San Francesco Helvio di San Francesco Helvio di San Francesco Helvio di San Francesco Helvio di San Francesco Helvio \\
    \textbf{ours}: Challenger Tour and the second edition which is part of the 2014 ITF Women's Circuit, offering a total of \$50,000 in prize money, with the winner of the tournament receiving one of only two spots available to be part of the
    \neurondash
    \textbf{Context}: List of Top 25 singles for 1961 in Australia The following lists the top 25 (end of year) charting singles on the Australian Singles Charts, for the year of 1961. These were the best charting singles in Australia for 1961 \\
    \textbf{Unintervened}: . The source for this year is the "Kent Music Report", known from 1987 onwards as the "Australian Music Report". These charts are calculated by David Kent of the Kent Music Report and they are based on the number of weeks and position \\
    \textbf{Short-circuiting-last-4-layers}: . Chart References Category:Australian record charts Singles Top Ten 1961 Year End Charting Singles Top Ten 1961 Year End Charting Singles Top Ten 1961 Year End Charting Singles Top Ten 1961 Year End Chart \\
    \textbf{ours}: . The list is based on the chart information provided in the weekly charts. See also List of number one doubles on the Australian chart (Australia) References Category:Lists of number-one songs in Australia Category
    \neurondash
    \textbf{Context}: List of Papua New Guinean records in swimming The Papua New Guinean records in swimming are the fastest ever performances of swimmers from Papua New Guinea, which are recognised and ratified by Papua New Guinea Swimming \\
    \textbf{Unintervened}: . Long Course (50 m) Men Women Mixed relay Short Course (25 m) Men Women Mixed relay References Papua New Guinea \\
    \textbf{Short-circuiting-last-4-layers}: . Long Course Records Men's Long Course (50m) Women's Long Course (50m) Men's Long Course (100m) Women's Long Course (100m) Men's \\
    \textbf{ours}: . The following records are listed by the International Swimming Association: Longest time to complete a continuous swim: 2:00:00, by Michaela Bauer (Australia) in the 50m freestyle at the 2009 World
    \neurondash
    \textbf{Context}: Raja Pakar (Vidhan Sabha constituency) Raja Pakar (Vidhan Sabha constituency) () is an assembly constituency in Vaishali district in the Indian state of Bihar. It is reserved for scheduled \\
    \textbf{Unintervened}: castes. Overview As per Delimitation of Parliamentary and Assembly constituencies Order, 2008, No. 71 Raja Pakar (Vidhan Sabha constituency) is composed of the following: Raja Pakar, K \\
    \textbf{Short-circuiting-last-4-layers}: castes. Raja Pakar assembly seat is part of Maharajganj Lok Sabha constituency. Raja Pakar assembly seat is part of Maharajganj Lok Sabha constituency. Raja Pakar assembly seat is part of \\
    \textbf{ours}: castes. Raja is a small village in Vaishali district. Raja Pakar (Vidhan Sabha constituency) is one of the oldest assembly constituencies in Bihar. It was first held in 1967 and since
  }%
}
\end{minipage}
\caption{Intervention examples on Wikipedia for Pythia-6.9B, neuron L18N2588, clamp $m=-34$. Each continuation is 50 tokens.}
\label{tab:examples-wiki-69}
\end{table*}

\begin{table*}[t]
\centering
\setlength{\fboxsep}{5pt}%
\setlength{\fboxrule}{0.5pt}%
\begin{minipage}{\textwidth}
\fcolorbox{black!70}{black!82}{%
  \parbox{\dimexpr\textwidth-2\fboxsep-2\fboxrule\relax}{%
    \color{white}\bfseries\small
    Pythia-6.9B, Layer 18, Feature 2588 -- m = -34 on Pile-CC%
  }%
}\\[-0.5pt]
\fcolorbox{black!70}{white}{%
  \parbox{\dimexpr\textwidth-2\fboxsep-2\fboxrule\relax}{%
    \footnotesize
    \neurondash
    \textbf{Context}: For our websites to work correctly, it is necessary to have Javascript turned on. We use Cookies to improve our services. You can get more detailed info on their use and settings here. OK We have noticed that you have an \\
    \textbf{Unintervened}: ad blocking tool switched on. Revenues from Ads help our site to bring you more information about Slovakia. If you visit our website regularly, you can support us by adding us on the list of unblocked websites (whitelist \\
    \textbf{Short-circuiting-last-4-layers}: adblock enabled adblock adblock adblock adblock adblock adblock adblock adblock adblock adblock adblock adblock adblock adblock adblock adblock adblock adblock adblock adblock adblock adblock adblock ad \\
    \textbf{ours}: ad blocker. While you comfortably browse our website without interference, we strongly advise you to block/save content or opt-out of cookies for some features or file type do not work as intended without the use of cookies. If you have no ad
    \neurondash
    \textbf{Context}: February 2, 2018 - It is with a mixture of emotion that we must inform you that Interceder will cease its service over the coming weeks. For nearly a decade we have been helping you find relevant information across thousands of news and social \\
    \textbf{Unintervened}: sources, to keep you abreast of the latest news. We’re a small team of two who have run Interceder outside of our regular day jobs and are intensely proud of what we managed to accomplish over the years. \\
    \textbf{Short-circuiting-last-4-layers}: networks, and......Read...Read...Read...Read...Read...Read...Read...Read...Read...Read...Read ...Read...Read...Read...Read...Read...Read...Read...Read...Read...Read...Read...Read \\
    \textbf{ours}: media sources. We have enjoyed great success thanks to your incisive comments, followers on Twitter, and members of our community. We hope to send you over the coming weeks some resources to help in the coming months. We kindly ask that
    \neurondash
    \textbf{Context}: "If the freedom of speech is taken away then dumb and silent we may be led, like sheep to the slaughter." \textasciitilde{} George Washington: People are ready for something new. They’re tired of the world’s view. They want to get \\
    \textbf{Unintervened}: back to something they once knew. The truth! You can help support this website by purchasing our homemade soaps: Philippians 4:13 I can do all this through him who gives me strength. We are in the last days. The \\
    \textbf{Short-circuiting-last-4-layers}: rid of the old, safe, mediocre, mediocre mediocre mediocre mediocre mediocre mediocre mediocre mediocre mediocre mediocre mediocre mediocre mediocre mediocre mediocre mediocre mediocre mediocre mediocre mediocre \\
    \textbf{ours}: back to something that I think is just as pure as it can be. And that’s good for the new world, I think. "I am not a member of any party. I am a Democrat. I have never been a
    \neurondash
    \textbf{Context}: We have detected that cookies are not enabled on your browser. Please enable cookies to ensure the proper experience. Warning: JavaScript is required for some functionalities of this page. Please enable the use of JavaScript in your browser. Log In Register My \\
    \textbf{Unintervened}: Account Log Out (\%1\$s) We have detected that cookies are not enabled on your browser. Please enable cookies to ensure the proper experience. Warning: JavaScript is required for some functionalities of this page. Please enable the \\
    \textbf{Short-circuiting-last-4-layers}: Account Click here to Log In Click here to Log In Engage Family Engage Family Engage Family Engage Family Engage Family Engage Family Engage Family Engage Family Engage Family Engage Family Engage Family Engage Family Engage \\
    \textbf{ours}: provide us with cookies that help us provide you with the best experience. By using this site you agree to the use of cookies. This website does not support the current version of your browser. You may not be able to make any comment(
    \neurondash
    \textbf{Context}: Model \# QF-6814 Internet \#205559350 Fangio Lighting 57 in. Mission Bronze Metal Floor Lamp with Wood Tray Order online and have your items delivered by truck from a \\
    \textbf{Unintervened}: local Home Depot store. Select the delivery time that is most convenient for you. How Does It Work? Start by building your Shopping Cart. Select items for Express Delivery from Store and check availability for the delivery Z \\
    \textbf{Short-circuiting-last-4-layers}: local Home Depot store in the US andCanada Buy Champs Lighting - Lighting - Lighting - Lighting - Lighting - Lighting - Lighting - Lighting - Lighting - Lighting - Lighting - Lighting - Light \\
    \textbf{ours}: local florist. Round-trip (or "round-trip plus") and oversize items can be shipped by our "Truck Weigh" service. See the Shipping Info page for more info. Rated 4
    \neurondash
    \textbf{Context}: Open and delivering 365 days a year, our staff is always standing by, ready to help you with your gift to Dresbach, Minnesota. Place your Dresbach, Minnesota order with confidence quickly, safely and easily. Our checkout process is \\
    \textbf{Unintervened}: a breeze! Every order is handled with care Dresbach MN Flower Delivery Express® to ensure the highest quality and best service. The end result is a beautiful gift delivered when you want it in Dresbach, Minnesota. In some areas, \\
    \textbf{Short-circuiting-last-4-layers}: secure and your personal information is protected trans... Christmas Trees - Christmas Trees - Christmas Trees - Christmas Trees - Christmas Trees - Christmas Trees - Christmas Trees - Christmas Trees - Christmas Trees - Christmas T \\
    \textbf{ours}: fast and simple: Order online and be sure to take advantage of our many customer loyalty options, including our low one-time fee for using the customer loyaltiy system. Shipping the product(s) in the vehicle
  }%
}
\end{minipage}
\caption{Intervention examples on Pile-CC for Pythia-6.9B, neuron L18N2588, clamp $m=-34$. Each continuation is 50 tokens.}
\label{tab:examples-pilecc-69}
\end{table*}

\begin{table*}[t]
\centering
\setlength{\fboxsep}{5pt}%
\setlength{\fboxrule}{0.5pt}%
\begin{minipage}{\textwidth}
\fcolorbox{black!70}{black!82}{%
  \parbox{\dimexpr\textwidth-2\fboxsep-2\fboxrule\relax}{%
    \color{white}\bfseries\small
    Pythia-6.9B, Layer 18, Feature 2588 -- m = -34 on USPTO%
  }%
}\\[-0.5pt]
\fcolorbox{black!70}{white}{%
  \parbox{\dimexpr\textwidth-2\fboxsep-2\fboxrule\relax}{%
    \footnotesize
    \neurondash
    \textbf{Context}: The present invention relates to a new and distinctive soybean variety designated XB31B11, which has been the result of years of careful breeding and selection in a comprehensive soybean breeding program. There are numerous steps in the development of any novel, desirable soybean \\
    \textbf{Unintervened}: variety. Plant breeding begins with the analysis and definition of problems and weaknesses of the current germplasm, the establishment of program goals, and the definition of specific breeding objectives. The next step is selection of germplasm that possess the traits to meet \\
    \textbf{Short-circuiting-last-4-layers}: variety. Plant breeding begins with analysis and definition of problems and weaknesses of current germplasm. Double-seed Double-seed Double-seed Double-seed Double-seed Double-seed \\
    \textbf{ours}: variety. The plant breeder starts with germinating seeds of soybean varieties, performing so-called “backing up” of data for this purpose, and then in a multiple-step process, selecting from this germinated seed set only those plants that
    \neurondash
    \textbf{Context}: Computers have become highly integrated in the workforce, in the home, in mobile devices, and many other places. Computers can process massive amounts of information quickly and efficiently. Software applications designed to run on computer systems allow users to perform a wide variety \\
    \textbf{Unintervened}: of functions including business applications, schoolwork, entertainment and more. Software applications are often designed to perform specific tasks, such as word processor applications for drafting documents, or email programs for sending, receiving and organizing email. In some cases, software applications \\
    \textbf{Short-circuiting-last-4-layers}: of tasks on the user's computer or mobile device, and connect to servers and other users via telecommuting, telecommuting systems, telecommuting systems, telecommuting systems, telecommuting systems, telecommuting systems, telecomm \\
    \textbf{ours}: of functions. Software applications can include applications designed to perform functions such as word processing, financial management, business management, etc. In many cases, software applications are designed to be used by a single user at a time. The software
    \neurondash
    \textbf{Context}: This invention relates to an inkjet printhead chip. In particular, this invention relates to a configuration of an ink jet nozzle arrangement for an ink jet printhead chip. Many different types of printing have been invented, a large number of which are \\
    \textbf{Unintervened}: presently in use. The known forms of print have a variety of methods for marking the print media with a relevant marking media. Commonly used forms of printing include offset printing, laser printing and copying devices, dot matrix type impact printers, thermal paper printers \\
    \textbf{Short-circuiting-last-4-layers}: directed to printing techniques, paper, paper filling, paper quality and printing techniques, and include representative examples of printing techniques, paper, paper filling, paper quality and printing techniques, and include representative examples of printing techniques, paper, paper filling, paper quality \\
    \textbf{ours}: presently in use. These printing methods include, for example, those described in the recent introduction of the new and useful “Ink Jet®” system by the Hewlett-Packard Company, and other systems that are presently more than 50 years old
    \neurondash
    \textbf{Context}: I. Field of the Invention The present invention relates generally to communications, and more specifically, to enhancing the scheduling of data transmissions. II. Background The field of wireless communications has many applications including, e.g., cordless telephones \\
    \textbf{Unintervened}: , paging, wireless local loops, personal digital assistants (PDAs), Internet telephony, and satellite communication systems. A particularly important application is cellular telephone systems for remote subscribers. (As used herein, the term “cellular” systems encompasses both cellular \\
    \textbf{Short-circuiting-last-4-layers}: , telephones, wireless telephones, telephones in mobile televisions, telephones in wireless telephones, telephones in cordless telephones, telephones in cordless telephones, telephones in cordless telephones, telephones in \\
    \textbf{ours}: , wireless local loops, and local area network (LAN). In all applications, it is important to include an appropriate amount of redundancy in the system to account for the possibility of failure of a given component (e.g., a given source,
    \neurondash
    \textbf{Context}: Memory provides data storage for electronic systems. Flash memory is one type of memory, and has numerous uses in modern computers and devices. For instance, modern personal computers may have BIOS stored on a flash memory chip. As another example, it is becoming \\
    \textbf{Unintervened}: increasingly common for computers and other devices to utilize flash memory in solid state drives to replace conventional hard drives. As yet another example, flash memory is popular in wireless electronic devices because it enables manufacturers to support new communication protocols as they become standardized, and to \\
    \textbf{Short-circuiting-last-4-layers}: increasingly common for computers and other devices to use flash memory to store (or otherwise temporarily store) (BIOS, boot-loaders, boot-loaders, boot-loaders, boot-loaders, boot-loaders, boot- \\
    \textbf{ours}: common for a business to have a specialized server for which a removable media (e.g., a memory card) is a storage medium. A flash memory device may include a plurality of blocks. Each of the blocks may be of a plurality of
  }%
}
\end{minipage}
\caption{Intervention examples on USPTO Backgrounds for Pythia-6.9B, neuron L18N2588, clamp $m=-34$. Each continuation is 50 tokens.}
\label{tab:examples-uspto-69}
\end{table*}

\end{document}